%% file: cvpr_main.tex
\documentclass[10pt,twocolumn,letterpaper]{article}

\usepackage[pagenumbers]{cvpr} %

\input{cvpr_preamble}

\input{math_commands.tex}

\usepackage{placeins}
\usepackage{float}
\usepackage{multirow}
\usepackage{wrapfig}
\usepackage{array}

\definecolor{cvprblue}{rgb}{0.21,0.49,0.74}
\usepackage[pagebackref,breaklinks,colorlinks,allcolors=cvprblue]{hyperref}

\usepackage{colortbl}
\definecolor{cmcol}{HTML}{6F63D8}
\definecolor{best}{HTML}{CDEBD3}
\definecolor{imgcol}{HTML}{E97967}
\definecolor{txtcol}{HTML}{42B8B1}
\def\confName{CVPR}
\def\confYear{2027}

\title{Natural Emergence of Cross-Modal Features in VLM Residual Streams}

\author{
Zelal Çiçek Taçyıldız Öztürk$^{1}$\thanks{Equal Contribution.} \quad
Ruben Härle$^{1}$\footnotemark[1] \quad
Antonia Wüst$^{1}$ \quad
Kristian Kersting$^{1,2,3}$\\[1ex]
{\normalsize
$^{1}$AIML Lab, TU Darmstadt \quad
$^{2}$Hessian Center for AI (hessian.AI) \quad
$^{3}$German Research Center for AI (DFKI)}
}

\begin{document}

\crefname{appendix}{Suppl.}{Suppl.}
\Crefname{appendix}{Suppl.}{Suppl.}
\crefname{subappendix}{Suppl.}{Suppl.}
\Crefname{subappendix}{Suppl.}{Suppl.}
\crefname{subsubappendix}{Suppl.}{Suppl.}
\Crefname{subsubappendix}{Suppl.}{Suppl.}

\maketitle

\begin{abstract}
Vision-language models process image and text tokens in a shared residual stream, raising the question of whether multimodal concepts are also encoded in the same internal direction across both modalities. 
We show that this is actually the case by demonstrating that standard Top-K reconstruction-only sparse autoencoders recover cross-modal features selective for the same object category in image patches and caption tokens. 
To identify and evaluate these features, we introduce an annotation-grounded method that measures visual and textual category selectivity separately using human-annotated bounding boxes and captions. 
We evaluate seven models from three families, including instruction-tuned and pretrained checkpoints, on three datasets. 
In every model, cross-modal features are found for over 90\% of the object categories in each dataset. 
Independent of training modalities, even with single modalities only, SAE latents are able to recover them.
Steering the model along a selected decoder direction biases it to mention its category in images that lack it. 
The sparse latents also support downstream tasks, allowing decision trees to predict labels defined by Boolean rules over object categories. 
Together, these findings present evidence that many object concepts share identifiable feature directions spanning vision and language, yielding interpretable units for analyzing and intervening in multimodal models.

\end{abstract}

\section{Introduction}
Vision-language models (VLMs) such as LLaVA-NeXT, Qwen3-VL, and Gemma map images into token representations that are processed alongside text tokens in the language model backbone~\citep{li2024llavanext-strong,bai2025qwen3,gemma_2025}. Once both modalities enter a shared residual stream, individual directions can in principle carry information from both. Prior work shows that substantial modality-specific structure can persist even in joint or aligned image-text representation spaces. Image and text embeddings can occupy separated regions~\citep{liang2022mind}, individual features can be dominated by a single modality~\citep{yan2026modalitygap}, and most SAE concepts activate predominantly for one modality~\citep{papadimitriou2025linear}. Whether an object that is seen and an object that is named are carried by the same direction in a generative VLM's residual stream is therefore an empirical question. Its answer matters for interpretability and control because such directions could provide a common unit for analyzing and intervening on concepts across modalities.

Sparse autoencoders (SAEs) make this question testable at the level of individual features. They decompose model activations into an overcomplete dictionary of sparsely active latents that are often more interpretable than individual neurons and whose decoder directions can be used for intervention~\citep{cunningham2023sparse,bricken2023monosemanticity,templeton2024scaling,gao2025scaling}. Because one SAE is applied at every token position, the same latent can be examined at image and at text positions. Recent multimodal SAE work characterizes features by their top-activating image regions and tokens, using model-generated descriptions or embedding similarity~\citep{zhang2025large,lanza2026multimodalconcepts,lou2025sae}, evaluates vision-encoder features on the visual side only~\citep{pach2025sparse,lim2025sparse}, and introduces objectives that explicitly align visual and textual sparse representations~\citep{shen2025vlsae,gu2026lucid,shu2026steering}. These approaches reveal interpretable multimodal structure, but leave open whether a standard SAE trained without an alignment objective contains individual latents that are selective for the same externally defined object category at both image and text positions. 

\begin{figure*}[t]
    \centering
    \includegraphics[width=0.8\textwidth]{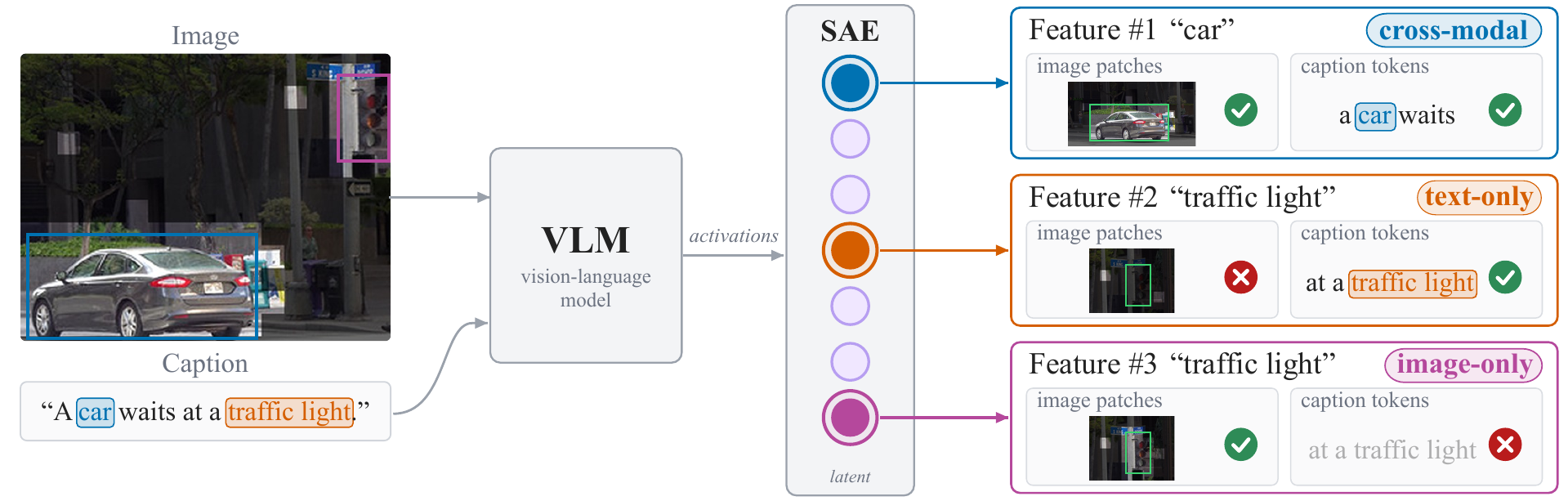}
    \caption{
    \textbf{Single-modal vs. Cross-modal SAE features.} An SAE latent is a cross-modal feature when it is selective for the same concept in both modalities, e.g., for the image patches showing a car and for the word "car" in the caption. A latent is single-modal if it is selective for only one modality, such as the two traffic light features, where the red cross indicates that it does not activate.}
    \label{fig:motivation}
\end{figure*}

We study this question with standard Top-$K$ SAEs trained without category supervision or a cross-modal alignment objective. For each object category, we measure a latent's visual selectivity by its spatial overlap with annotated object regions and its textual selectivity by its activation at caption positions naming the category. A latent qualifies as a \emph{cross-modal feature} when the same latent is selective for the same category in both modalities (\cref{fig:motivation}). We refer to this property as \emph{feature-level cross-modal correspondence}. Images and captions are processed in separate forward passes; features are discovered on a selection split and we then test on held-out data whether each one detects the category in images and in captions. We then test whether they recur across datasets, arise under different SAE training conditions, change under explicit alignment, and support intervention and compositional readout.\looseness=-1

Across seven VLMs from the Qwen3-VL, Gemma, and LLaVA-NeXT families, we find cross-modal features for most evaluated object categories across multiple datasets. Many of the same features are recovered independently across datasets, and cross-modal features are also found in SAEs trained only on image or only on text activations. The discovered features are also functionally useful: they can be used to add a concept to the generation or remove it, and their sparse activations support compositional readout in a downstream task. Together, these findings suggest that standard SAEs expose cross-modal structure in VLM residual streams.
We make four contributions:

\begin{itemize}
    \item We formalize \emph{cross-modal features} and introduce an annotation-grounded protocol to separately measure an SAE latent's visual and textual selectivity (\cref{sec:hidden_space_alignment}).
    
    \item We show across seven VLMs and three datasets that standard Top-$K$ SAEs recover cross-modal features for most evaluated object categories, that these features remain selective on held-out data, and that selected latent identities recur across datasets (\cref{sec:exp_featuretransfer,sec:exp_discovery}).

    \item We show that cross-modal features can be recovered from SAEs trained on mixed, image-only, or text-only activations, and examine how an explicit alignment objective affects shared and separate SAEs (\cref{sec:exp_alignment,sec:exp_training-input}).

    \item We provide interventional evidence that selected cross-modal features can control whether their associated category appears in generation, introducing it or removing it, and show that sparse activations support compositional readout of object-category rules (\cref{sec:exp_steering,sec:exp_composition}).
\end{itemize}

\section{Related Work}
\paragraph{Sparse autoencoders.}
If model activations admit a sparse linear decomposition, dictionary learning offers a natural way to recover feature directions hidden by superposition~\citep{elhage2022toy}. 
SAEs trained on language model activations often yield features that are more interpretable than individual neurons and whose decoder directions can be used to intervene on model behavior~\citep{cunningham2023sparse,bricken2023monosemanticity}. 
Top-$K$ SAEs make the sparsity level explicit and have enabled large dictionaries and open suites spanning many model layers ~\citep{gao2025scaling,templeton2024scaling,lieberum2024gemma,deng2026qwen}.
An SAE dictionary should not, however, be assumed to provide a unique or atomic decomposition. Concepts may be distributed across multiple latents, and separately trained dictionaries can recover features at different levels of granularity~\citep{harle2026measuring,leask2025sparse}. 
We therefore retain several candidate latents per category. Our decision-tree experiments also follow work that reads logical structure from relations among latent features, rather than requiring every concept to be represented by one coordinate~\citep{helff2025activationreasoning}. 
However, we extend it by introducing the vision modality to solve a task. 

\paragraph{SAEs for vision encoders.}
A parallel line of work trains SAEs on standalone vision encoders.
PatchSAE recovers patch-level visual concepts and studies how they are remapped during model adaptation~\citep{lim2025sparse}. 
\citet{pach2025sparse} train SAEs on CLIP vision representations, introduce a human-validated monosemanticity score, and show that interventions in the vision encoder can alter the output of a downstream multimodal language model.
\citet{klotz2026conceptannotations} instead match visual SAE latents to human-annotated concepts and validate the matches through controlled attribute perturbations. 
These methods provide visual interpretability and causal relevance, but assess feature semantics only visually. Our setting instead tests whether a latent in a generative VLM residual stream preserves the same category meaning at both image and text positions, evaluated independently using region and caption annotations.

\paragraph{SAEs in generative VLMs.}
Prior work in this setting differs in two aspects: whether the SAE itself is changed, and how the meaning of a feature is established.
Most approaches train a standard SAE for sparse reconstruction and differ in the evaluation. \citet{zhang2025large} train a Top-$K$ SAE on LLaVA-NeXT residual-stream activations and let a larger VLM describe each feature's top-activating image regions, and \citet{lanza2026multimodalconcepts} call a latent multimodal when the descriptions that a VLM generates for its top-activating patches and tokens are close in a text-embedding space.
SAE-V assigns each feature a cross-modal weight from the similarity between its top-activating vision and text states, and uses these weights to filter multimodal training data~\citep{lou2025sae}.
Other work identifies features by contrasting activations on hallucinated and faithful object tokens~\citep{hua-etal-2025-steering} or the dictionaries of a language model and its multimodally adapted counterpart~\citep{batra2026mmdiff}, and then steers along them.
\citet{liao2026structured} instead change the SAE, adding a structured sparsity regularizer on visual tokens in Qwen2.5-VL, motivated by the observation that vanilla SAEs struggle to learn modality-consistent concepts.
We use a standard Top-$K$ SAE and differ from prior work in how a
cross-modal feature is defined and tested. We identify latents that
satisfy visual and textual selectivity criteria for the same object
category on a selection split, then evaluate frozen candidates on
disjoint held-out images and captions.

\paragraph{Cross-modal sparse representations.}
A shared image--text space can still contain modality-specific components, and corresponding concepts need not occupy the same direction across modalities~\citep{yan2026modalitygap,lee2026heterogeneity}. 
Several methods, therefore, impose cross-modal agreement during sparse representation learning.
VL-SAE uses a distance-based encoder and modality-specific decoders to encourage consistent coordinates~\citep{shen2025vlsae}; group-sparse decompositions separate shared and modality-specific structure~\citep{kaushik2026groupsparse}; LUCID-SAE combines shared and private capacity with optimal-transport alignment of patch and token codes~\citep{gu2026lucid}; and JSAE aligns pooled image and caption codes with a cosine objective and uses the resulting directions for steering~\citep{shu2026steering}. 
Related approaches use energy consistency, cross-reconstruction, or transfer into a pretrained textual SAE space~\citep{dhimoila2026redundancy,nasirisarvi2025sparc,kravets2026vista}.
Conversely, we ask whether category-selective coordinates emerge in a standard Top-$K$ dictionary trained only to reconstruct token-level activations. 
This readout supports caption-position evaluation and patch-level grounding, while our ablations test if explicit alignment is necessary.

\section{From Cross-Modal Correspondence to Shared Features}
\label{sec:hidden_space_alignment}

The meaning of cross-modal alignment depends on the architecture. 
Prior work has identified semantic correspondence between vision and language representations in other architectural settings, including contrastively trained multimodal models and separately trained vision and language encoders.
These studies report multimodal neurons, approximately linear mappings, and similar representational geometry across modalities~\citep{goh2021multimodal,merullo2023linearly,li2024share,maniparambil2024world,huh2024platonic}.
\citet{cornet2025explaining} compare SAE features across separate encoders through activation correlations.
\citet{groger2026revisiting} show that calibration weakens evidence for global convergence with scale while preserving local neighbourhood agreement.
We examine whether individual latents in a shared SAE are selective for the same object category at image and text positions within a generative VLM.

In a generative VLM, the vision encoder and multimodal projector provide image tokens that enter the same language-model residual stream as text tokens. 
This shared stream allows individual directions to be used by both modalities, but does not guarantee it. The modalities may differ in their activation distributions or encode the same concept along different directions~\citep{liang2022mind,papadimitriou2025linear,serra2025narrow}. We test for such reuse with an SAE, which decomposes activations into sparse latents that can be evaluated at both image and text positions.

\subsection{Feature-Level Cross-Modal Correspondence}
\label{sec:feature_level}

Consider a VLM at a fixed residual-stream layer. 
An input $x$ consists of an image $I$, or a text sequence $T$, or both, with visual positions $\mathcal P^{\mathrm{vis}}(x)$, textual positions $\mathcal P^{\mathrm{txt}}(x)$, and activations $\mathbf h(x,p)\!\in\!\mathbb R^d$. For discovery and evaluation, an image and its caption are processed in two separate forward passes, so activations at caption positions carry no information from the image, and vice versa. A Top-$K$ SAE with $M$ latents computes the reconstruction $\widehat{\mathbf h}(x,p)$ of $\mathbf h(x,p)$ with
\begin{equation}
\begin{aligned}
    \mathbf z(x,p)
    &=
    \operatorname{TopK}\!\left(
            W_{\mathrm{enc}}
            (\mathbf h(x,p)-\mathbf b_{\mathrm{dec}})
            +\mathbf b_{\mathrm{enc}}
    \right)\;,\\
    \widehat{\mathbf h}(x,p)
    &=
    \mathbf b_{\mathrm{dec}}+W_{\mathrm{dec}}\mathbf z(x,p)\;.
\end{aligned}
\label{eq:sae}
\end{equation}
Here, $\operatorname{TopK}$ applies ReLU elementwise and retains the $K$ largest resulting entries, setting all others to zero.
Thus, $\mathbf z(x,p)\!\in\!\mathbb R_{\geq 0}^{M}$ is a sparse latent vector with at most $K$ nonzero entries.
We index latent features by $j\!\in\!\{1,\ldots,M\}$, so $z_j(x,p)$ denotes the activation of latent $j$ at position $p$.  The columns $\mathbf d_j$ of $W_{\mathrm{dec}}\!\in\!\mathbb R^{d\times M}$ are constrained to unit norm and constitute the learned decoder directions~\citep{gao2025scaling}. Training uses the standard reconstruction and AuxK objectives, with no category labels or explicit image-text alignment loss. The same parameters apply to visual and textual positions, so each latent can be evaluated in both modalities; this does not imply shared semantics, since the modalities may use disjoint dictionary parts. Latent $j$ is a \emph{cross-modal feature} for category $c$ if it is independently selective for $c$ at both visual and textual positions under the tests below.\looseness=-1

\subsection{Cross-Modal Latent Discovery}
\label{sec:method_discovery}
Let $\mathcal C$ be a fixed inventory of annotated concepts, which are object categories in our experiments, and let $\mathcal X_c^{\mathrm{vis}}$ be the inputs whose annotations contain $c\!\in\!\mathcal C$.

\textbf{Visual selectivity.} 
The reference region $R_c(x)\!\subseteq\!\mathcal P^{\mathrm{vis}}(x)$ maps the spatial annotation of $c$ onto the model's visual-token layout. For a fixed relative threshold $\tau\!\in\!(0,1)$, the active visual region of latent $j$ and $ p\!\in\!\mathcal P^{\mathrm{vis}}(x)$ is
\begin{equation}
A_j(x)=
    \left\{
        p:
        z_j(x,p)>
        \tau
        \max_{q\in\mathcal P^{\mathrm{vis}}(x)}
        z_j(x,q)
    \right\}\;.
\label{eq:active-region}
\end{equation}
Because the threshold is defined relative to latent $j$'s maximum visual activation within each input, $A_j(x)$ is invariant to positive rescaling of the latent's activations; $\tau$ controls the spatial extent of the region. We say a latent $j$ fires on $x$ when $A_j(x)$ is non-empty, i.e., when $z_j(x,p)\!>\!0$ for some visual position $p$.\looseness=-1 

For inputs in $\mathcal X_c^{\mathrm{vis}}$, we compare $A_j(x)$ with $R_c(x)$ using intersection over union (IoU). Let
$F_{j,c}\!=\!\left\{ x\!\in\!\mathcal X_c^{\mathrm{vis}}: A_j(x)\!\neq\!\varnothing \right\}$
denote the inputs on which latent $j$ fires. We define the mean IoU and visual coverage as
\begin{equation}
\begin{aligned}
\mu^{\mathrm{vis}}_{j,c}
&=
\frac{1}{|F_{j,c}|}
\sum_{x\in F_{j,c}}
\mathrm{IoU}\!\left(A_j(x),R_c(x)\right)\;,\\
\mathrm{cov}^{\mathrm{vis}}_{j,c}
&=
\frac{|F_{j,c}|}
{|\mathcal X_c^{\mathrm{vis}}|}\;,
\end{aligned}
\label{eq:visual-coverage}
\end{equation}
with $\mu^{\mathrm{vis}}_{j,c}\!=\!0$ when $F_{j,c}\!=\!\varnothing$. Thus, $\mu^{\mathrm{vis}}_{j,c}$ measures spatial overlap when the latent fires, while $\mathrm{cov}^{\mathrm{vis}}_{j,c}$ measures how often it fires on inputs containing $c$.
Visual selectivity is the margin
\begin{equation}
\mathrm{sel}^{\mathrm{vis}}_{j,c}
=
\mu^{\mathrm{vis}}_{j,c}
-
\max_{c'\in\mathcal C\setminus\{c\}}
\mu^{\mathrm{vis}}_{j,c'}\;.
\label{eq:visual-selectivity}
\end{equation}
A positive margin means that the latent's active region overlaps the reference regions of $c$ more, on average, than those of any other annotated concept. This criterion is relative and can be met with low spatial overlap.

\textbf{Textual selectivity.}
The text test asks whether the latent is active where the same concept is named. $\mathcal X_c^{\mathrm{txt}}$ contains the image-caption pairs whose image annotations contain $c$ and whose caption has a whole-word match for $c$, and $\mathcal T_c(x)\!\subseteq\!\mathcal P^{\mathrm{txt}}(x)$ are the positions of that mention. Similar to the visual active region $A_j(x)$, we define the active text positions of latent $j$ and $p\!\in\!\mathcal P^{\mathrm{txt}}(x)$ as
\begin{equation}
B_j(x)
=
\left\{
p:
z_j(x,p)>
\tau
\max_{q\in\mathcal P^{\mathrm{txt}}(x)}
z_j(x,q)
\right\}\;.
\label{eq:active-text}
\end{equation}
Latent $j$ responds to concept $c$ on $x$ when $B_j(x)\!\cap\!\mathcal T_c(x)\!\neq\!\varnothing$.
To score latent $j$, write $a_{j,c}^{\mathrm{txt}}(x)\!=\!\max_{p\in\mathcal T_c(x)}z_j(x,p)$ for its maximum activation at the matched positions, and $m_j^{\mathrm{txt}}(x)\!=\!\max_{p\in\mathcal P^{\mathrm{txt}}(x)}z_j(x,p)$ for its maximum over the complete text sequence. 
The latent responds on $x$ when $a_{j,c}^{\mathrm{txt}}(x)\!>\!\tau m_j^{\mathrm{txt}}(x)$, using the same relative threshold $\tau$ as on the visual side. This score
\begin{equation}
    s_{j,c}^{\mathrm{txt}}(x)
    =a_{j,c}^{\mathrm{txt}}(x)
    \frac{a_{j,c}^{\mathrm{txt}}(x)}
         {m_j^{\mathrm{txt}}(x)}
    \label{eq:text-score}
\end{equation}
is high when activation is both large and close to the latent's maximum response over the text sequence.
Let $\overline{s}_{j,c}^{\mathrm{txt}}$ be the mean score over inputs on which the latent responds, with value zero if it never responds. We define its text coverage $\mathrm{cov}_{j,c}^{\mathrm{txt}}$ and selectivity $\mathrm{sel}_{j,c}^{\mathrm{txt}}$ as
\begin{equation}
\begin{aligned}
\mathrm{cov}_{j,c}^{\mathrm{txt}}
&=
\frac{1}{|\mathcal X_c^{\mathrm{txt}}|}
\sum_{x\in\mathcal X_c^{\mathrm{txt}}}
\mathbf{1}\!\left[
B_j(x)\cap\mathcal T_c(x)\neq\varnothing
\right]\;,\\
\mathrm{sel}_{j,c}^{\mathrm{txt}}
&= \overline{s}_{j,c}^{\mathrm{txt}} - \max_{c'\in\mathcal C\setminus\{c\}} \overline{s}_{j,c'}^{\mathrm{txt}}\;.
\end{aligned}
\label{eq:text-coverage-selectivity}
\end{equation}
Thus, the coverage is the fraction of eligible captions where latent $j$ responds at the matched mention of $c$.
A positive selectivity margin means it is most strongly linked to concept $c$ in the text modality.

\textbf{Cross-modal qualification.}
Visual and textual selectivity are computed independently and combined for the same latent--concept pair. For concept $c$, we define
\begin{equation}
\begin{aligned}
\mathcal V_c &= \left\{ j: \mathrm{sel}^{\mathrm{vis}}_{j,c}>0 \right\}\;,\\
\mathcal L_c &= \left\{ j: \mathrm{sel}^{\mathrm{txt}}_{j,c}>0 \;\land\; \mathrm{cov}^{\mathrm{txt}}_{j,c}\ge\rho \right\}\;.
\end{aligned}
\label{eq:qualification}
\end{equation}
The minimum text-coverage requirement prevents a latent from qualifying based on a few strong caption responses; visual coverage is used only to rank candidates. The cross-modal features for concept $c$ are $\mathcal Q_c\!=\!\mathcal V_c\!\cap\!\mathcal L_c$. A latent qualifies only if the same feature is selective for the same concept in both modalities, preventing qualification from an isolated text response.

\textbf{Per-Concept Candidate Sets.}
Motivated by prior work showing that a concept may be represented by multiple SAE latents~\citep{harle2026measuring,helff2025activationreasoning}, we retain a ranked candidate set for each concept. For ranking, we weight each modality's positive selectivity margin by its coverage:
\begin{equation}
\begin{aligned}
u^{\mathrm{vis}}_{j,c}
&=
\max(\mathrm{sel}^{\mathrm{vis}}_{j,c},0)
\,\mathrm{cov}^{\mathrm{vis}}_{j,c}\;,\\
u^{\mathrm{txt}}_{j,c}
&=
\max(\mathrm{sel}^{\mathrm{txt}}_{j,c},0)
\,\mathrm{cov}^{\mathrm{txt}}_{j,c}\;.
\end{aligned}
\label{eq:ranking-scores}
\end{equation}
Because the visual and textual scores are on different scales, we percentile-rank them separately and combine the two ranks $v^{\mathrm{vis}}_{j,c}$ and $v^{\mathrm{txt}}_{j,c}$ by their harmonic mean: 
$V_{j,c}\!=\!(2v^{\mathrm{vis}}_{j,c}v^{\mathrm{txt}}_{j,c})/(v^{\mathrm{vis}}_{j,c}\!+\!v^{\mathrm{txt}}_{j,c})$.
Each concept keeps its $N$ highest-ranked qualifying latents as candidates (\cref{app:protocol}), which form a frozen set for subsequent analyses.

For reporting a single detection or localization score, we select the candidate with the highest detection $F_1$ on the selection split separately for each modality, fixing its detection threshold before held-out evaluation (\cref{app:metrics}).

\newcommand{\meanstd}[2]{%
  \ensuremath{#1{\scriptscriptstyle\,\pm\,#2}}%
}
\newcommand{\scorecell}[3]{\cellcolor{#1!#2!white}#3}

\begin{table*}[ht]
\centering
\caption{
\textbf{Cross-modal features emerge across VLMs within simple SAEs.}
For each dataset, we report the number of object concepts with at least one qualifying cross-modal (CM) feature (total number of categories in header). For image, we additionally report concepts for which at least one candidate achieves held-out $F_1>0.80$. For text, we max-pool each candidate over the whole caption and count a concept when any candidate achieves held-out $F_1>0.80$.
Entries are mean $\pm$ sample standard deviation across three seeds. Cell intensity is min--max normalized independently within each column across backbones (darker is higher).
}
\label{tab:models_datasets}
\footnotesize
\setlength{\tabcolsep}{3.5pt}
\begin{tabular}{l*{3}{ccc}}
\toprule
&
\multicolumn{3}{c}{\textbf{COCOLogic-V2} (80)} &
\multicolumn{3}{c}{\textbf{Pascal VOC 2012} (20)} &
\multicolumn{3}{c}{\textbf{Open Images V7} (75)} \\
\cmidrule(lr){2-4}
\cmidrule(lr){5-7}
\cmidrule(lr){8-10}

\textbf{Backbone}
& \textbf{\# CM} & \textbf{\# Img.} & \textbf{\# Text}
& \textbf{\# CM} & \textbf{\# Img.} & \textbf{\# Text}
& \textbf{\# CM} & \textbf{\# Img.} & \textbf{\# Text} \\
\midrule

Qwen3-VL-2B
& \scorecell{cmcol}{27}{\meanstd{76.0}{0.0}} & \scorecell{imgcol}{40}{\meanstd{41.3}{0.6}} & \scorecell{txtcol}{40}{\meanstd{62.0}{1.7}}
& \scorecell{cmcol}{8}{\meanstd{19.0}{0.0}} & \scorecell{imgcol}{36}{\meanstd{13.0}{1.7}} & \scorecell{txtcol}{8}{\meanstd{18.7}{0.6}}
& \scorecell{cmcol}{21}{\meanstd{71.0}{0.0}} & \scorecell{imgcol}{40}{\meanstd{62.7}{0.6}} & \scorecell{txtcol}{40}{\meanstd{47.7}{1.5}} \\

Gemma3 4B IT
& \scorecell{cmcol}{40}{\meanstd{78.0}{0.0}} & \scorecell{imgcol}{22}{\meanstd{31.7}{1.5}} & \scorecell{txtcol}{33}{\meanstd{58.7}{0.6}}
& \scorecell{cmcol}{40}{\meanstd{20.0}{0.0}} & \scorecell{imgcol}{40}{\meanstd{13.3}{0.6}} & \scorecell{txtcol}{40}{\meanstd{20.0}{0.0}}
& \scorecell{cmcol}{38}{\meanstd{73.7}{0.6}} & \scorecell{imgcol}{38}{\meanstd{62.0}{1.0}} & \scorecell{txtcol}{24}{\meanstd{42.3}{2.1}} \\

Gemma3 4B PT
& \scorecell{cmcol}{36}{\meanstd{77.3}{0.6}} & \scorecell{imgcol}{19}{\meanstd{30.0}{2.0}} & \scorecell{txtcol}{16}{\meanstd{50.7}{1.2}}
& \scorecell{cmcol}{40}{\meanstd{20.0}{0.0}} & \scorecell{imgcol}{26}{\meanstd{12.3}{0.6}} & \scorecell{txtcol}{40}{\meanstd{20.0}{0.0}}
& \scorecell{cmcol}{40}{\meanstd{74.0}{0.0}} & \scorecell{imgcol}{17}{\meanstd{56.3}{2.1}} & \scorecell{txtcol}{8}{\meanstd{36.7}{2.9}} \\

Gemma4 12B IT 
& \scorecell{cmcol}{40}{\meanstd{78.0}{0.0}} & \scorecell{imgcol}{20}{\meanstd{30.7}{0.6}} & \scorecell{txtcol}{34}{\meanstd{59.3}{2.3}}
& \scorecell{cmcol}{40}{\meanstd{20.0}{0.0}} & \scorecell{imgcol}{32}{\meanstd{12.7}{0.6}} & \scorecell{txtcol}{40}{\meanstd{20.0}{0.0}}
& \scorecell{cmcol}{40}{\meanstd{74.0}{0.0}} & \scorecell{imgcol}{34}{\meanstd{61.0}{1.0}} & \scorecell{txtcol}{32}{\meanstd{45.0}{1.0}} \\

Gemma4 12B Base
& \scorecell{cmcol}{27}{\meanstd{76.0}{1.0}} & \scorecell{imgcol}{8}{\meanstd{24.0}{1.0}} & \scorecell{txtcol}{8}{\meanstd{46.7}{3.1}}
& \scorecell{cmcol}{40}{\meanstd{20.0}{0.0}} & \scorecell{imgcol}{12}{\meanstd{11.3}{0.6}} & \scorecell{txtcol}{33}{\meanstd{19.7}{0.6}}
& \scorecell{cmcol}{38}{\meanstd{73.7}{0.6}} & \scorecell{imgcol}{8}{\meanstd{53.7}{0.6}} & \scorecell{txtcol}{9}{\meanstd{37.0}{1.0}} \\

LLaVA-NeXT L8
& \scorecell{cmcol}{27}{\meanstd{76.0}{0.0}} & \scorecell{imgcol}{25}{\meanstd{33.3}{1.5}} & \scorecell{txtcol}{39}{\meanstd{61.7}{0.6}}
& \scorecell{cmcol}{8}{\meanstd{19.0}{0.0}} & \scorecell{imgcol}{26}{\meanstd{12.3}{0.6}} & \scorecell{txtcol}{15}{\meanstd{19.0}{0.0}}
& \scorecell{cmcol}{21}{\meanstd{71.0}{0.0}} & \scorecell{imgcol}{33}{\meanstd{60.7}{3.2}} & \scorecell{txtcol}{25}{\meanstd{42.7}{1.5}} \\

LLaVA-NeXT M7
& \scorecell{cmcol}{8}{\meanstd{73.0}{0.0}} & \scorecell{imgcol}{12}{\meanstd{26.0}{2.0}} & \scorecell{txtcol}{27}{\meanstd{56.0}{2.0}}
& \scorecell{cmcol}{8}{\meanstd{19.0}{0.0}} & \scorecell{imgcol}{8}{\meanstd{11.0}{1.0}} & \scorecell{txtcol}{15}{\meanstd{19.0}{0.0}}
& \scorecell{cmcol}{8}{\meanstd{69.0}{0.0}} & \scorecell{imgcol}{13}{\meanstd{55.0}{1.0}} & \scorecell{txtcol}{26}{\meanstd{43.0}{1.0}}\\
\bottomrule
\end{tabular}
\end{table*}

\subsection{Steering with Cross-Modal Directions}
\label{sec:method_steering}
Discovery finds latents that are active for a concept in both image patches and caption tokens, but it does not show that the model uses them when it generates text. We test this by intervening on them, following activation steering in LLMs \citep{turner2024steering, templeton2024scaling} and in VLMs \citep{pach2025sparse}. If a latent is used, adding its direction should make the model mention the concept, and pushing it below zero should suppress the concept.
We add a scaled copy of $\mathbf{d}_j$ at every position, during both prefill and generation,
\begin{equation}
\mathbf{h}'(x,p) \;=\; \mathbf{h}(x,p) \;+\; \alpha_j\,\mathbf{d}_j \;.
\label{eq:steer}
\end{equation}
Adapting the percentile-based scaling of neuron interventions~\citep{deng2025neuron}, we set $\alpha_j = \kappa\,q_{95}(j)$ for each retained candidate, where $q_{95}(j)$ is the $95$th percentile of its per-input maximum activation over firing examples in the selection split. The global multiplier $\kappa$ is selected on disjoint development images, after which directions and scales are fixed for held-out evaluation (\cref{app:steering}). 
To suppress a concept that is present, we subtract the direction instead, or set the activations of the five frozen candidates to $-m$ times their value wherever they fire (\cref{app:suppression}).

\section{Experiments}
\label{sec:experiments}
Building on our definition of cross-modal features, we first investigate whether, and to what extent, such features emerge in commonly used VLM architectures (Q1). We then examine how these features relate to existing alignment methods that explicitly align textual and visual concept spaces (Q2). Next, we investigate how the data used to train the SAE influences the emergence of cross-modal features (Q3). 
We further investigate whether these features enable modality-independent control over model generation, allowing concepts to be either introduced or suppressed (Q4).
Finally, we evaluate the applicability of these features in a downstream logical reasoning task (Q5).

\textbf{Models and SAEs.} 
We study seven VLMs of 2B--12B parameters: Qwen3-VL-2B-Instruct~\citep{bai2025qwen3}; Gemma~3 4B, instruction-tuned (IT) and pretrained (PT)~\citep{gemma_2025}; Gemma~4 12B, IT and base~\citep{gemmateam2026gemma4technicalreport}; LLaVA-NeXT with Llama~3 8B (L8)~\citep{li2024llavanext-strong} and Mistral 7B (M7)~\citep{liu2023improved} backbones. For each, we train three Top-$K$ SAEs (mixed, image-trained, text-trained), each with three seeds, $K=64$, $16\times$ expansion, and the same 400k examples of the LLaVA-NeXT fine-tuning corpus, at 75--85\% of backbone depth as in prior residual-stream SAE work~\citep{gao2025scaling,zhang2025large}. Model-specific configurations are given in \cref{app:training}.

\textbf{Datasets.}
We evaluate on annotated object detection datasets COCOLogic-V2~\citep{steinmann2026cocologicv2}, Pascal VOC 2012~\citep{everingham2010pascal}, and Open Images V7~\citep{OpenImages}. Their overlapping object classes allow us to distinguish within-dataset feature discovery from recurrence and transfer across different images, annotation schemes, and caption sources. COCOLogic-V2 is based on COCO~\citep{lin2014microsoft} and provides bounding boxes and human-written captions for 80 object concepts. Since Pascal VOC does not include native captions, we generate them automatically and hold them fixed across all experiments; the caption-generation setup is described in \cref{app:voc-caption-generation}. For Open Images, we use Localized Narratives captions~\citep{OpenImagesLocNarr} and retain only image-concept pairs with verified labels.  To ensure consistency across datasets, we standardize class names using a unified mapping (\cref{app:OpenImages-mapping}). For each dataset, we set candidate ranking, representative selection, and detection thresholds on a selection split and evaluate them on a disjoint evaluation split. Discovery uses $\tau=0.3$, $\rho=0.1$, and $N=5$ candidates per category, which form the frozen cross-modal candidate set. 
Details on splits, protocol, and metrics are provided in \cref{app:protocol,app:metrics}, as well as a threshold-sensitivity analysis in \cref{app:threshold_sweep}.

\begin{table*}[t]
\centering
\caption{\textbf{Explicit alignment.} All constructions share the layer and dictionary size per tower. Mean $\pm$ sample standard deviation over three SAE training seeds. Best results are in \textbf{bold}, second-best results are \underline{underlined}. The pooled formulation is reported in \cref{app:alignment}.}
\label{tab:alignment-main}
\footnotesize
\setlength{\tabcolsep}{4pt}

\begin{tabular}{l*{3}{ccc}}
\toprule
& \multicolumn{3}{c}{\textbf{COCOLogic-V2} (80)}
& \multicolumn{3}{c}{\textbf{Pascal VOC 2012} (20)}
& \multicolumn{3}{c}{\textbf{Open Images V7} (75)} \\
\cmidrule(lr){2-4}
\cmidrule(lr){5-7}
\cmidrule(lr){8-10}
\textbf{Construction}
& \textbf{\# CM} & \textbf{\# Img.} & \textbf{\# Text}
& \textbf{\# CM} & \textbf{\# Img.} & \textbf{\# Text}
& \textbf{\# CM} & \textbf{\# Img.} & \textbf{\# Text} \\
\midrule
\rowcolor{gray!10}
Shared SAE
& \meanstd{\textbf{76.0}}{0.0}
& \meanstd{\textbf{41.3}}{0.6}
& \meanstd{\textbf{62.0}}{1.7}
& \meanstd{\textbf{19.0}}{0.0}
& \meanstd{\underline{13.0}}{1.7}
& \meanstd{\underline{18.7}}{0.6}
& \meanstd{\textbf{71.0}}{0.0}
& \meanstd{62.7}{0.6}
& \meanstd{\textbf{47.7}}{1.5} \\

Shared + alignment
& \meanstd{\textbf{76.0}}{0.0}
& \meanstd{\underline{33.3}}{2.1}
& \meanstd{56.3}{1.5}
& \meanstd{\textbf{19.0}}{0.0}
& \meanstd{12.7}{0.6}
& \meanstd{\textbf{19.0}}{0.0}
& \meanstd{\textbf{71.0}}{0.0}
& \meanstd{\textbf{66.0}}{1.0}
& \meanstd{42.0}{1.0} \\

Two-tower, no alignment
& \meanstd{59.3}{4.0}
& \meanstd{19.0}{3.5}
& \meanstd{30.7}{0.6}
& \meanstd{\underline{18.0}}{1.7}
& \meanstd{7.3}{1.5}
& \meanstd{14.7}{0.6}
& \meanstd{\underline{58.0}}{1.0}
& \meanstd{37.3}{2.5}
& \meanstd{16.0}{0.0} \\

Two-tower + alignment
& \meanstd{\underline{75.7}}{0.6}
& \meanstd{22.7}{4.5}
& \meanstd{\underline{57.0}}{1.0}
& \meanstd{\textbf{19.0}}{0.0}
& \meanstd{\textbf{14.3}}{0.6}
& \meanstd{\textbf{19.0}}{0.0}
& \meanstd{\textbf{71.0}}{0.0}
& \meanstd{\underline{64.0}}{0.0}
& \meanstd{\underline{42.3}}{4.7} \\
\bottomrule
\end{tabular}

\end{table*}

\subsection{Cross-Modal Features Occur Across Datasets}
\label{sec:exp_discovery}
To address Q1, we ask whether individual SAE features encode the same object semantics at both image and text positions, rather than expressing distinct, modality-specific semantics within a shared residual stream. For this, we apply our annotation-grounded discovery protocol independently to each model-dataset pair and identify the features that satisfy our cross-modal criteria. \cref{tab:models_datasets} reports the number of concepts with at least one qualifying cross-modal feature (\#~CM).
To assess their detection performance, we additionally report the number of concepts for which at least one of the candidates achieves a held-out $F_1>0.80$ in each modality (\#~Img., \#~Text), indicating how reliably the candidates detect their associated concepts, respectively.

With a single SAE, we recover high-quality cross-modal features from the VLM without explicitly regularizing for cross-modal alignment. These features emerge across all evaluated models and cover nearly all semantic categories, with many achieving strong detection performance in both image and text inputs. This is striking since the SAE is not trained to align modalities. The shared features, therefore, reveal that the VLM itself has already organized visual and textual representations around common semantic concepts.

On COCOLogic-V2, for example, these features cover 73--78 of the 80 concepts across models (full counts in \cref{tab:models_datasets}). The missing ones are likely objects that COCO captions rarely name, or name only loosely, such as ``ball'' for a sports ball. The selected representatives also retain category selectivity on held-out images. Macro $F_1$ ranges from $0.670$ to $0.795$ on COCOLogic-V2, $0.781$ to $0.859$ on Pascal VOC, and $0.826$ to $0.873$ on Open Images (\textit{cf.} \cref{tab:multivlm-coco,tab:multivlm-voc,tab:multivlm-oi}). %
We further examine the spatial localization of the visual responses in \cref{app:metrics,app:grounding}, and the localization of textual responses at concept mentions in \cref{app:lexical}.

Feature quality varies across models and checkpoints. In particular, the instruction-tuned Gemma checkpoints generally achieve stronger held-out detection performance than their pretrained or base counterparts. However, these comparisons do not isolate the effects of multimodal training. We further examine cross-dataset transfer in \cref{sec:exp_featuretransfer}.

Overall, cross-modal features are consistently recovered across the evaluated VLMs and datasets and exhibit strong category selectivity. We therefore answer Q1 affirmatively.

\subsection{Shared Features Without Explicit Alignment}
\label{sec:exp_alignment}

To address Q2, we ask whether explicit cross-modal alignment improves the recovery of cross-modal features. Prior work encourages correspondence between image and text representations using an alignment loss in a two-tower SAE architecture (JSAE)~\citep{shu2026steering}. To understand how separate SAE implementations and additional alignment losses influence the occurrence of cross-modal features, we compare the shared mixed SAE and token-level JSAEs with and without alignment (\cref{tab:alignment-main}) on Qwen3-VL-2B-Instruct. 

Alignment improves the two-tower SAE over its unaligned counterpart, raising COCOLogic-V2 coverage from 59.3 to 75.7 concepts, but its held-out image-detection $F_1$ remains below that of the shared SAE on all three datasets (\cref{tab:jsae}). On three further backbones, the aligned two-tower SAE never exceeds the shared SAE in \#~Img.\ or in held-out $F_1$ (\cref{app:alignment-backbones}). Adding the loss to the shared SAE leaves the number of concepts with cross-modal features unchanged and slightly lowers held-out $F_1$ on all three datasets. Explicit alignment is therefore helpful when the modalities use separate dictionaries, but is not required to recover cross-modal features in a shared SAE.
Additional comparisons with the pooled formulation are reported in \cref{app:alignment}.

\begin{figure}[t]
\centering
\includegraphics[width=\linewidth]{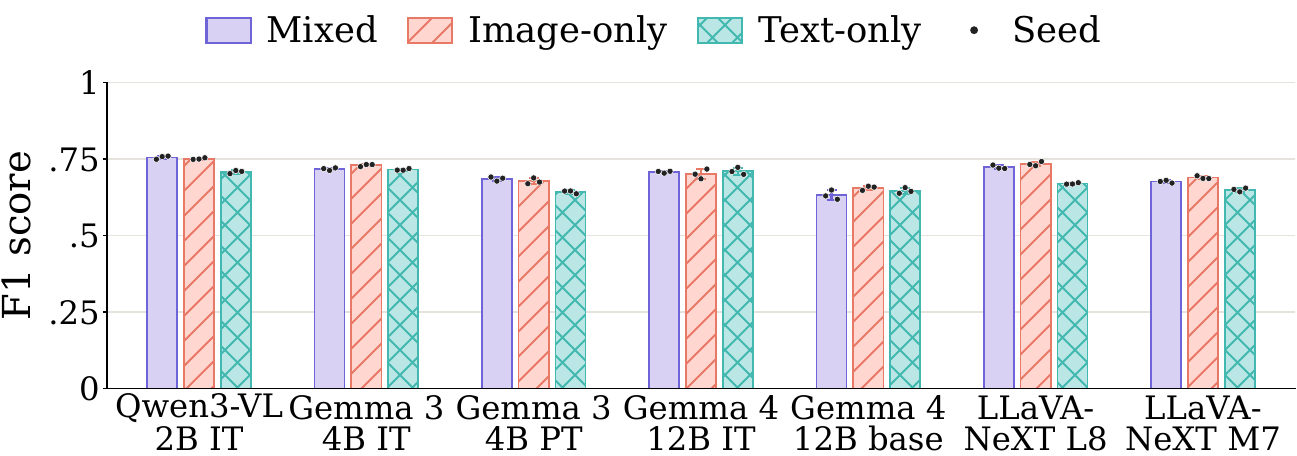}
\caption{\textbf{Effect of SAE training modality.} F1 scores on COCOLogic-V2 were compared across the three different training modalities, mixed, image-only, and text-only, with no large impacts visible. More results and details on the other datasets can be found in~\cref{tab:multivlm-coco,tab:multivlm-voc,tab:multivlm-oi}.}
\label{fig:training-modality}
\end{figure}

\subsection{Cross-Modal Features from Unimodal SAEs}
\label{sec:exp_training-input}

Prior results show that SAEs trained on VLMs learn cross-modal features when trained on mixed image-text activations. To study how training modality affects the emergence and recovery of these features (Q3), we compare, across seven VLMs, SAEs trained on mixed activations versus image-only or text-only activations. This tests whether cross-modal feature recovery requires joint multimodal exposure or can arise from single-modality training. We also test if pretrained SAEs continue to recover cross-modal features without retraining on multimodal activations.

\textbf{Training modality.}
For each checkpoint, we compare the mixed SAE with otherwise matched SAEs trained only on image positions or only on text positions. We report the Macro F1 scores for all 80 categories of COCOLogic-V2 in \cref{fig:training-modality}. All three training conditions recover qualifying cross-modal features on every backbone. No training modality consistently performs best. Mixed or image-trained SAEs achieve the highest $F_1$ for six of seven checkpoints on COCOLogic-V2, whereas text-trained SAEs perform best for five of seven checkpoints on Pascal VOC and three of seven on Open Images  (\cref{tab:multivlm-voc,tab:multivlm-oi}).
We also evaluate direct transfer of two off-the-shelf SAEs trained on text-only language models (Qwen-Scope~\citep{deng2026qwen}, Gemma Scope~2~\citep{mcdougall2025gemmascope2}) to their corresponding VLMs. We find they still expose cross-modal features without retraining on VLM activations (see \cref{app:transfer}).
This shows that emergence of cross-modal features does not require joint exposure to image and text activations during SAE training, although detection performance depends on backbone and dataset. Since an SAE that sees only one modality still finds them, these directions are likely already present in the VLM residual stream.\looseness=-1

\subsection{Steering Across Modalities}
\label{sec:exp_steering}

\begin{figure}[t]
    \centering
    \begin{subfigure}{\linewidth}
        \centering
        \includegraphics[width=\linewidth]{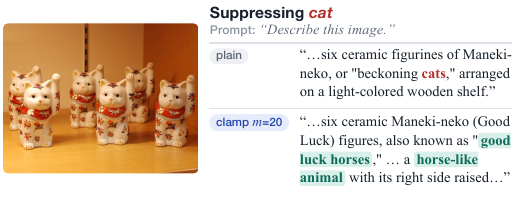}
        \label{fig:suppress-cat}
    \end{subfigure}
    \vspace{2pt}
    \begin{subfigure}{\linewidth}
        \centering
        \includegraphics[width=\linewidth]{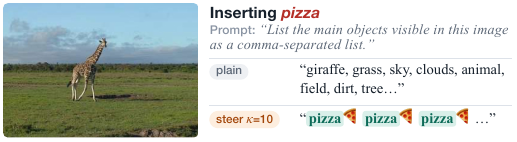}
        \label{fig:steering-pizza}
    \end{subfigure}
    \caption{\textbf{Controlling a concept with its cross-modal features.} Top: clamping the five \emph{cat} candidates (clamp) or subtracting the \emph{cat} direction (steer) makes the model name different animal.
Bottom: adding the \emph{pizza} direction introduces pizza for an image without it. More examples in \cref{app:suppression}.}
    \label{fig:steering-results}
\end{figure}

To address Q4, we investigate whether cross-modal features can be used to steer model generation.
For this, we add each candidate's decoder direction during prefill and generation on held-out images whose annotations exclude the target concept (\cref{sec:method_steering}) and measure newly introduced target mentions with two scorers: \emph{Regex}, a whole-word match, and the more inclusive \emph{Regex+Judge}, which also accepts mentions that a language-model judge recognizes, such as synonyms or translations (examples in \cref{fig:steering-results}).

For each concept, we steer all five retained candidates individually. Since the latent that detects a concept best need not be the one whose direction steers most strongly~\citep{templeton2024scaling}, we treat the frozen top-five set as the unit of analysis and select the direction with the strongest Regex steering result; the Regex+Judge score is measured on that same direction. Complete three-seed cross-dataset results, calibration choices, and paired controls are reported in \cref{app:expanded-steering-results}.

Across seven models and three datasets, cross-modal feature directions successfully introduce target concepts into generated descriptions, although steering effectiveness varies substantially across backbones (\textit{cf.} \cref{tab:steering-coco-best-five,tab:steering-voc-best-five,tab:steering-openimages-best-five}). Qwen3-VL-2B and both LLaVA-NeXT models consistently achieve strong results, with their best SAE training configurations reaching Regex steering rates of 68.8--83.4\% across datasets. In contrast, Gemma~4 12B exhibits substantially weaker steering, particularly in its base variant, which reaches only 8.5--18.8\%. Gemma~3 4B IT also performs well, consistently outperforming its pretrained counterpart. Notably, effective steering does not require mixed-modality SAE training: image-only and text-only SAEs also yield successful interventions. These findings indicate that cross-modal features provide actionable directions for controlling generation, although their effectiveness depends on the underlying VLM.

We further investigate whether cross-modal features can suppress concepts already present in generated descriptions (\textit{cf.} \cref{app:suppression} for details). On Qwen3-VL-2B, clamping the five frozen candidates at $m=20$ removes the target concept from 67.9\% of image descriptions while retaining 90.7\% of other mentioned categories (\cref{tab:suppression-dev}). Similar results hold for object-listing prompts, with 66.8\% removal and 88.8\% retention. In contrast, subtracting a fixed steering direction exhibits a less favorable trade-off: at $\kappa=10$, it achieves 60.5\% removal but retains only 76.5\% of other categories, while stronger interventions further degrade the description. 

Together, these results answer Q4 affirmatively: cross-modal features enable control over model generation, allowing concepts to be introduced or selectively suppressed while largely preserving other concepts in the output.
\subsection{Cross-Modal Decision Trees}
\label{sec:exp_composition}

Having shown that cross-modal features can steer model generation, we next investigate whether SAE representations also support interpretable downstream classification (Q5). To this end, we introduce Cross-Modal Decision Trees (XDTs), which learn decision rules over max-pooled SAE activations.

We evaluate XDTs on COCOLogic-V2~\citep{steinmann2026cocologicv2}, which defines ten binary classification tasks based on Boolean rules over COCO categories (\textit{cf.} \cref{tab:cocologic-rules}). For example, the rule \emph{Signal and Ride} requires a \emph{traffic light} together with at least one of \emph{bicycle}, \emph{bus}, or \emph{train} object.

For each rule, we train a depth-4 decision tree on max-pooled SAE activations from image-only forward passes of Qwen3-VL-2B, using the full SAE dictionary. 
XDTs achieve $90.7$\% balanced accuracy on the full test set and $73.7$\% on challenging near-boundary negatives, demonstrating that SAE activations 
support the prediction of labels defined by compositional object category rules
(\cref{app:composition} for details).

\begin{figure}[t]
    \centering
    \includegraphics[width=\linewidth, trim=10 10 10 10, clip]{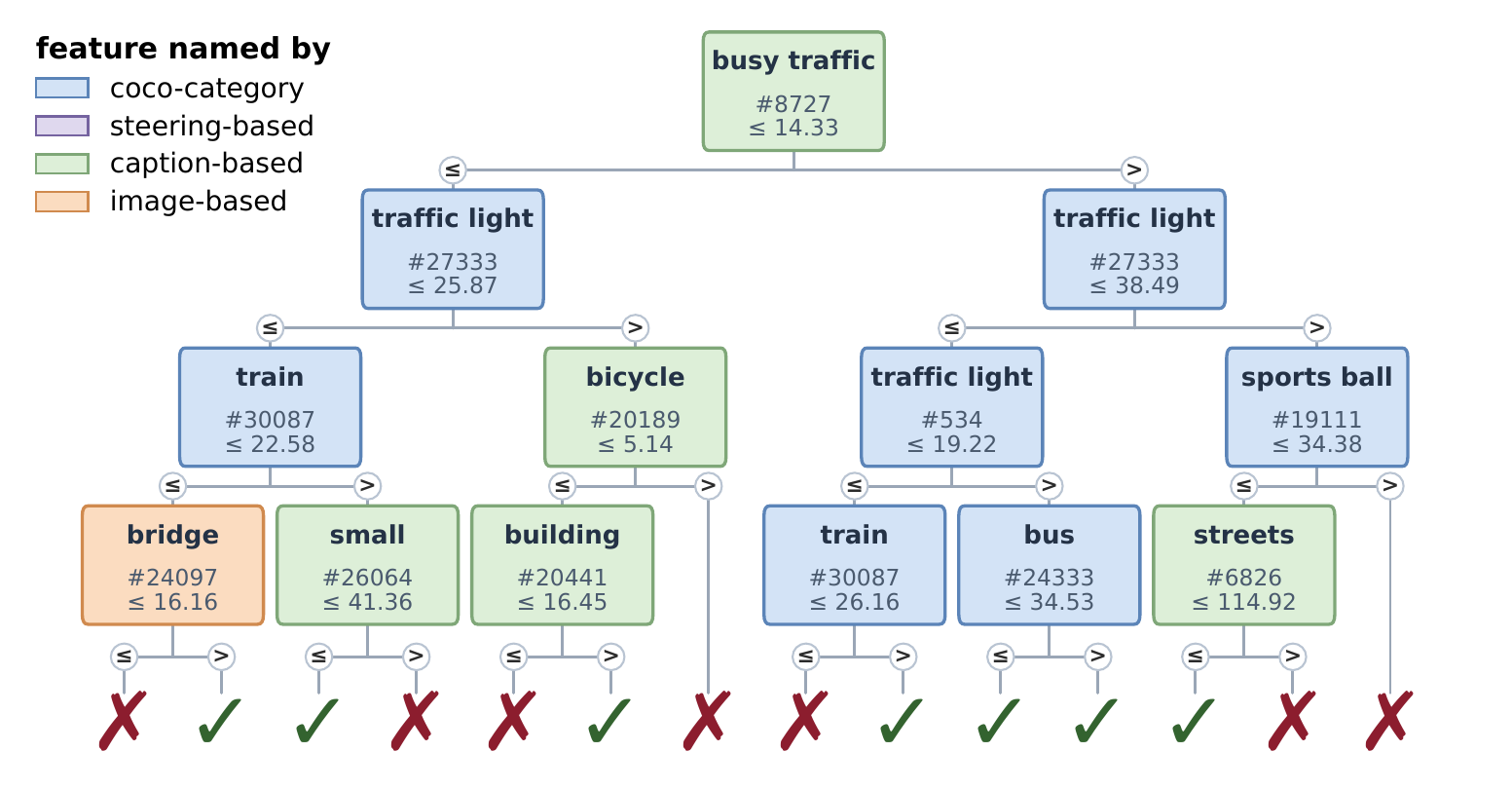}
    \caption{
    \textbf{Example XDT fit on the full SAE dictionary for the rule \emph{Signal and Ride}.}
    It splits first on a \emph{busy traffic} feature and then tests the cross-modal \emph{traffic light} and \emph{train} features, with a \emph{bicycle} feature further down; all three are categories in the underlying rule.}
    \label{fig:cocologic-tree}
\end{figure}

The cross-modal nature of the SAE features allows us to interpret the decision trees in terms of semantic concepts, as illustrated in \cref{fig:cocologic-tree}. Across the ten trees, $24$ split nodes ($20$ distinct features) correspond to cross-modal features previously identified for COCO categories in \cref{tab:models_datasets}. A further $28$ selected features are cross-modal for broader concepts (e.g., \emph{busy traffic}, \emph{livestock}). 

To interpret the remaining features, we first examine their activating caption tokens, then their steering behavior, and finally their top-activating images when no cross-modal interpretation is available. 
Overall, we assign semantic labels to 98 of the 121 selected features, accounting for 97.7\% of the XDT's total feature importance.
Thus, features selected from \emph{visual} activations can largely be described in \emph{textual} terms, bridging visual representations and symbolic rules. 

These representations also make the learned decision logic easier to inspect, as demonstrated in the XDT for \emph{Signal and Ride} in \cref{fig:cocologic-tree}. Here, the relevant objects of the ground truth rule are explicitly considered in the final decision. We therefore answer Q5 affirmatively.

\section{Discussion}

Our results indicate that standard reconstruction SAEs can recover individual directions that are selective for the same concepts across vision and language, without requiring an explicit alignment objective. This phenomenon is robust across SAE training conditions, although correspondence strength varies across backbones and training setups, plausibly reflecting differences in the degree to which the two modalities are integrated within the VLM residual stream. Explicit alignment provides little consistent benefit when both modalities already share a dictionary, but it is useful when they are represented by separate dictionaries like in JSAEs.\looseness=-1

These findings suggest that cross-modal structure is already present in the residual stream and can be exposed through sparse decomposition. 
This provides a feature-level perspective on the Platonic Representation Hypothesis and its reassessment~\citep{huh2024platonic,groger2026revisiting}: rather than comparing representation spaces across models, we identify individual concept-selective directions shared between vision and language within a VLM. 
One possible explanation is that multimodal training encourages reuse of language-associated directions for visual representations, consistent with the stronger correspondence observed after multimodal finetuning in Gemma. 
Our qualitative analysis also suggests that annotation incompleteness makes the quantitative evaluation conservative. In annotation-negative examples, manual inspection reveals cases in which activations counted as false positives nevertheless localize to image regions related to the feature's associated concept (\textit{cf.}  \cref{app:qualitative-exp-crossmodal}).

Steering and rule learning experiments demonstrate the practical utility of cross-modal features. Selected decoder directions enable concept-specific control over generation, while COCOLogic XDTs recover Boolean object-category rules from sparse activations. Together, these results establish cross-modal SAE features as descriptive units of representation, but also as actionable and interpretable interfaces for multimodal reasoning and intervention.

\textbf{Limitations \& Future Work.}
Our evaluation is restricted to annotated object categories and explicit lexical matches in captions, which can miss unmentioned objects, synonyms, and richer referring expressions. Image-side and text-side activations are obtained in separate pure passes, preventing direct image-conditioned leakage into the text scores; however, this setup does not measure how category representations change when images and captions are jointly contextualized.

We train SAEs at one late layer per model, although a sweep across six layers of one backbone finds comparable cross-modal coverage (\cref{app:layers}). Results also vary little across three SAE training seeds.
Steering shows that selected directions are sufficient to influence generation, but zero-ablating them rarely removes their category (\cref{sec:exp_steering}), so the model does not depend on them alone. 

Finally, incomplete annotations can cause semantically correct activations to be counted as false positives. Future work could extend the evaluation beyond annotated objects using open-vocabulary matching and automatic segmentation, study when shared directions emerge during multimodal training, and explore their use in activation-based and neuro-symbolic reasoning~\citep{helff2025activationreasoning, wust2026synthesizing}.

\section{Conclusion}
We find that standard SAEs are able to discover individual feature directions that vision and language share inside generative VLMs. In all seven models and three datasets we study, such features are found for over 90\% of object categories and stay selective on held-out data. They appear without an alignment objective and even when the SAE is trained on only one modality, which suggests that the shared directions are already present within the VLM. The same features can steer the generation towards a category or suppress it, and they serve as readable splits in cross-modal decision trees. 
Thus, a standard SAE thus provides a common unit for analyzing and controlling object concepts within state-of-the-art VLMs, whether it is seen or named.

\section*{LLM Usage Statement}
We used generative AI tools, including OpenAI's ChatGPT and Anthropic's Claude, to assist with drafting and revising the manuscript, improving its organization and readability, and preparing LaTeX tables and scientific figures.
As part of the experimental pipeline, we used Gemma-3-27B-Instruct (\url{https://huggingface.co/google/gemma-3-27b-it}) to generate captions for Pascal VOC 2012 and Qwen3-32B (\url{https://huggingface.co/Qwen/Qwen3-32B}) as a language-model judge to assess newly introduced target-related content in the steering outputs.
These experimental uses are described in the dataset setup and steering evaluation protocol.
The authors take full responsibility for the final manuscript, including its methodology, analyses, results, conclusions, and any content or artifacts prepared with generative AI assistance.
For coding, we used the assistance of OpenAI's Codex and Anthropic's Claude. 
The authors reviewed and revised the AI-assisted text and code and checked the reported numerical values and visualizations against the underlying experimental outputs.

\section*{Acknowledgments}
This work was supported by the German Federal Ministry for Economic Affairs and Energy (BMWE) through the project EU-SAI: Souveräne KI für Europa (grant no.~13IPC040G).
We gratefully acknowledge support from the hessian.AI Service Center (funded by the Federal Ministry of Research, Technology and Space, BMFTR, grant no.~16IS22091) and the hessian.AI Innovation Lab (funded by the Hessian Ministry for Digital Strategy and Innovation, grant no.~S-DIW04/0013/003).
This work also benefited from the support of the Cluster of Excellence ``Reasonable Artificial Intelligence'' (RAI), funded by the Deutsche Forschungsgemeinschaft (DFG, German Research Foundation) under Germany's Excellence Strategy -- EXC 3057/1 -- 533677015.
The project received additional support from the RMU Initiativfonds through the initiative ``Bridging Fields in Creativity Research: Towards a Mechanistic Understanding of the Creative Process''.
{
    \small
    \bibliographystyle{ieeenat_fullname}
    \bibliography{iclr2027_conference}
}

\appendix 

\crefalias{section}{appendix}
\crefalias{subsection}{subappendix}
\crefalias{subsubsection}{subsubappendix}

\input{cvpr_sec/X_suppl}
\end{document}

%% file: cvpr_preamble.tex
\usepackage{microtype}

%% file: math_commands.tex
\usepackage{amsmath,amsfonts,bm}

\def\eqref#1{equation~\ref{#1}}

\def\1{\bm{1}}

\DeclareMathAlphabet{\mathsfit}{\encodingdefault}{\sfdefault}{m}{sl}
\SetMathAlphabet{\mathsfit}{bold}{\encodingdefault}{\sfdefault}{bx}{n}

%% file: cvpr_sec/X_suppl.tex
\makeatletter
\let\cref@old@constructprefix\cref@constructprefix
\def\cref@constructprefix#1#2{%
  \cref@old@constructprefix{#1}{#2}%
  \ifx#2\@empty
    \def#2{2147483647}%
  \else
    \edef#2{2147483647,#2}%
  \fi
}

\makeatother
\onecolumn

\begin{center}
  {\Large Supplementary Material\par}
  \vspace{1.0em}
\end{center}

\renewcommand{\topfraction}{0.9}
\renewcommand{\dbltopfraction}{0.9}
\renewcommand{\bottomfraction}{0.8}
\renewcommand{\textfraction}{0.07}
\renewcommand{\floatpagefraction}{0.8}
\renewcommand{\dblfloatpagefraction}{0.8}
\setcounter{topnumber}{3}
\setcounter{dbltopnumber}{3}
\setcounter{bottomnumber}{2}
\setcounter{totalnumber}{6}
\raggedbottom
\makeatletter
\setlength{\@fptop}{0pt}
\setlength{\@dblfptop}{0pt}
\makeatother

This supplementary material provides additional implementation details,
experimental results, and analyses supporting the main paper.
We first describe the experimental setup (\cref{app:setup}) and
the discovery protocol and evaluation metrics (\cref{app:protocol-metrics}).
We then present detailed results on cross-modal feature discovery
(\cref{app:q1}), explicit alignment (\cref{app:alignment}),
and SAE training conditions (\cref{app:training-conditions}).
Finally, we provide extended steering experiments
(\cref{app:steering}), Cross-modal Decision Tree analyses
(\cref{app:composition}), and visualizations of cross-modal features
(\cref{app:visualization}).

\section{Experimental Setup}
\label{app:setup}
This section details SAE training and the dataset preparation used throughout \cref{sec:experiments}.

\subsection{SAE Training and Configuration}
\label{app:training}
\textbf{Backbones and training arms.}
We study seven frozen vision--language backbones spanning three model families and both instruction-tuned and pretrained checkpoints: Qwen3-VL-2B-Instruct, Gemma~3 4B (IT and PT), Gemma~4 12B (IT and base), and LLaVA-NeXT with Llama~3 8B and Mistral 7B language backbones. For each backbone, we train one Top-$K$ SAE per activation arm: mixed, image-only, and text-only, using the same 400k paired examples. Every run uses $k=64$, a $16\times$ expansion, an effective batch size of $64$, and $6{,}250$ optimizer updates. Model-family processors and visual-token layouts remain family-specific. 
The explicit-alignment experiments are also restricted to this model.

\textbf{Architecture and optimization.}
Each SAE is a Top-$K$ autoencoder over its backbone's language-model hidden dimension $d$, with $m=16d$ latents, $K=64$ active latents per forward pass, and the AuxK auxiliary loss of \citet{gao2025scaling} to limit dead latents. Residual-stream activations are collected from a backbone-specific layer using a forward hook. The selected layers, hidden dimensions, and resulting dictionary widths are reported in \cref{tab:sae-config}. Activations are computed on the fly.

\textbf{Data.}
Every dictionary is trained on the same 400k-sample subset of the LLaVA-NeXT supervised fine-tuning corpus. We format each example using the corresponding backbone’s input template. Mixed SAEs are trained on both image and text positions, while image-only and text-only SAEs are restricted to the corresponding token positions. All dictionaries used in the main experiments are trained from scratch. \cref{app:transfer} separately evaluates off-the-shelf text SAEs from Qwen-Scope~\citep{deng2026qwen} and Gemma Scope~\citep{mcdougall2025gemmascope2} when applied without retraining.

\textbf{Schedule.}
We use Adam ($\beta=0.9/0.999$, $\epsilon=10^{-8}$, no weight decay), with the peak learning rate set for each dictionary using the $\propto 1/\sqrt{m}$ rule of \citet{gao2025scaling}. Training uses a 400-step linear warm-up followed by linear decay, gradient clipping at $1.0$, an effective batch size of $64$, and $6{,}250$ optimizer updates. Per-backbone raw batch sizes and gradient accumulation are reported in \cref{tab:sae-config}.

\textbf{Reconstruction.}
Reconstruction is reported as normalized mean squared error (NMSE), defined as the reconstruction error divided by the error of predicting the dataset mean.

\begin{table}[H]
\centering
\small
\setlength{\tabcolsep}{4pt}
\caption{\textbf{SAE configurations across VLM backbones.}
$d$ is the residual-stream width at the hooked layer and $m$ is the SAE dictionary width, with $m=16d$ throughout. Hook indices are zero-indexed. IT, PT, and base denote separate frozen VLM checkpoints and separate SAE training runs. Each checkpoint is trained with mixed, image-only, and text-only activation arms.}
\label{tab:sae-config}
\begin{tabular}{l l c r r c}
\toprule
VLM family & Checkpoint(s) & Hook & $d$ & $m$ & Raw batch $\times$ accum. \\
\midrule
Qwen3-VL 2B
& \href{https://huggingface.co/Qwen/Qwen3-VL-2B-Instruct}{Instruct}
& 21 & 2,048 & 32,768 & $8\times8$ \\

Gemma 3 4B
& \href{https://huggingface.co/google/gemma-3-4b-it}{IT},
\href{https://huggingface.co/google/gemma-3-4b-pt}{PT}
& 27 & 2,560 & 40,960 & $2\times32$ \\

Gemma 4 12B
& \href{https://huggingface.co/google/gemma-4-12b-it}{IT},
\href{https://huggingface.co/google/gemma-4-12b}{base}
& 41 & 3,840 & 61,440 & $1\times64$ \\

LLaVA-NeXT
& \href{https://huggingface.co/llava-hf/llama3-llava-next-8b-hf}{Llama 3 8B},
\href{https://huggingface.co/llava-hf/llava-v1.6-mistral-7b-hf}{Mistral 7B}
& 25 & 4,096 & 65,536 & $2\times32$ \\
\bottomrule
\end{tabular}
\end{table}
\begin{table}[htbp]
\centering
\small
\caption{\textbf{SAE configuration sweep on Qwen3-VL-2B-Instruct.}
The selected configuration is shown in bold and is used for the SAEs trained on all seven VLM checkpoints.}
\label{tab:sae_sweep}
\footnotesize
\setlength{\tabcolsep}{3pt}
\begin{tabular}{ccccccc}
\toprule
$K$ & Expansion & Dictionary & Data scale & NMSE & Dead & Dead \\
\midrule
\textbf{64} & \textbf{16} & \textbf{32,768} & \textbf{400k}
& \textbf{0.0322} & \textbf{314} & \textbf{0.96\%} \\
64 & 32 & 65,536 & 400k & 0.0328 & 365 & 0.56\% \\
128 & 64 & 131,072 & 200k & 0.0415 & 83 & 0.06\% \\
128 & 32 & 65,536 & 200k & 0.0387 & 9 & 0.01\% \\
64 & 16 & 32,768 & 200k & 0.0465 & 910 & 2.78\% \\
64 & 32 & 65,536 & 200k & 0.0490 & 4,534 & 6.92\% \\
32 & 32 & 65,536 & 200k & 0.0582 & 924 & 1.41\% \\
\bottomrule
\end{tabular}
\end{table}

\textbf{Configuration selection.} We select the SAE configuration based on a sweep conducted on Qwen3-VL-2B-Instruct (\cref{tab:sae_sweep}). The selected setting achieves the lowest NMSE among the evaluated configurations while keeping the fraction of dead latents below 1\%. We apply the same hyperparameters across all seven VLM checkpoints without further backbone-specific tuning.

\cref{tab:qwen-modalities} reports training diagnostics for the three Qwen3-VL-2B-Instruct activation arms, including reconstruction error, dead latents, and AuxK loss.

\begin{table}[htbp]
\centering
\footnotesize
\renewcommand{\arraystretch}{1.08}
\caption{\textbf{Qwen SAE training diagnostics.}
All three SAEs use $K=64$, 32,768 latents, and layer~21. Token counts are in millions; parentheses show vision/text tokens. The displayed component counts are rounded individually. $^{\dagger}$NMSE is computed on each arm's own token population and is not directly comparable across arms.}
\label{tab:qwen-modalities}
\setlength{\tabcolsep}{2pt}
\begin{tabular}{lccc}
\toprule
& \textbf{Mixed} & \textbf{Image} & \textbf{Text} \\
\midrule
Training tokens
& 177.0 $(103.9/73.1)$
& 103.9 $(103.9/0)$
& 73.1 $(0/73.1)$ \\
MSE
& 14.91 & 10.51 & 19.19 \\
NMSE$^{\dagger}$
& .032 & .139 & .019 \\
Dead latents
& 314 $(.96\%)$ & 101 $(.31\%)$ & 236 $(.72\%)$ \\
AuxK loss
& .100 & .176 & .056 \\
$L_0$
& 64.0 & 64.0 & 64.0 \\
\bottomrule
\end{tabular}

\end{table}

\FloatBarrier
\subsection{Pascal VOC Caption Generation}
\label{app:voc-caption-generation}
We generate captions for all 11{,}540 images in the Pascal VOC 2012 \texttt{trainval} set, covering both the selection (\texttt{train}) and evaluation (\texttt{val}) splits, using Gemma-3-27B-Instruct~\citep{gemma_2025}. The model is served through vLLM with tensor parallelism 2 and a maximum context length of 8{,}192 tokens. It receives the full JPEG image and the following prompt:
\begin{quote}\small\raggedright\ttfamily
Look at the image. Ground-truth annotated objects: \{objects\}.\\[2pt]
Write one caption of 10-20 words, in the style of COCO Captions (a single plain sentence about the scene).\\[2pt]
Rules:\\
  - Mention EVERY listed object category using its exact name as given (e.g.\ write "person"/"persons", never "people"; write "dining table", not just "table").\\
  - Do not mention objects that are not clearly visible in the image.\\
  - Plain prose only: no markdown, no bold/asterisks, no lists.\\
  - Output only the caption text, nothing else.
\end{quote}
The \textit{objects} field contains the image's annotated VOC categories and their instance counts, such as ``1 horse, 1 person''; ``2 persons''. We map the VOC class names \textit{aeroplane}, \textit{sofa}, \textit{tvmonitor}, \textit{diningtable}, and \textit{motorbike} to their COCO counterparts \textit{airplane}, \textit{couch}, \textit{tv}, \textit{dining table}, and \textit{motorcycle}. We sample at temperature $0.2$ with a limit of 80 new tokens and leave all remaining sampling parameters at their vLLM defaults.

Each generated caption is checked using a case-insensitive substring match. If any required category is absent, we regenerate the caption once after adding the missing category names to the prompt. This retry is required for 13 of the 11{,}540 images, and every final caption contains all annotated categories. Captions are generated once and held fixed across all VLM checkpoints, SAE training conditions, and selection and evaluation runs.

Because the captioner receives the ground-truth categories and is required to verbalize them, the Pascal VOC evaluation does not test robustness to naturally occurring caption omissions or lexical variation. It instead tests whether a feature responds to a controlled textual mention paired with the corresponding visual concept. VOC annotations provide the concept-presence labels and bounding boxes, while the generated captions are used only for the textual side of cross-modal feature discovery.

\FloatBarrier
\subsection{Open Images Class Correspondences}
\label{app:OpenImages-mapping}
We use fixed correspondences between COCO-Logic concepts and Open Images annotation classes. Most concepts match directly; minor naming differences are handled with fixed aliases, and \emph{sports ball} is represented by multiple Open Images ball classes. Overall, 63 mappings are direct, 16 use aliases, and one merges multiple labels. The full mapping is shown in \cref{tab:openimage-mapping}.

\begin{table}[H]
\centering
\scriptsize
\setlength{\tabcolsep}{3pt}
\renewcommand{\arraystretch}{0.92}
\caption{\textbf{COCOLogic--Open Images class correspondences.}
Most concepts match directly (\textbf{D}); \textbf{A} denotes a fixed alias and
\textbf{M} a mapping to multiple Open Images classes.}
\label{tab:openimage-mapping}

\begin{minipage}[t]{0.49\textwidth}
\centering
\begin{tabular}{@{}p{2.4cm}p{3.3cm}c@{}}
\toprule
COCOLogic & Open Images & \\
\midrule
person & Person & D \\
bicycle & Bicycle & D \\
car & Car & D \\
motorcycle & Motorcycle & D \\
airplane & Fixed-wing aircraft & A \\
bus & Bus & D \\
train & Train & D \\
truck & Truck & D \\
boat & Boat & D \\
traffic light & Traffic light & D \\
fire hydrant & Fire hydrant & D \\
stop sign & Stop sign & D \\
parking meter & Parking meter & D \\
bench & Bench & D \\
bird & Bird & D \\
cat & Cat & D \\
dog & Dog & D \\
horse & Horse & D \\
sheep & Sheep & D \\
cow & Cattle & A \\
elephant & Elephant & D \\
bear & Bear & D \\
zebra & Zebra & D \\
giraffe & Giraffe & D \\
backpack & Backpack & D \\
umbrella & Umbrella & D \\
handbag & Handbag & D \\
tie & Tie & D \\
suitcase & Suitcase & D \\
frisbee & Flying disc & A \\
skis & Ski & A \\
snowboard & Snowboard & D \\
sports ball & Ball classes$^\dagger$ & M \\
kite & Kite & D \\
baseball bat & Baseball bat & D \\
baseball glove & Baseball glove & D \\
skateboard & Skateboard & D \\
surfboard & Surfboard & D \\
tennis racket & Tennis racket & D \\
bottle & Bottle & D \\
\bottomrule
\end{tabular}
\end{minipage}
\hfill
\begin{minipage}[t]{0.49\textwidth}
\centering
\begin{tabular}{@{}p{2.4cm}p{3.3cm}c@{}}
\toprule
COCOLogic & Open Images & \\
\midrule
wine glass & Wine glass & D \\
cup & Coffee cup & A \\
fork & Fork & D \\
knife & Knife & D \\
spoon & Spoon & D \\
bowl & Bowl & D \\
banana & Banana & D \\
apple & Apple & D \\
sandwich & Sandwich & D \\
orange & Orange (fruit) & A \\
broccoli & Broccoli & D \\
carrot & Carrot & D \\
hot dog & Hot dog & D \\
pizza & Pizza & D \\
donut & Doughnut & A \\
cake & Cake & D \\
chair & Chair & D \\
couch & Couch & D \\
potted plant & Houseplant & A \\
bed & Bed & D \\
dining table & Table & A \\
toilet & Toilet & D \\
tv & Television & A \\
laptop & Laptop & D \\
mouse & Computer mouse & A \\
remote & Remote control & A \\
keyboard & Computer keyboard & A \\
cell phone & Mobile phone & A \\
microwave & Microwave oven & A \\
oven & Oven & D \\
toaster & Toaster & D \\
sink & Sink & D \\
refrigerator & Refrigerator & D \\
book & Book & D \\
clock & Clock & D \\
vase & Vase & D \\
scissors & Scissors & D \\
teddy bear & Teddy bear & D \\
hair drier & Hair dryer & A \\
toothbrush & Toothbrush & D \\
\bottomrule
\end{tabular}
\end{minipage}

\vspace{2pt}
\raggedright
\footnotesize
$^\dagger$ \emph{sports ball} maps to Ball (Object), Football, Tennis ball,
Golf ball, Cricket ball, Rugby ball, and Volleyball (Ball).
\end{table}

\clearpage
\begingroup
\setlength{\abovedisplayskip}{6pt plus 2pt minus 2pt}
\setlength{\belowdisplayskip}{6pt plus 2pt minus 2pt}
\setlength{\abovedisplayshortskip}{3pt plus 2pt}
\setlength{\belowdisplayshortskip}{4pt plus 2pt minus 2pt}
\section{Discovery Protocol and Evaluation Metrics}
\label{app:protocol-metrics}
This section gives the settings, ranking statistics, and metrics of the discovery and evaluation protocol in \cref{sec:method_discovery}, followed by a threshold-sensitivity analysis.

\subsection{Discovery Protocol: Thresholds and Settings}
\label{app:protocol}

\textbf{Relative activation threshold.}
We use $\tau=0.3$ for discovery. The active visual region $A_j(x)$ in Eq.~\eqref{eq:active-region} contains positions whose activation exceeds $30\%$ of the latent's maximum over visual positions in the same input. The textual response criterion uses the same relative coefficient at matched concept mentions. These within-input thresholds are distinct from the selection-split detection threshold defined in \cref{app:metrics}.

\textbf{Text-coverage floor.}
We set $\rho=0.1$. A qualifying latent must respond at matched concept mentions in at least $10\%$ of the eligible image--caption pairs: those whose image contains the concept and whose caption mentions it. This requirement applies in addition to positive visual and textual selectivity. Visual coverage enters candidate ranking but has no qualification floor.

\textbf{Per-category latent sets.}
Candidates are ranked as described in \cref{sec:method_discovery}. Only qualifying cross-modal latents enter a category's set, and its $N=5$ highest-ranked latents form the frozen candidates used in all later analyses. Categories without a qualifying latent are excluded.

\input{appendix_discovery_scores}

\FloatBarrier
\subsection{Visual Detection and Localization Metrics}
\label{app:metrics}
We evaluate selected latents through held-out concept detection and spatial localization. Cross-modal qualification uses visual and textual selectivity together with text coverage, as defined in \cref{sec:method_discovery}.

\textbf{Representative selection.}
For each concept, we select the latent with the highest selection-split $F_1$ among its five highest-ranked candidates, breaking ties by discovery rank. The representative and its detection threshold are then frozen before held-out evaluation. All reported detection and localization metrics use this same representative.

\textbf{Image-level detection.}
For latent $j$ and image $I$, we define the detection score as the maximum activation over image-patch positions:
\begin{equation}
a_j(I)
=
\max_{p\in\mathcal{P}(I)} z_j(p).
\label{eq:score}
\end{equation}
Text positions are excluded from pooling, and images with no activation at image positions receive score zero.

Because activation scales differ across latents, we use a relative detection threshold. Let $\mathcal{S}_c^+$ denote the selection-split images annotated as containing concept $c$. We define
\begin{equation}
\theta_{j,c}
=
\beta
\max_{I\in\mathcal{S}_c^+} a_j(I),
\qquad \beta=0.3.
\label{eq:theta}
\end{equation}
The threshold is determined on the selection split and applied unchanged to all held-out images:
\begin{equation}
\hat{y}_{j,c}(I)
=
\mathbf{1}\!\left[a_j(I)>\theta_{j,c}\right].
\label{eq:detect}
\end{equation}
With annotated concept presence as the positive class, we compute
\begin{equation}
\begin{aligned}
\mathrm{Precision}
&=
\frac{\mathrm{TP}}{\mathrm{TP}+\mathrm{FP}},
\qquad
\mathrm{Recall}
=
\frac{\mathrm{TP}}{\mathrm{TP}+\mathrm{FN}},\\
F_1
&=
\frac{2\,\mathrm{Precision}\,\mathrm{Recall}}
{\mathrm{Precision}+\mathrm{Recall}}.
\end{aligned}
\label{eq:prf}
\end{equation}
A metric with a zero denominator is assigned zero and retained in the macro average over concepts. COCOLogic and Pascal VOC concept-presence labels are derived from their object annotations. For Open Images, only image-concept pairs with verified positive or negative labels enter detection evaluation.

\textbf{Average precision.}
Average precision evaluates the ranking induced by the continuous image-level scores $a_j(I)$ without applying the fixed detection threshold. It is computed for the same frozen representative used for $F_1$ and the localization metrics.

\textbf{Spatial localization.}
We compare the active visual region $A_j(I)$ with the union of the concept's annotated bounding boxes, $R_c(I)$:
\begin{equation}
\mathrm{IoU}_{j,c}(I)
=
\frac{|A_j(I)\cap R_c(I)|}
{|A_j(I)\cup R_c(I)|}.
\end{equation}
The active region is constructed using the within-image relative threshold $\tau=0.3$. Mean IoU is computed over concept-containing images with a box annotation for $c$ on which the latent produces a nonempty active region. Images with no active region are excluded from the IoU average; detection recall separately captures how often the concept is detected across positive images. If no valid localization images are available for a concept, IoU is undefined.

\FloatBarrier
\subsection{Threshold Sensitivity}
\label{app:threshold_sweep}
The diagnostics in this section and in \cref{app:grounding} use a single training seed of the Qwen3-VL-2B mixed SAE with its frozen $F_1$ representatives. On the held-out COCOLogic-V2 images over the 76 concepts with a cross-modal representative, it reaches $F_1$/AP/IoU of .778/.835/.146, within 0.02 of the three-seed mean in \cref{tab:multivlm-coco} (.795/.851/.149).
The protocol uses three fixed thresholds with distinct roles: $\beta$ determines image-level detection, $\tau$ defines the spatial activation mask, and $\rho$ sets the text-coverage requirement for cross-modal qualification.

\textbf{Detection threshold $\beta$.}
We sweep $\beta$ while keeping the selected representatives fixed. The reported value $\beta=0.3$ gives the highest held-out $F_1$ among the tested values (\cref{tab:beta-sensitivity}). Average precision is unchanged because it does not depend on the detection threshold.

\begin{table}[htbp]
\centering
\footnotesize
\renewcommand{\arraystretch}{0.9}
\caption{\textbf{Sensitivity to the image-level detection threshold $\beta$.}
Qwen3-VL-2B mixed SAE, held-out COCOLogic-V2 images, 76 concepts with a cross-modal representative. The representative latents are kept fixed while $\beta$ is varied. The reported setting is marked with $^{\ast}$.}
\label{tab:beta-sensitivity}
\begin{tabular}{lrrr}
\toprule
$\beta$ & $F_1$ & P & AP \\
\midrule
0.1 & 0.338 & 0.223 & 0.835 \\
0.2 & 0.680 & 0.574 & 0.835 \\
0.3$^{\ast}$ & \textbf{0.778} & 0.752 & 0.835 \\
0.4 & 0.775 & 0.827 & 0.835 \\
0.5 & 0.735 & 0.886 & 0.835 \\
\bottomrule
\end{tabular}
\end{table}
\textbf{Discovery thresholds $\tau$ and $\rho$.}
We separately vary $\tau$ and $\rho$ while holding the other at its reported value. Across these sweeps, concept coverage remains fixed at 76, while the number of qualifying latent--concept pairs changes and the top-ranked latent remains largely stable (\cref{tab:threshold-sensitivity}). We use $\rho=0.1$ as a non-zero text-coverage requirement, filtering features supported only weakly on the text side while retaining the same concept coverage and top-ranked features observed across the sweep.

\begin{table}[htbp]
\centering
\footnotesize
\renewcommand{\arraystretch}{0.9}
\caption{\textbf{Sensitivity to the discovery thresholds $\tau$ and $\rho$.}
Qwen3-VL-2B mixed SAE, COCOLogic-V2 selection split. Each threshold is varied while the other is held at its reported value ($^{\ast}$). \textbf{Qualifying} denotes the number of qualifying latent--concept pairs, and \textbf{Top-1 changed} the fraction of concepts whose highest-ranked latent differs from the reported setting.}
\label{tab:threshold-sensitivity}
\begin{tabular}{lrrr}
\toprule
Value & Concepts & Qualifying & Top-1 changed \\
\midrule
\multicolumn{4}{l}{\emph{Varying $\tau$, $\rho=0.1$ fixed}} \\
\midrule
0.1 & 76 & 912 & 0.15 \\
0.2 & 76 & 896 & 0.11 \\
0.3$^{\ast}$ & 76 & 869 & 0.00 \\
0.4 & 76 & 836 & 0.09 \\
0.5 & 76 & 808 & 0.14 \\
\midrule
\multicolumn{4}{l}{\emph{Varying $\rho$, $\tau=0.3$ fixed}} \\
\midrule
0    & 76 & 1344 & 0.00 \\
0.05 & 76 & 952 & 0.00 \\
0.1$^{\ast}$ & 76 & 869 & 0.00 \\
0.2  & 76 & 782 & 0.00 \\
0.3  & 76 & 715 & 0.00 \\
\bottomrule
\end{tabular}
\end{table}
Varying $\tau$ changes the number of qualifying pairs only moderately, with at most $15\%$ of concepts changing their top-ranked latent. Varying $\rho$ has a larger effect on the number of qualifying pairs, from 1344 with no text-coverage requirement ($\rho=0$) to 715 at $\rho=0.3$, while leaving the top-ranked latent unchanged for every concept. Thus, the thresholds mainly affect how many features qualify rather than which concepts are recovered or which features rank highest. Because a latent can qualify for at most one category, these pair counts equal the number of qualifying latents. They also show that cross-modal features form a small part of the dictionary: at the reported thresholds, 869 of the 32{,}768 latents (2.7\%) qualify for a COCOLogic-V2 category, and at most 1{,}344 (4.1\%) across the sweep, compatible with most SAE concepts being dominated by one modality~\citep{papadimitriou2025linear}.
\endgroup

\clearpage
\section{Cross-Modal Features: Detailed Results}
\label{app:q1}
This section expands on Q1 (\cref{sec:exp_discovery}): full held-out results, cross-dataset recurrence, grounding and text-side diagnostics, and a layer sweep.

\subsection{Held-Out Results Across Models and Datasets}
\label{app:detailed_results}
We report held-out results across seven vision-language models, three datasets, and mixed-, image-, and text-trained SAE conditions. We evaluate on COCOLogic-V2, Pascal VOC 2012, and Open Images V7. COCOLogic-V2 covers the 80 COCO object concepts and uses COCO bounding-box annotations and human captions. Pascal VOC has no native captions, so we generate them once with Gemma-3-27B-Instruct and use the same captions for all checkpoints. Open Images uses Localized Narratives captions, and detection is evaluated only on image-concept pairs explicitly verified as present or absent.

Selection and evaluation are disjoint for every dataset. COCOLogic-V2 uses the \texttt{train2017}-based split for selection and the \texttt{val2017}-based split for evaluation; Pascal VOC uses the VOC2012 \texttt{train} and \texttt{val} partitions; and Open Images uses its validation and test splits. Discovery, candidate ranking, representative selection, and threshold fitting are performed only on the selection split and frozen before held-out evaluation. All reported metrics use the same $F_1$-selected representative for each concept.

Tables~\ref{tab:multivlm-coco},~\ref{tab:multivlm-voc},~\ref{tab:multivlm-oi} report held-out results across all seven models and three SAE training conditions. For each model and dataset, the left panel evaluates the three training conditions on their shared concept set, so the reported metrics are computed over the same concepts. The right panel reports zero-filled averages over the full concept inventory of that dataset, with concepts lacking a selected representative in a given condition contributing zero.

\begin{table}[H]
\centering
\scriptsize
\setlength{\tabcolsep}{3pt}
\caption{\textbf{COCOLogic held-out results across VLMs and SAE training conditions.}
For each seed, shared-set metrics are computed over the concept intersection of the mixed, image-trained, and text-trained SAEs. Full-inventory $F_1$ is the primary zero-filled endpoint. Entries are mean $\pm$ sample standard deviation over three seeds.}
\label{tab:multivlm-coco}
\begin{tabular}{llr rrr r}
\toprule
& & &
\multicolumn{3}{c}{Shared concepts}
& \multicolumn{1}{c}{Full inventory, zero-filled} \\
\cmidrule(lr){4-6}\cmidrule(lr){7-7}
Model & Training & $n$
& $F_1$ & AP & IoU
& $F_1$ \\
\midrule

Qwen3-VL-2B-Instruct
& Mixed & \meanstd{75.7}{0.6} & \meanstd{.795}{.007} & \meanstd{.851}{.011} & \meanstd{.149}{.006} & \meanstd{.756}{.006} \\
& Image-trained & \meanstd{75.7}{0.6} & \meanstd{.790}{.003} & \meanstd{.851}{.009} & \meanstd{.164}{.002} & \meanstd{.751}{.003} \\
& Text-trained & \meanstd{75.7}{0.6} & \meanstd{.749}{.002} & \meanstd{.819}{.002} & \meanstd{.135}{.003} & \meanstd{.708}{.005} \\
\addlinespace

Gemma 3 4B IT
& Mixed & \meanstd{78.0}{0.0} & \meanstd{.736}{.004} & \meanstd{.778}{.005} & \meanstd{.156}{.001} & \meanstd{.718}{.004} \\
& Image-trained & \meanstd{78.0}{0.0} & \meanstd{.749}{.004} & \meanstd{.777}{.004} & \meanstd{.151}{.007} & \meanstd{.730}{.004} \\
& Text-trained & \meanstd{78.0}{0.0} & \meanstd{.734}{.003} & \meanstd{.775}{.008} & \meanstd{.160}{.004} & \meanstd{.716}{.003} \\
\addlinespace

Gemma 3 4B PT
& Mixed & \meanstd{76.3}{0.6} & \meanstd{.712}{.006} & \meanstd{.750}{.006} & \meanstd{.162}{.007} & \meanstd{.686}{.007} \\
& Image-trained & \meanstd{76.3}{0.6} & \meanstd{.705}{.012} & \meanstd{.739}{.010} & \meanstd{.156}{.002} & \meanstd{.678}{.010} \\
& Text-trained & \meanstd{76.3}{0.6} & \meanstd{.668}{.006} & \meanstd{.722}{.010} & \meanstd{.165}{.003} & \meanstd{.643}{.005} \\
\addlinespace

Gemma 4 12B IT
& Mixed & \meanstd{77.7}{0.6} & \meanstd{.727}{.004} & \meanstd{.773}{.002} & \meanstd{.102}{.004} & \meanstd{.708}{.003} \\
& Image-trained & \meanstd{77.7}{0.6} & \meanstd{.719}{.017} & \meanstd{.772}{.006} & \meanstd{.097}{.003} & \meanstd{.701}{.016} \\
& Text-trained & \meanstd{77.7}{0.6} & \meanstd{.732}{.008} & \meanstd{.770}{.012} & \meanstd{.111}{.001} & \meanstd{.711}{.012} \\
\addlinespace

Gemma 4 12B base
& Mixed & \meanstd{75.3}{0.6} & \meanstd{.670}{.019} & \meanstd{.721}{.012} & \meanstd{.089}{.000} & \meanstd{.632}{.015} \\
& Image-trained & \meanstd{75.3}{0.6} & \meanstd{.685}{.006} & \meanstd{.726}{.006} & \meanstd{.084}{.002} & \meanstd{.656}{.007} \\
& Text-trained & \meanstd{75.3}{0.6} & \meanstd{.675}{.016} & \meanstd{.712}{.009} & \meanstd{.092}{.003} & \meanstd{.646}{.009} \\
\addlinespace

LLaVA-NeXT Llama 3 8B
& Mixed & \meanstd{76.0}{0.0} & \meanstd{.761}{.007} & \meanstd{.836}{.010} & \meanstd{.096}{.002} & \meanstd{.723}{.006} \\
& Image-trained & \meanstd{76.0}{0.0} & \meanstd{.773}{.008} & \meanstd{.842}{.001} & \meanstd{.092}{.003} & \meanstd{.734}{.007} \\
& Text-trained & \meanstd{76.0}{0.0} & \meanstd{.705}{.003} & \meanstd{.830}{.005} & \meanstd{.134}{.004} & \meanstd{.670}{.003} \\
\addlinespace

LLaVA-NeXT Mistral 7B
& Mixed & \meanstd{73.0}{0.0} & \meanstd{.741}{.005} & \meanstd{.815}{.003} & \meanstd{.134}{.005} & \meanstd{.676}{.004} \\
& Image-trained & \meanstd{73.0}{0.0} & \meanstd{.756}{.006} & \meanstd{.825}{.002} & \meanstd{.122}{.008} & \meanstd{.690}{.005} \\
& Text-trained & \meanstd{73.0}{0.0} & \meanstd{.712}{.007} & \meanstd{.805}{.003} & \meanstd{.189}{.001} & \meanstd{.650}{.006} \\
\bottomrule
\end{tabular}
\end{table}

\begin{table}[H]
\centering
\scriptsize
\setlength{\tabcolsep}{3pt}
\caption{\textbf{Pascal VOC held-out results across VLMs and SAE training conditions.}
For each seed, shared-set metrics are computed over the concept intersection of the mixed, image-trained, and text-trained SAEs. Full-inventory $F_1$ is the primary zero-filled endpoint. Entries are mean $\pm$ sample standard deviation over three seeds.}
\label{tab:multivlm-voc}
\begin{tabular}{llr rrr r}
\toprule
& & &
\multicolumn{3}{c}{Shared concepts}
& \multicolumn{1}{c}{Full inventory, zero-filled} \\
\cmidrule(lr){4-6}\cmidrule(lr){7-7}
Model & Training & $n$
& $F_1$ & AP & IoU
& $F_1$ \\
\midrule

Qwen3-VL-2B-Instruct
& Mixed & \meanstd{19.0}{0.0} & \meanstd{.859}{.012} & \meanstd{.911}{.003} & \meanstd{.107}{.009} & \meanstd{.816}{.011} \\
& Image-trained & \meanstd{19.0}{0.0} & \meanstd{.863}{.013} & \meanstd{.916}{.014} & \meanstd{.112}{.007} & \meanstd{.819}{.012} \\
& Text-trained & \meanstd{19.0}{0.0} & \meanstd{.855}{.008} & \meanstd{.891}{.005} & \meanstd{.114}{.006} & \meanstd{.812}{.008} \\
\addlinespace

Gemma 3 4B IT
& Mixed & \meanstd{20.0}{0.0} & \meanstd{.853}{.012} & \meanstd{.902}{.012} & \meanstd{.108}{.009} & \meanstd{.853}{.012} \\
& Image-trained & \meanstd{20.0}{0.0} & \meanstd{.868}{.007} & \meanstd{.913}{.004} & \meanstd{.120}{.013} & \meanstd{.868}{.007} \\
& Text-trained & \meanstd{20.0}{0.0} & \meanstd{.842}{.006} & \meanstd{.894}{.009} & \meanstd{.131}{.026} & \meanstd{.842}{.006} \\
\addlinespace

Gemma 3 4B PT
& Mixed & \meanstd{20.0}{0.0} & \meanstd{.831}{.012} & \meanstd{.884}{.007} & \meanstd{.153}{.011} & \meanstd{.831}{.012} \\
& Image-trained & \meanstd{20.0}{0.0} & \meanstd{.838}{.019} & \meanstd{.886}{.015} & \meanstd{.116}{.019} & \meanstd{.838}{.019} \\
& Text-trained & \meanstd{20.0}{0.0} & \meanstd{.819}{.009} & \meanstd{.882}{.007} & \meanstd{.193}{.017} & \meanstd{.819}{.009} \\
\addlinespace

Gemma 4 12B IT
& Mixed & \meanstd{20.0}{0.0} & \meanstd{.831}{.006} & \meanstd{.889}{.004} & \meanstd{.064}{.007} & \meanstd{.831}{.006} \\
& Image-trained & \meanstd{20.0}{0.0} & \meanstd{.841}{.011} & \meanstd{.895}{.013} & \meanstd{.054}{.010} & \meanstd{.841}{.011} \\
& Text-trained & \meanstd{20.0}{0.0} & \meanstd{.840}{.013} & \meanstd{.875}{.016} & \meanstd{.079}{.007} & \meanstd{.840}{.013} \\
\addlinespace

Gemma 4 12B base
& Mixed & \meanstd{20.0}{0.0} & \meanstd{.781}{.017} & \meanstd{.869}{.004} & \meanstd{.093}{.006} & \meanstd{.781}{.017} \\
& Image-trained & \meanstd{20.0}{0.0} & \meanstd{.814}{.017} & \meanstd{.872}{.006} & \meanstd{.070}{.007} & \meanstd{.814}{.017} \\
& Text-trained & \meanstd{20.0}{0.0} & \meanstd{.805}{.016} & \meanstd{.865}{.015} & \meanstd{.105}{.002} & \meanstd{.805}{.016} \\
\addlinespace

LLaVA-NeXT Llama 3 8B
& Mixed & \meanstd{19.0}{0.0} & \meanstd{.844}{.003} & \meanstd{.922}{.005} & \meanstd{.049}{.003} & \meanstd{.802}{.003} \\
& Image-trained & \meanstd{19.0}{0.0} & \meanstd{.851}{.003} & \meanstd{.924}{.000} & \meanstd{.054}{.007} & \meanstd{.808}{.003} \\
& Text-trained & \meanstd{19.0}{0.0} & \meanstd{.797}{.010} & \meanstd{.888}{.013} & \meanstd{.102}{.009} & \meanstd{.757}{.009} \\
\addlinespace

LLaVA-NeXT Mistral 7B
& Mixed & \meanstd{19.0}{0.0} & \meanstd{.801}{.016} & \meanstd{.886}{.011} & \meanstd{.086}{.019} & \meanstd{.761}{.015} \\
& Image-trained & \meanstd{19.0}{0.0} & \meanstd{.831}{.010} & \meanstd{.906}{.011} & \meanstd{.066}{.003} & \meanstd{.790}{.010} \\
& Text-trained & \meanstd{19.0}{0.0} & \meanstd{.788}{.012} & \meanstd{.851}{.021} & \meanstd{.154}{.018} & \meanstd{.749}{.012} \\
\bottomrule
\end{tabular}
\end{table}

\begin{table}[H]
\centering
\scriptsize
\setlength{\tabcolsep}{3pt}
\caption{\textbf{Open Images V7 held-out results across VLMs and SAE training conditions.}
For each seed, shared-set metrics are computed over the concept intersection of the mixed, image-trained, and text-trained SAEs. Full-inventory $F_1$ is the primary zero-filled endpoint over all 75 concepts. Entries are mean $\pm$ sample standard deviation over three seeds.}
\label{tab:multivlm-oi}
\begin{tabular}{llr rrr r}
\toprule
& & &
\multicolumn{3}{c}{Shared concepts}
& \multicolumn{1}{c}{Full inventory, zero-filled} \\
\cmidrule(lr){4-6}\cmidrule(lr){7-7}
Model & Training & $n$
& $F_1$ & AP & IoU
& $F_1$ \\
\midrule

Qwen3-VL-2B-Instruct
& Mixed & \meanstd{71.0}{0.0} & \meanstd{.873}{.003} & \meanstd{.931}{.004} & \meanstd{.074}{.007} & \meanstd{.826}{.002} \\
& Image-trained & \meanstd{71.0}{0.0} & \meanstd{.878}{.003} & \meanstd{.932}{.002} & \meanstd{.070}{.006} & \meanstd{.831}{.003} \\
& Text-trained & \meanstd{71.0}{0.0} & \meanstd{.879}{.003} & \meanstd{.928}{.004} & \meanstd{.075}{.002} & \meanstd{.833}{.003} \\
\addlinespace

Gemma 3 4B IT
& Mixed & \meanstd{73.7}{0.6} & \meanstd{.855}{.003} & \meanstd{.922}{.004} & \meanstd{.117}{.007} & \meanstd{.840}{.006} \\
& Image-trained & \meanstd{73.7}{0.6} & \meanstd{.852}{.003} & \meanstd{.922}{.002} & \meanstd{.111}{.009} & \meanstd{.840}{.003} \\
& Text-trained & \meanstd{73.7}{0.6} & \meanstd{.861}{.002} & \meanstd{.918}{.005} & \meanstd{.124}{.004} & \meanstd{.849}{.003} \\
\addlinespace

Gemma 3 4B PT
& Mixed & \meanstd{72.3}{1.2} & \meanstd{.832}{.002} & \meanstd{.908}{.001} & \meanstd{.131}{.005} & \meanstd{.817}{.004} \\
& Image-trained & \meanstd{72.3}{1.2} & \meanstd{.827}{.005} & \meanstd{.901}{.004} & \meanstd{.131}{.006} & \meanstd{.801}{.006} \\
& Text-trained & \meanstd{72.3}{1.2} & \meanstd{.830}{.004} & \meanstd{.897}{.003} & \meanstd{.156}{.007} & \meanstd{.811}{.010} \\
\addlinespace

Gemma 4 12B IT
& Mixed & \meanstd{74.0}{0.0} & \meanstd{.852}{.004} & \meanstd{.931}{.001} & \meanstd{.053}{.003} & \meanstd{.841}{.004} \\
& Image-trained & \meanstd{74.0}{0.0} & \meanstd{.850}{.005} & \meanstd{.930}{.005} & \meanstd{.056}{.005} & \meanstd{.839}{.005} \\
& Text-trained & \meanstd{74.0}{0.0} & \meanstd{.861}{.003} & \meanstd{.928}{.004} & \meanstd{.068}{.004} & \meanstd{.850}{.003} \\
\addlinespace

Gemma 4 12B base
& Mixed & \meanstd{73.0}{1.0} & \meanstd{.826}{.006} & \meanstd{.921}{.001} & \meanstd{.088}{.002} & \meanstd{.809}{.005} \\
& Image-trained & \meanstd{73.0}{1.0} & \meanstd{.829}{.010} & \meanstd{.923}{.003} & \meanstd{.081}{.003} & \meanstd{.807}{.006} \\
& Text-trained & \meanstd{73.0}{1.0} & \meanstd{.839}{.016} & \meanstd{.917}{.003} & \meanstd{.096}{.003} & \meanstd{.824}{.014} \\
\addlinespace

LLaVA-NeXT Llama 3 8B
& Mixed & \meanstd{70.7}{0.6} & \meanstd{.864}{.006} & \meanstd{.927}{.003} & \meanstd{.061}{.005} & \meanstd{.817}{.006} \\
& Image-trained & \meanstd{70.7}{0.6} & \meanstd{.865}{.004} & \meanstd{.934}{.003} & \meanstd{.059}{.003} & \meanstd{.818}{.003} \\
& Text-trained & \meanstd{70.7}{0.6} & \meanstd{.866}{.005} & \meanstd{.921}{.002} & \meanstd{.089}{.003} & \meanstd{.816}{.010} \\
\addlinespace

LLaVA-NeXT Mistral 7B
& Mixed & \meanstd{69.0}{0.0} & \meanstd{.852}{.003} & \meanstd{.919}{.003} & \meanstd{.093}{.003} & \meanstd{.784}{.003} \\
& Image-trained & \meanstd{69.0}{0.0} & \meanstd{.861}{.001} & \meanstd{.923}{.001} & \meanstd{.080}{.005} & \meanstd{.792}{.001} \\
& Text-trained & \meanstd{69.0}{0.0} & \meanstd{.867}{.001} & \meanstd{.915}{.002} & \meanstd{.132}{.007} & \meanstd{.798}{.001} \\
\bottomrule
\end{tabular}
\end{table}

\FloatBarrier
\subsection{Cross-Dataset Recurrence and Transfer}
\label{sec:exp_featuretransfer}
\label{app:rediscovery}
We test whether feature--concept associations persist across datasets using two complementary tests: recurrence and frozen transfer. 
Recurrence asks whether independent target-dataset discovery recovers at least
one of the five COCOLogic-selected candidates for a shared concept. Frozen
transfer instead applies the COCOLogic-selected representative and its
selection threshold unchanged to the target evaluation split, without target
discovery, reselection, or recalibration. All results below use mixed-trained
SAEs and report the mean and sample standard deviation over three seeds.

\begin{figure}[htbp]
    \centering
    \includegraphics[width=\linewidth]{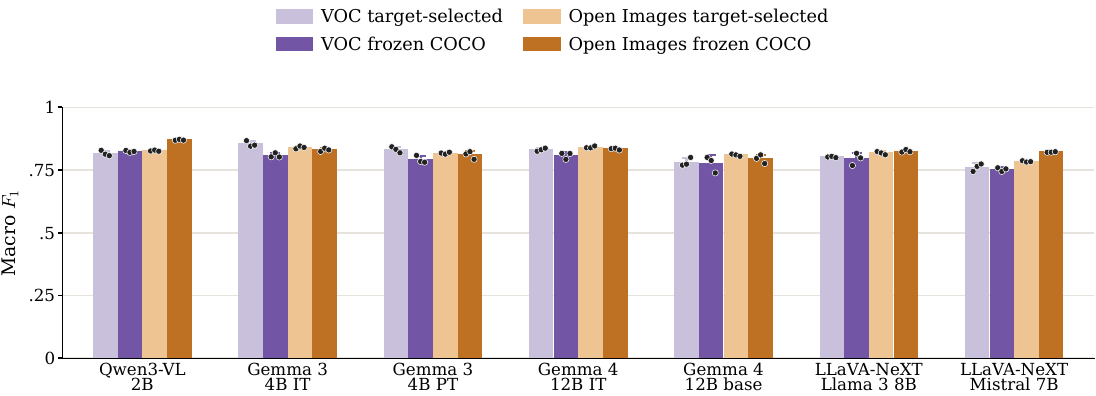}
    \caption{\textbf{Cross-dataset recurrence and frozen transfer.}
    Target-selected bars show full-inventory, zero-filled held-out $F_1$ after
    independent target-dataset selection; frozen-COCO bars apply the
    COCOLogic-selected representative and threshold unchanged. Black points
    show individual seeds and whiskers show sample standard deviation.}
    \label{fig:rediscovery}
\end{figure}

Across models, recurrence ranges from $90.0\%$ to $98.3\%$ on Pascal VOC and
from $89.8\%$ to $95.6\%$ on Open Images. Frozen-transfer macro $F_1$ ranges
from $.752$ to $.824$ on Pascal VOC and from $.794$ to $.870$ on Open Images.
\Cref{tab:generalization_rediscovery} reports the results for each backbone and target dataset.

\begin{table}[H]
\caption{\textbf{Independent discovery, recurrence, and frozen COCOLogic transfer.}
Discovery is the primary full-inventory, zero-filled held-out $F_1$ after
target-dataset selection. Frozen transfer applies the COCOLogic-selected
feature and threshold unchanged to compatible target concepts. Recurrence is
the fraction of target concepts whose top-five candidate set overlaps
COCOLogic's. Entries are mean $\pm$ sample standard deviation over three seeds.}
\label{tab:generalization_rediscovery}
\centering
\scriptsize
\setlength{\tabcolsep}{4pt}
\begin{tabular}{llccc}
\toprule
Model & Dataset & Discovery $F_1$ & Frozen-transfer $F_1$ & Top-5 recurrence \\
\midrule
Qwen3-VL-2B-Instruct & Pascal VOC & \meanstd{.816}{.011} & \meanstd{.824}{.004} & \meanstd{.950}{.000} \\
                     & Open Images V7 & \meanstd{.826}{.002} & \meanstd{.870}{.002} & \meanstd{.933}{.000} \\
\addlinespace
Gemma 3 4B IT & Pascal VOC & \meanstd{.853}{.012} & \meanstd{.807}{.009} & \meanstd{.983}{.029} \\
               & Open Images V7 & \meanstd{.840}{.006} & \meanstd{.830}{.006} & \meanstd{.956}{.015} \\
\addlinespace
Gemma 3 4B PT & Pascal VOC & \meanstd{.831}{.012} & \meanstd{.791}{.015} & \meanstd{.967}{.058} \\
               & Open Images V7 & \meanstd{.817}{.004} & \meanstd{.810}{.016} & \meanstd{.938}{.008} \\
\addlinespace
Gemma 4 12B IT & Pascal VOC & \meanstd{.831}{.006} & \meanstd{.808}{.014} & \meanstd{.983}{.029} \\
                & Open Images V7 & \meanstd{.841}{.004} & \meanstd{.834}{.004} & \meanstd{.942}{.015} \\
\addlinespace
Gemma 4 12B base & Pascal VOC & \meanstd{.781}{.017} & \meanstd{.775}{.033} & \meanstd{.900}{.000} \\
                  & Open Images V7 & \meanstd{.809}{.005} & \meanstd{.794}{.017} & \meanstd{.907}{.027} \\
\addlinespace
LLaVA-NeXT Llama 3 8B & Pascal VOC & \meanstd{.802}{.003} & \meanstd{.794}{.025} & \meanstd{.933}{.029} \\
                       & Open Images V7 & \meanstd{.817}{.006} & \meanstd{.825}{.005} & \meanstd{.916}{.008} \\
\addlinespace
LLaVA-NeXT Mistral 7B & Pascal VOC & \meanstd{.761}{.015} & \meanstd{.752}{.008} & \meanstd{.950}{.000} \\
                       & Open Images V7 & \meanstd{.784}{.003} & \meanstd{.821}{.001} & \meanstd{.898}{.008} \\
\bottomrule
\end{tabular}
\end{table}

Together, the two tests show persistence in both feature identity and
detection performance: independent discovery usually recovers overlapping
candidates, while frozen COCOLogic representatives remain predictive without
target-dataset reselection or recalibration.

\FloatBarrier
\subsection{Additional Grounding Diagnostics}
\label{app:grounding}
the same Qwen3-VL-2B mixed SAE and held-out evaluation set as in \cref{app:threshold_sweep}

\subsubsection{Spatial-Alignment Null}
A random-latent baseline tests whether the observed scores depend on selecting particular latent--category pairs, but it does not isolate spatial alignment within an image. We therefore construct a spatial null that keeps each latent's activation mask fixed while replacing the corresponding annotation with the union of same-category bounding boxes from another image. We project the reassigned boxes onto the patch grid of the image being evaluated. This preserves category-level object-size and position statistics while removing image-specific correspondence.
We repeat the reassignment $200$ times. For the cross-modal selection, the observed mean IoU is $0.146$, compared with $0.032$ under the spatial null, and the observed value exceeds the null for $73$ of the $76$ covered categories. The image-only selection shows the same pattern (\cref{tab:spatial-baseline}). These results indicate that the observed overlap cannot be explained only by where objects of a category tend to occur.

\begin{table}[htbp]
\caption{\textbf{Spatial-alignment null for grounding IoU.}
The activation mask is kept fixed while same-category bounding boxes are reassigned across images. ``Above null'' counts categories whose observed IoU exceeds the corresponding permutation baseline. Both rows use the same image+text-trained dictionary but different latent-selection procedures.}
\label{tab:spatial-baseline}
\centering
\footnotesize
\setlength{\tabcolsep}{3pt}
\begin{tabular}{lccc}
\toprule
Selection & Observed IoU & Spatial null & Above null \\
\midrule
Cross-modal selection & \textbf{0.146} & 0.032 & 73/76 \\
Image-only selection & \textbf{0.178} & 0.041 & 75/76 \\
\bottomrule
\end{tabular}
\end{table}

\subsubsection{Bounding Boxes versus Segmentation Masks}
COCO provides both bounding boxes and instance segmentation masks. We therefore rescore the same selected latents against segmentation masks to test whether the measured overlap is sensitive to the choice of annotation geometry. With bounding boxes, the mean IoU is $0.146$. With segmentation masks, it is $0.157$ when a patch counts as part of the object if it overlaps the mask at all, and $0.116$ when at least half of the patch must lie inside the mask (\cref{tab:seg-vs-box-iou}). The IoU stays in the same low range for both annotation types, so the modest grounding score is not specific to bounding-box annotations.
\begin{table}[htbp]
\caption{\textbf{Grounding IoU with bounding-box and segmentation-mask annotations.}
The same selected latents are evaluated against the two COCO annotation types on the same images. For masks, a patch belongs to the object if it overlaps the mask at all, or if at least 50\% of its area lies inside the mask.}
\label{tab:seg-vs-box-iou}
\centering
\small
\begin{tabular}{lc}
\toprule
Ground-truth annotation & IoU \\
\midrule
Bounding box & 0.146 \\
Segmentation mask (any overlap) & 0.157 \\
Segmentation mask ($\geq$50\% of patch) & 0.116 \\
\bottomrule
\end{tabular}
\end{table}

\FloatBarrier
\subsection{Lexical Mention Localization}
\label{app:lexical}

We test whether a latent localizes mentions of its associated concept in
captions. We match category names and their aliases at word boundaries.
Tokens within a matched mention are positive examples; all other caption
tokens are negative examples. We score each token individually, including
each subword of a multi-token mention, rather than pooling activations
across the mention. Only caption tokens are scored.

We report average precision (AP), precision, recall, and $F_1$.
AP treats tied activation scores as a group. For each category, lexical
AP uses the latent selected by image AP, while lexical precision, recall,
and $F_1$ use the latent selected by image $F_1$. Both latents are selected
on the image selection split. For the thresholded metrics, we fit the
activation threshold on the text selection split and apply it unchanged
to the held-out captions.

These metrics assess where a concept is named, not whether an object
shown in the image is mentioned at all. They also differ from grounded
lexical firing, which is measured only when the image contains the object
and its caption names it. Pascal VOC uses generated captions, and Open
Images uses Localized Narratives.
\Cref{tab:lexical-mention-representative-coco,tab:lexical-mention-representative-voc,tab:lexical-mention-representative-oi}
summarize the results. A dash indicates that the metric could not be
computed because too few mentions matched; it does not indicate a score
of zero.

\input{appendix_lexical_mention_tables}

\FloatBarrier
\subsection{Layer Sweep}
\label{app:layers}
\input{appendix_layer_sweep}

\clearpage
\section{Explicit Alignment: Full Comparison}
\label{app:alignment}
Our SAE uses a single dictionary shared by both modalities and is trained only to reconstruct activations; nothing in its objective encourages a latent to respond to the same concept in images and in text. \citet{shu2026steering} instead impose this correspondence, training one SAE per modality over a shared latent index and adding a cosine alignment loss,
\begin{equation}
\label{eq:align}
\mathcal{L}_{\text{align}} \;=\; \frac{1}{B}\sum_{b=1}^{B}\Bigl[\,1 - \cos\bigl(z_v^{(b)},\, z_t^{(b)}\bigr)\Bigr],
\end{equation}
where $z_v^{(b)}$ and $z_t^{(b)}$ are the image- and text-side codes of example $b$. Their formulation differs in one further respect: where we encode tokens individually, they mean-pool each modality first,
\begin{equation}
\label{eq:pool}
A_v \;=\; \frac{1}{N}\sum_{i=1}^{N} h_{v,i}, \qquad A_t \;=\; \frac{1}{M}\sum_{j=1}^{M} h_{t,j},
\end{equation}
where $h_{v,i}$ and $h_{t,j}$ are the residual-stream activations of the $N$ image and $M$ text tokens. 

To separate the alignment loss from pooling and from the use of separate dictionaries, we compare on Qwen3-VL-2B-Instruct the original pooled JSAE, a token-level two-tower variant that encodes individual tokens as our SAE does, and our shared SAE with the alignment loss added. Each construction with alignment uses $\lambda_a=1$, matching \citet{shu2026steering}; the two-tower constructions are also trained with $\lambda_a=0$ as unaligned controls. \Cref{tab:alignment-counts,tab:jsae} report concept counts and held-out detection on all three datasets.

\paragraph{Token-level two-tower.} Alignment has a large effect when the modalities use separate dictionaries. On COCOLogic-V2, qualifying pairs increase from 137.7 over 59.3 concepts without alignment to 672.3 over 75.7 concepts with alignment (means over three seeds), and held-out $F_1$/AP/IoU increase from .540/.558/.077 to .715/.795/.129. Coverage and $F_1$ also increase on Pascal VOC and Open Images.

\paragraph{Shared SAE with alignment.} The shared dictionary already recovers 869 qualifying pairs over 76 COCOLogic-V2 concepts without an alignment term. Adding alignment yields 853 pairs, with $F_1$/AP/IoU decreasing from .795/.851/.149 to .765/.821/.121; on Pascal VOC and Open Images it leaves the number of concepts unchanged and slightly lowers $F_1$. 

\paragraph{Original pooled JSAE.} The cross-modal rule is applied to one code per image and per caption, using the image labels and caption matching of the held-out evaluation. Alignment increases the number of concepts with a cross-modal feature on all three datasets, and on COCOLogic-V2 qualifying pairs increase from 35.0 over 24.3 concepts to 135.7 over 58.7 concepts. Held-out $F_1$, however, decreases on COCOLogic-V2 (.595 to .508) and Pascal VOC (.777 to .651) and increases on Open Images (.767 to .805). Even with alignment, the pooled JSAE has fewer concepts with a candidate reaching held-out $F_1>0.80$, in image or in caption-level detection, than either aligned token-level construction on every dataset (\cref{tab:alignment-counts}).

\begin{table}[H]
\centering
\caption{\textbf{Explicit alignment: concept counts, Qwen3-VL-2B.}
Columns as in \cref{tab:models_datasets}; the token-level rows repeat \cref{tab:alignment-main}. Pooled rows apply the cross-modal rule to one mean-pooled code per image and per caption, and their candidates are ranked by selection-split image specificity. Aligned rows use $\lambda_a=1$, the weight of \citet{shu2026steering}. Mean $\pm$ sample standard deviation over SAE training seeds.}
\label{tab:alignment-counts}
\footnotesize
\setlength{\tabcolsep}{3pt}
\begin{tabular}{l*{3}{ccc}}
\toprule
& \multicolumn{3}{c}{\textbf{COCOLogic-V2} (80)} &
\multicolumn{3}{c}{\textbf{Pascal VOC 2012} (20)} &
\multicolumn{3}{c}{\textbf{Open Images V7} (75)} \\
\cmidrule(lr){2-4}\cmidrule(lr){5-7}\cmidrule(lr){8-10}
\textbf{Construction} & \textbf{\# CM} & \textbf{\# Img.} & \textbf{\# Text} & \textbf{\# CM} & \textbf{\# Img.} & \textbf{\# Text} & \textbf{\# CM} & \textbf{\# Img.} & \textbf{\# Text} \\
\midrule
\multicolumn{10}{l}{\textit{Ours, token-level}} \\
\quad Shared SAE
& \meanstd{76.0}{0.0} & \meanstd{41.3}{0.6} & \meanstd{62.0}{1.7}
& \meanstd{19.0}{0.0} & \meanstd{13.0}{1.7} & \meanstd{18.7}{0.6}
& \meanstd{71.0}{0.0} & \meanstd{62.7}{0.6} & \meanstd{47.7}{1.5} \\
\quad Shared + alignment
& \meanstd{76.0}{0.0} & \meanstd{33.3}{2.1} & \meanstd{56.3}{1.5}
& \meanstd{19.0}{0.0} & \meanstd{12.7}{0.6} & \meanstd{19.0}{0.0}
& \meanstd{71.0}{0.0} & \meanstd{66.0}{1.0} & \meanstd{42.0}{1.0} \\
\midrule
\multicolumn{10}{l}{\textit{JSAE, token-level}} \\
\quad Two-tower, no alignment
& \meanstd{59.3}{4.0} & \meanstd{19.0}{3.5} & \meanstd{30.7}{0.6}
& \meanstd{18.0}{1.7} & \meanstd{7.3}{1.5} & \meanstd{14.7}{0.6}
& \meanstd{58.0}{1.0} & \meanstd{37.3}{2.5} & \meanstd{16.0}{0.0} \\
\quad Two-tower + alignment
& \meanstd{75.7}{0.6} & \meanstd{22.7}{4.5} & \meanstd{57.0}{1.0}
& \meanstd{19.0}{0.0} & \meanstd{14.3}{0.6} & \meanstd{19.0}{0.0}
& \meanstd{71.0}{0.0} & \meanstd{64.0}{0.0} & \meanstd{42.3}{4.7} \\
\midrule
\multicolumn{10}{l}{\textit{JSAE as published (pooled)}} \\
\quad Two-tower, no alignment
& \meanstd{24.3}{4.2} & \meanstd{2.7}{1.2} & \meanstd{4.0}{2.6}
& \meanstd{10.7}{0.6} & \meanstd{2.3}{1.5} & \meanstd{2.3}{2.1}
& \meanstd{16.0}{1.7} & \meanstd{2.7}{1.2} & \meanstd{0.7}{0.6} \\
\quad Two-tower + alignment
& \meanstd{58.7}{1.2} & \meanstd{13.0}{1.0} & \meanstd{12.7}{0.6}
& \meanstd{18.0}{0.0} & \meanstd{9.0}{1.0} & \meanstd{10.0}{0.0}
& \meanstd{56.0}{0.0} & \meanstd{23.7}{1.5} & \meanstd{2.3}{0.6} \\
\bottomrule
\end{tabular}
\end{table}

\begin{table}[H]
\centering
\caption{\textbf{Explicit alignment: held-out detection, Qwen3-VL-2B.}
$F_1$, AP and IoU of the $F_1$-selected representative on the held-out split, over the same concepts for every construction (number in header). Pooled rows use the image labels and caption matching of the held-out evaluation; pooled readout has no spatial activation map, so IoU is undefined (---). Aligned rows use $\lambda_a=1$. All rows report mean $\pm$ sample standard deviation over three training seeds.}
\label{tab:jsae}
\footnotesize
\setlength{\tabcolsep}{3pt}
\begin{tabular}{l*{3}{ccc}}
\toprule
& \multicolumn{3}{c}{\textbf{COCOLogic-V2} (76)} &
\multicolumn{3}{c}{\textbf{Pascal VOC 2012} (19)} &
\multicolumn{3}{c}{\textbf{Open Images V7} (71)} \\
\cmidrule(lr){2-4}\cmidrule(lr){5-7}\cmidrule(lr){8-10}
\textbf{Construction} & $F_1$ & AP & IoU & $F_1$ & AP & IoU & $F_1$ & AP & IoU \\
\midrule
\multicolumn{10}{l}{\textit{Ours, token-level}} \\
\quad Shared SAE
& \meanstd{.795}{.007} & \meanstd{.851}{.011} & \meanstd{.149}{.006}
& \meanstd{.859}{.012} & \meanstd{.911}{.003} & \meanstd{.107}{.009}
& \meanstd{.873}{.003} & \meanstd{.931}{.004} & \meanstd{.074}{.007} \\
\quad Shared + alignment
& \meanstd{.765}{.006} & \meanstd{.821}{.009} & \meanstd{.121}{.003}
& \meanstd{.852}{.008} & \meanstd{.894}{.007} & \meanstd{.074}{.002}
& \meanstd{.878}{.003} & \meanstd{.920}{.003} & \meanstd{.064}{.001} \\
\midrule
\multicolumn{10}{l}{\textit{JSAE, token-level}} \\
\quad Two-tower, no alignment
& \meanstd{.540}{.041} & \meanstd{.558}{.041} & \meanstd{.077}{.004}
& \meanstd{.677}{.038} & \meanstd{.699}{.053} & \meanstd{.065}{.005}
& \meanstd{.766}{.026} & \meanstd{.862}{.011} & \meanstd{.052}{.004} \\
\quad Two-tower + alignment
& \meanstd{.715}{.006} & \meanstd{.795}{.011} & \meanstd{.129}{.006}
& \meanstd{.841}{.020} & \meanstd{.908}{.012} & \meanstd{.103}{.015}
& \meanstd{.876}{.003} & \meanstd{.914}{.002} & \meanstd{.077}{.005} \\
\midrule
\multicolumn{10}{l}{\textit{JSAE as published (pooled)}} \\
\quad Two-tower, no alignment
& \meanstd{.595}{.005} & \meanstd{.667}{.015} & ---
& \meanstd{.777}{.004} & \meanstd{.880}{.017} & ---
& \meanstd{.767}{.013} & \meanstd{.880}{.005} & --- \\
\quad Two-tower + alignment
& \meanstd{.508}{.002} & \meanstd{.565}{.020} & ---
& \meanstd{.651}{.019} & \meanstd{.709}{.016} & ---
& \meanstd{.805}{.001} & \meanstd{.820}{.008} & --- \\
\bottomrule
\end{tabular}
\end{table}

\FloatBarrier
\subsection{Other Backbones}
\label{app:alignment-backbones}
\cref{tab:jsae-c1-multimodel} repeats the comparison between the shared SAE and the aligned two-tower SAE on Gemma~3 4B IT, Gemma~4 12B IT and LLaVA-NeXT Mistral~7B. On every backbone and dataset, the two-tower SAE matches or falls below the shared SAE in held-out image and lexical-mention $F_1$. The two are close on the Gemma models (largest gap 0.055), whereas on LLaVA-NeXT the two-tower SAE is lower by 0.07--0.27 and covers fewer concepts.

\input{JSAE_additional_results}

\clearpage
\section{SAE Training Conditions}
\label{app:training-conditions}
This section expands on Q3 (\cref{sec:exp_training-input}).

\subsection{Effect of SAE Training Modality}
\label{app:training-modality}
\begin{figure}[htbp]
\centering
\includegraphics[width=0.7\textwidth]{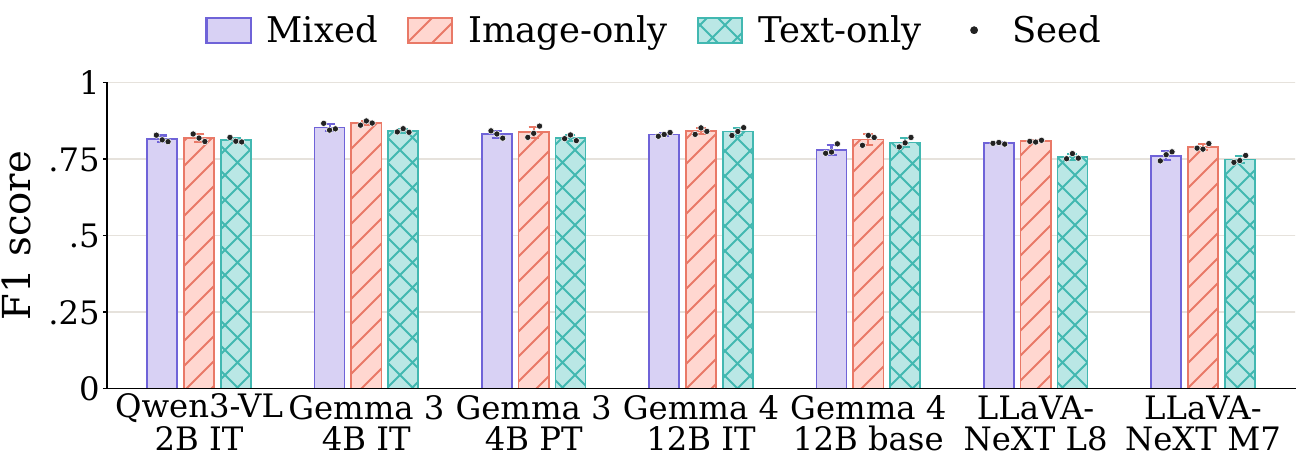}
\caption{\textbf{Effect of SAE training modality on Pascal VOC 2012.}
Held-out macro $F_1$ across the seven VLM checkpoints for SAEs trained on mixed,
image-only, or text-only activations. Representatives are selected on VOC
\texttt{train} and evaluated on \texttt{val}.}
\label{fig:training-modality-voc}
\end{figure}

\begin{figure}[htbp]
\centering
\includegraphics[width=0.7\textwidth]{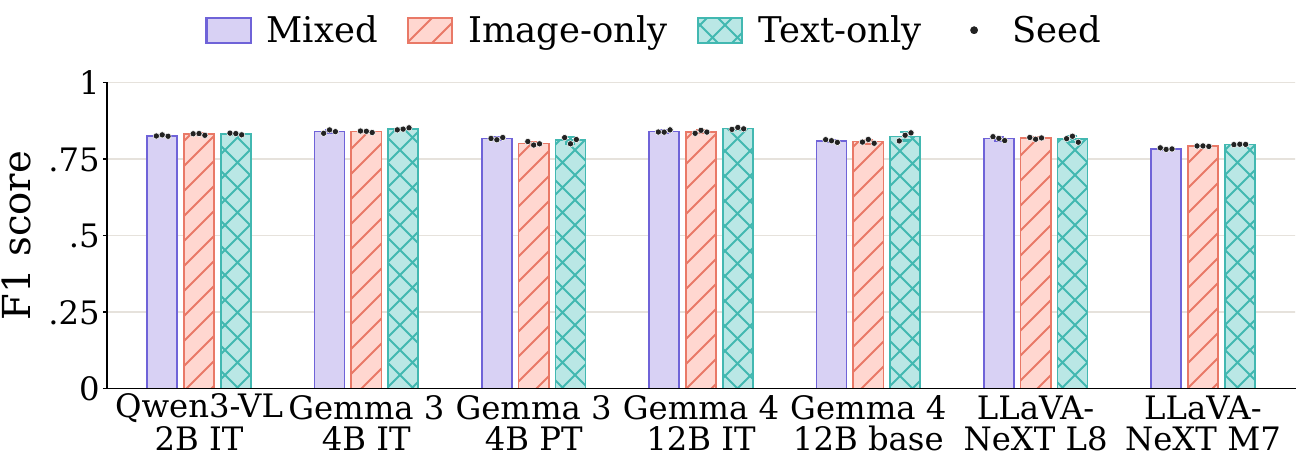}
\caption{\textbf{Effect of SAE training modality on Open Images V7.}
Held-out macro $F_1$ across the seven VLM checkpoints for SAEs trained on mixed,
image-only, or text-only activations. Representatives are selected on the
validation split and evaluated on verified-label test examples.}
\label{fig:training-modality-openimage}
\end{figure}

\begin{figure}[t]
\centering
\includegraphics[width=0.7\textwidth]{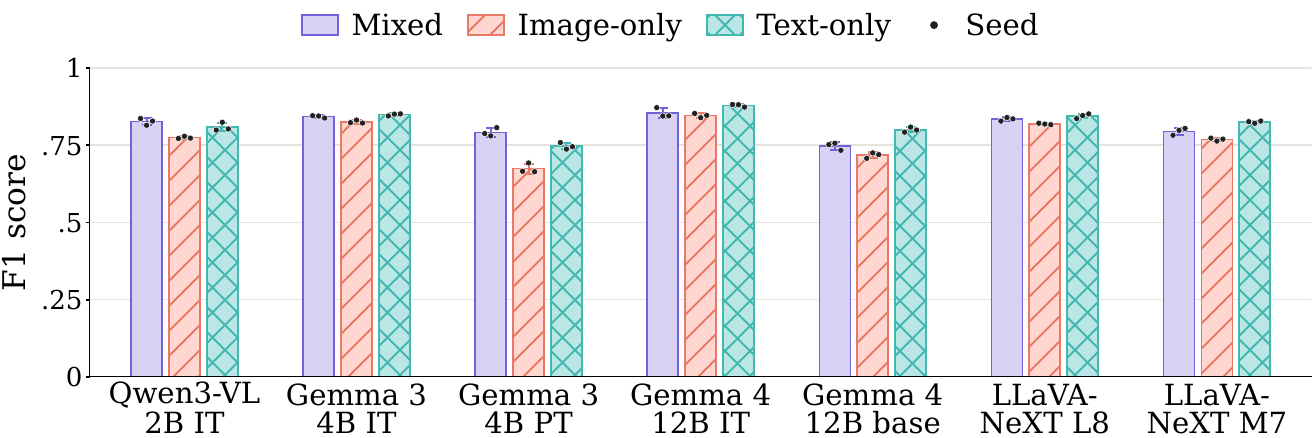}
\caption{\textbf{Effect of SAE training modality on lexical caption detection for COCOLogic-V2.}
We evaluate concept detection from held-out captions without their paired
images. We average $F_1$ across all categories, assigning zero to categories
without a representative. Bars show the mean across seeds; whiskers show sample standard deviation and points show individual seeds. This whole-caption detection metric is distinct from the token/subword localization diagnostic in \cref{app:lexical}.}
\label{fig:training-modality-coco-lexical}
\end{figure}

\begin{figure}[t]
\centering
\includegraphics[width=0.7\textwidth]{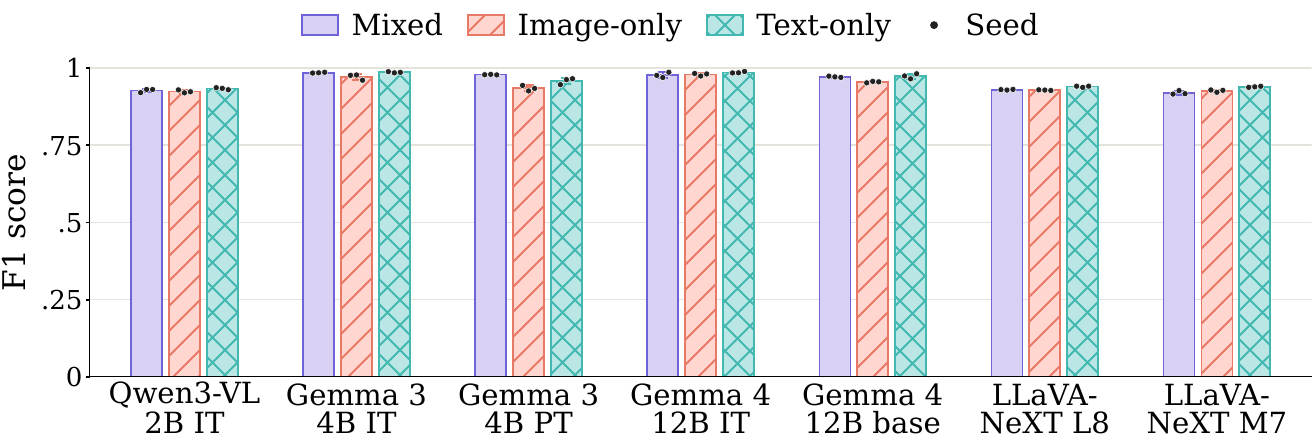}
\caption{\textbf{Effect of SAE training modality on lexical caption detection for Pascal VOC 2012.}
We evaluate concept detection from held-out generated captions without their paired
images. We average $F_1$ across all categories, assigning zero to categories
without a representative.
Bars show the mean across seeds; whiskers show sample standard deviation and points show individual seeds. This whole-caption detection metric is distinct from the token/subword localization diagnostic in \cref{app:lexical}.}
\label{fig:training-modality-voc-lexical}
\end{figure}

\begin{figure}[t]
\centering
\includegraphics[width=0.7\textwidth]{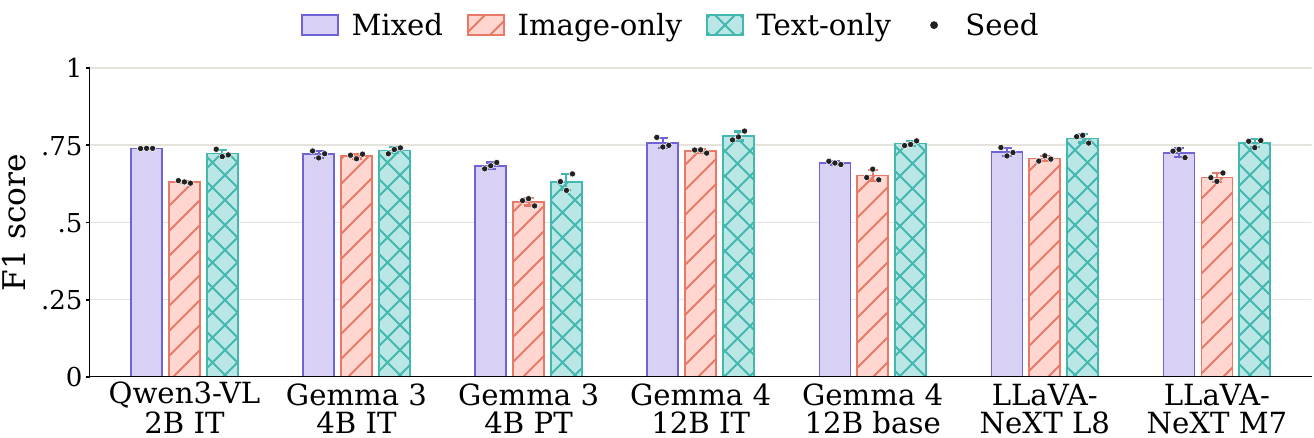}
\caption{\textbf{Effect of SAE training modality on lexical caption detection for Open Images V7.}
We evaluate concept detection from held-out Localized Narratives captions without their paired images. We average $F_1$ across all categories, assigning zero to categories
without a representative. Bars show the mean across seeds; whiskers show sample standard deviation and points show individual seeds. This whole-caption detection metric is distinct from the token/subword localization diagnostic in \cref{app:lexical}.}
\label{fig:training-modality-openimage-lexical}
\end{figure}

The held-out $F_1$ comparison for image-level detection across SAE training modalities is shown for
Pascal VOC and Open Images in \cref{fig:training-modality-voc,fig:training-modality-openimage} (COCOLogic-V2 in \cref{fig:training-modality}).
The corresponding lexical caption-detection results for all three datasets are
shown in \cref{fig:training-modality-coco-lexical,fig:training-modality-voc-lexical,fig:training-modality-openimage-lexical}.

\FloatBarrier
\subsection{Transfer of Off-the-Shelf Text SAEs}
\label{app:transfer}
We ask whether cross-modal concept features can also be recovered from SAEs trained only on text-model activations, without retraining them on multimodal data. For Qwen3-VL-2B-Instruct, we use the Qwen-Scope SAE~\citep{deng2026qwen} with 32,768 latents and $k=100$, applied zero-shot to the residual stream at layer~21. For Gemma-3-4B-IT, we use the Gemma Scope~2 JumpReLU SAE, layer~22 of~34, with $65,536$ latents and $\ell_0\approx60$. In both cases, the off-the-shelf dictionary is kept fixed and evaluated with the same discovery and held-out protocol used for our trained SAEs.

Both off-the-shelf dictionaries recover cross-modal features across all three datasets (Table~\ref{tab:qwenscope-gemmascope}). On COCOLogic, Qwen-Scope recovers 444 qualifying latent--concept pairs covering 71 of 80 concepts, while Gemma Scope~2 recovers 399 pairs covering 76 concepts. Their held-out image-level detection performance is lower than that of SAEs trained directly on VLM activations.

\begin{table}[htbp]
\centering
\footnotesize
\caption{\textbf{Zero-shot transfer of off-the-shelf text SAEs.}
Qwen-Scope uses a $32{,}768$-latent Top-$K$ SAE with $k=100$ and is applied to Qwen3-VL-2B-Instruct at layer~21. Gemma Scope~2 uses a $65{,}536$-latent JumpReLU SAE with $\ell_0\approx60$.}
\label{tab:qwenscope-gemmascope}
\setlength{\tabcolsep}{3pt}
\begin{tabular}{llrrrr}
\toprule
Dataset & SAE & $n$ & $F_1$ & AP & IoU \\
\midrule
COCOLogic
& Qwen-Scope ($k=100$) & 71 & .428 & .634 & .106 \\
& Gemma Scope~2 & 76 & .530 & .635 & .130 \\
\addlinespace

Pascal VOC
& Qwen-Scope ($k=100$) & 19 & .732 & .918 & .119 \\
& Gemma Scope~2 & 20 & .805 & .908 & .123 \\
\addlinespace

Open Images
& Qwen-Scope ($k=100$) & 69 & .698 & .905 & .067 \\
& Gemma Scope~2 & 72 & .756 & .911 & .108 \\
\bottomrule
\end{tabular}
\end{table}

\paragraph{Semantic check with Neuronpedia.}
We additionally inspect the Neuronpedia explanation of the selected transferred feature for each COCOLogic category. We group the explanations into four cases: the same concept, a closely related concept, a substring or word-form artifact, or an unrelated concept. Because these explanations are derived from text activations, this provides an independent check of whether the transferred latent's textual role agrees with the concept assigned by our cross-modal evaluation. \cref{tab:gemmascope-neuronpedia} reports the counts. 
The most common mismatch involves substrings or related word forms. For
example, the latent selected for \emph{carrot} responds to words beginning
with ``car-'', and the latent selected for \emph{train} responds to
``training''.

\begin{table}[H]
\caption{\textbf{Neuronpedia explanations of transferred features.}
For each of the 80 COCO categories, we compare the selected detector's
Neuronpedia explanation with the target concept. In 41 cases, the explanation
names the target or a closely related concept.}
\label{tab:gemmascope-neuronpedia}
\centering
\footnotesize
\setlength{\tabcolsep}{8pt}
\renewcommand{\arraystretch}{1.3}
\begin{tabular}{lcl}
\toprule
\textbf{Neuronpedia explanation of the selected feature} & \textbf{Categories} & \textbf{Examples} \\
\midrule
Same concept as the category & 28 & \shortstack[l]{\emph{dog} $\rightarrow$ ``dogs''\\\emph{bicycle} $\rightarrow$ ``bike and cycling''} \\
Closely related concept & 13 & \shortstack[l]{\emph{cup} $\rightarrow$ ``coffee and beverages''\\\emph{wine glass} $\rightarrow$ ``alcoholic drinks''} \\
Substring / word-form artifact & \textbf{34} & \shortstack[l]{\emph{carrot} $\rightarrow$ ``car- words''\\\emph{train} $\rightarrow$ ``training and variations''} \\
Unrelated & 5 & \shortstack[l]{\emph{sports ball} $\rightarrow$ ``particle and pixel''\\\emph{surfboard} $\rightarrow$ ``stand out or stand up''} \\
\bottomrule
\end{tabular}
\end{table}

\clearpage
\section{Steering: Protocol and Expanded Results}
\label{app:steering}
\paragraph{Intervention.}
At the layer where the SAE is applied, we add $\alpha_j\mathbf{d}_j$ to the residual stream at every token position, both during prefill and during generation (\cref{eq:steer}).
The intervention strength for latent $j$ is $\alpha_j = \kappa\,q_{95}(j)$.
For each dataset, SAE dictionary, and training seed, we choose
$\kappa^\star$ from $\{0.5,1,2,5,10\}$ using development images only.
On all three datasets, calibration uses four categories with five
qualifying candidates each and three images per category, for 60
category--latent--image trials per tested strength. We maximize the Regex
introduced-mention rate, breaking ties in favor of the smaller $\kappa$.
Neither the evaluation images nor the judge is used for calibration.
\Cref{tab:steering-coco-best-five,tab:steering-voc-best-five,tab:steering-openimages-best-five}
report the selected values.

\paragraph{Sampling.}
Development images come from each dataset's selection split. For final
evaluation, we use 20 images per eligible category from the corresponding
held-out split: COCOLogic-V2 \texttt{val2017}, Pascal VOC \texttt{val}, and
Open Images \texttt{test}. In COCOLogic-V2 and Pascal VOC, the target
category must be absent from the image annotations. In Open Images, we
use verified negatives first and supplement them with images lacking a
label for the target category only when needed to reach 20.
For each image, we generate one output with the intervention and one without it, using the same prompt (``List the main objects visible in this image as a comma-separated list.'') and greedy decoding in both conditions.
An image counts as successfully steered when the category is absent from the unsteered output and present in the steered one.

\paragraph{Two scorers.}
The first pass is a case-insensitive whole-word regex match against a manually
compiled COCOLogic synonym dictionary (\cref{tab:coco_synonyms}). It is reproducible but bound to a fixed vocabulary, and it misses four recurring patterns: non-English output, unlisted near-synonyms (\emph{bag} for \emph{handbag}, \emph{jar} for \emph{vase}),
part-or-context mentions (\emph{station} for \emph{train}, \emph{brush} for
\emph{toothbrush}), and emojis. The second pass presents the unsteered and steered
outputs to a language-model judge that accepts these and rejects generic scene
terms, colors, sizes and gibberish, counting only content newly introduced by
the intervention. The two scorers have complementary errors: in particular,
the judge can reject a literal Regex match when a curated alias is ambiguous
in context. We therefore report Regex as the reproducible lower bound and
Regex+Judge as the inclusive broader estimate, counting an image as successful
when either scorer accepts it.

\paragraph{Best-of-five steering.}
For each category and seed, we report the highest held-out Regex
introduced-mention rate among the available candidates, breaking ties
by discovery rank. We report Regex+Judge for the same direction and
average the rates across categories. This summary describes the strongest
observed direction in the candidate set; it does not estimate the
performance of a single direction chosen before evaluation. Repeated
mentions count only once per image and direction.

\subsection{LLM Judge Prompt}
\label{app:llm_judge_prompt}
The second-pass steering evaluation uses Qwen3-32B as a semantic judge
(\cref{sec:exp_steering}). For each category and paired generation, the
placeholders in the user prompt are filled with the COCOLogic category name, the
unsteered output, and the steered output. The final verdict line is parsed.

\noindent\textbf{System prompt.}
\begin{quote}\small\raggedright
You are a concise semantic evaluator. You check whether steering introduced
words related to a target object category. The texts are comma-separated
object/concept lists from a vision model, possibly in any language or with
gibberish artifacts.\\[4pt]
Rules:\\
- YES if the steered text introduces the target name, a clear synonym
("automobile"/"car"), a translation, a distinctive part unambiguously naming
the target ("hydrant"/"fire hydrant"), or a visual stand-in such as an emoji.\\
- NO if it only adds colors, sizes, generic scene words, unrelated content,
gibberish, or repeated/nonsensical character strings.\\
- Ignore words already in the raw text; only new content counts.\\[4pt]
Keep reasoning to one sentence. Always end with "VERDICT: YES" or "VERDICT: NO".
\end{quote}

\noindent\textbf{User prompt template.}
\begin{quote}\small\raggedright
Target: \{category\}\\
Raw: \{raw\_text\}\\
Steered: \{steered\_text\}\\[4pt]
REASONING: \textless one sentence\textgreater\\
VERDICT: \textless YES or NO\textgreater
\end{quote}

\subsection{Expanded Steering Results}
\label{app:expanded-steering-results}

\Cref{tab:steering-coco-best-five,tab:steering-voc-best-five,tab:steering-openimages-best-five} report three-seed steering results for mixed-, image-, and text-trained SAEs on COCOLogic-V2, Pascal VOC, and Open Images, respectively.
Entries are category-macro percentages, reported as mean $\pm$ sample standard deviation over three seeds.

\subsubsection{Controls: random directions and wrong latents.}
\label{app:direction-control}
\cref{tab:steering-controls} repeats each intervention with a norm-matched random direction and with the decoder direction of a latent selected for a different category, both evaluated at the same selected candidate rank as the target direction.

\begin{table}[H]
\centering
\footnotesize
\setlength{\tabcolsep}{2pt}
\renewcommand{\arraystretch}{0.96}
\caption{\textbf{COCO category synonym dictionary.} Fixed variants for
regex-based target-mention scoring in the steering evaluation.}
\label{tab:coco_synonyms}
\begin{tabular}{@{}p{.12\linewidth}p{.345\linewidth}p{.12\linewidth}p{.345\linewidth}@{}}
\toprule
Category & Variants & Category & Variants \\
\midrule
person & person, people, man, woman, child, boy, girl, human, pedestrian & wine glass & wine glass, glass, goblet \\
bicycle & bicycle, bike, cycling & cup & cup, mug \\
car & car, automobile, vehicle, sedan & fork & fork \\
motorcycle & motorcycle, motorbike & knife & knife \\
airplane & airplane, plane, aircraft, jet & spoon & spoon \\
bus & bus & bowl & bowl \\
train & train, locomotive, railway & banana & banana \\
truck & truck, lorry & apple & apple \\
boat & boat, ship, vessel, yacht, sailboat & sandwich & sandwich, sub, hoagie \\
traffic light & traffic light, signal light, stoplight & orange & orange \\
fire hydrant & fire hydrant, hydrant & broccoli & broccoli \\
stop sign & stop sign & carrot & carrot \\
parking meter & parking meter & hot dog & hot dog, hotdog, sausage \\
bench & bench, park bench & pizza & pizza \\
bird & bird, sparrow, pigeon, parrot, eagle, seagull & donut & donut, doughnut \\
cat & cat, kitten, feline, kitty & cake & cake, pastry \\
dog & dog, puppy, canine, hound & chair & chair, seat \\
horse & horse, pony, stallion, mare, equine & couch & couch, sofa \\
sheep & sheep, lamb, ewe & potted plant & potted plant, plant, houseplant \\
cow & cow, cattle, bull, calf, bovine & bed & bed, mattress \\
elephant & elephant & dining table & dining table, table, desk \\
bear & bear, grizzly, polar bear & toilet & toilet, restroom, lavatory \\
zebra & zebra & tv & tv, television, monitor, screen \\
giraffe & giraffe & laptop & laptop, notebook, computer \\
backpack & backpack, rucksack, bag & mouse & mouse \\
umbrella & umbrella, parasol & remote & remote, remote control \\
handbag & handbag, purse, clutch & keyboard & keyboard \\
tie & tie, necktie, bowtie & cell phone & cell phone, phone, smartphone, mobile \\
suitcase & suitcase, luggage, baggage & microwave & microwave \\
frisbee & frisbee, disc & oven & oven, stove \\
skis & ski, skis, skiing & toaster & toaster \\
snowboard & snowboard, snowboarding & sink & sink, basin \\
sports ball & ball, soccer ball, basketball, baseball, tennis ball & refrigerator & refrigerator, fridge \\
kite & kite & book & book, novel, textbook \\
baseball bat & baseball bat, bat & clock & clock, watch \\
baseball glove & baseball glove, glove & vase & vase \\
skateboard & skateboard & scissors & scissors, shears \\
surfboard & surfboard, surf & teddy bear & teddy bear, stuffed animal, teddy \\
tennis racket & tennis racket, racket & hair drier & hair drier, hair dryer, blow dryer \\
bottle & bottle & toothbrush & toothbrush \\
\bottomrule
\end{tabular}
\end{table}

\input{appendix_steering_crossdataset_tables}

\begin{table}[p]
\caption{\textbf{Three-seed steering controls on frozen category-absent COCOLogic-V2 evaluation images.} For each category and seed, we select the candidate rank with the highest Target Regex rate, breaking ties by the lowest rank. Target, Random, and Wrong Regex and inclusive Regex+Judge scores are all evaluated on that same selected rank. An image contributes to Regex+Judge when either scorer accepts it. Entries are category-macro introduced-mention rates (\%), reported as mean $\pm$ sample SD across seeds.}
\label{tab:steering-controls}
\centering
\scriptsize
\setlength{\tabcolsep}{2.6pt}
\begin{tabular*}{\textwidth}{@{\extracolsep{\fill}}llrrrrrr@{}}
\toprule
& & \multicolumn{2}{c}{Target direction} & \multicolumn{2}{c}{Random direction} & \multicolumn{2}{c}{Wrong latent} \\
\cmidrule(lr){3-4}\cmidrule(lr){5-6}\cmidrule(lr){7-8}
Model & SAE training & Regex & Regex+Judge & Regex & Regex+Judge & Regex & Regex+Judge \\
\midrule
Qwen3-VL 2B & Image & \meanstd{73.8}{2.6} & \meanstd{77.8}{1.4} & \meanstd{0.4}{0.2} & \meanstd{0.9}{0.3} & \meanstd{0.1}{0.1} & \meanstd{0.5}{0.3} \\
 & Mixed & \meanstd{70.6}{5.9} & \meanstd{75.2}{5.3} & \meanstd{0.2}{0.2} & \meanstd{0.8}{0.4} & \meanstd{0.2}{0.1} & \meanstd{0.8}{0.2} \\
 & Text & \meanstd{64.2}{2.6} & \meanstd{68.0}{2.4} & \meanstd{0.3}{0.1} & \meanstd{0.7}{0.1} & \meanstd{0.4}{0.1} & \meanstd{0.8}{0.1} \\
\addlinespace
Gemma 3 4B IT & Image & \meanstd{57.8}{3.9} & \meanstd{66.2}{5.6} & \meanstd{0.1}{0.1} & \meanstd{0.3}{0.2} & \meanstd{0.1}{0.1} & \meanstd{0.5}{0.1} \\
 & Mixed & \meanstd{65.7}{1.2} & \meanstd{73.6}{0.9} & \meanstd{0.0}{0.0} & \meanstd{0.2}{0.1} & \meanstd{0.0}{0.0} & \meanstd{0.2}{0.0} \\
 & Text & \meanstd{59.3}{5.4} & \meanstd{68.2}{5.4} & \meanstd{0.0}{0.0} & \meanstd{0.2}{0.2} & \meanstd{0.0}{0.0} & \meanstd{0.2}{0.1} \\
\addlinespace
Gemma 3 4B PT & Image & \meanstd{37.6}{1.2} & \meanstd{44.7}{3.4} & \meanstd{0.1}{0.0} & \meanstd{0.1}{0.0} & \meanstd{0.1}{0.1} & \meanstd{0.3}{0.3} \\
 & Mixed & \meanstd{34.7}{4.9} & \meanstd{41.1}{7.1} & \meanstd{0.1}{0.1} & \meanstd{0.2}{0.2} & \meanstd{0.0}{0.0} & \meanstd{0.1}{0.1} \\
 & Text & \meanstd{36.3}{9.7} & \meanstd{43.1}{11.0} & \meanstd{0.0}{0.1} & \meanstd{0.2}{0.2} & \meanstd{0.0}{0.1} & \meanstd{0.2}{0.2} \\
\addlinespace
Gemma 4 12B IT & Image & \meanstd{15.8}{3.3} & \meanstd{23.6}{5.5} & \meanstd{0.0}{0.0} & \meanstd{0.0}{0.1} & \meanstd{0.0}{0.0} & \meanstd{0.1}{0.1} \\
 & Mixed & \meanstd{22.7}{2.2} & \meanstd{28.0}{3.8} & \meanstd{0.0}{0.0} & \meanstd{0.1}{0.1} & \meanstd{0.1}{0.1} & \meanstd{0.3}{0.1} \\
 & Text & \meanstd{13.2}{6.2} & \meanstd{16.2}{5.4} & \meanstd{0.0}{0.0} & \meanstd{0.1}{0.1} & \meanstd{0.0}{0.0} & \meanstd{0.2}{0.1} \\
\addlinespace
Gemma 4 12B base & Image & \meanstd{6.3}{1.4} & \meanstd{7.4}{1.8} & \meanstd{0.0}{0.0} & \meanstd{0.1}{0.1} & \meanstd{0.0}{0.0} & \meanstd{0.1}{0.0} \\
 & Mixed & \meanstd{8.5}{5.1} & \meanstd{11.2}{6.3} & \meanstd{0.0}{0.0} & \meanstd{0.0}{0.0} & \meanstd{0.0}{0.0} & \meanstd{0.1}{0.0} \\
 & Text & \meanstd{5.2}{6.8} & \meanstd{5.6}{7.3} & \meanstd{0.0}{0.0} & \meanstd{0.0}{0.0} & \meanstd{0.1}{0.1} & \meanstd{0.2}{0.0} \\
\addlinespace
LLaVA-NeXT Llama 3 8B & Image & \meanstd{72.5}{3.3} & \meanstd{78.4}{4.0} & \meanstd{0.2}{0.1} & \meanstd{0.7}{0.2} & \meanstd{0.0}{0.0} & \meanstd{0.2}{0.2} \\
 & Mixed & \meanstd{67.4}{2.9} & \meanstd{74.5}{1.6} & \meanstd{0.1}{0.1} & \meanstd{0.3}{0.2} & \meanstd{0.2}{0.2} & \meanstd{0.8}{0.8} \\
 & Text & \meanstd{57.1}{4.1} & \meanstd{61.6}{4.6} & \meanstd{0.3}{0.0} & \meanstd{0.6}{0.2} & \meanstd{0.1}{0.1} & \meanstd{0.5}{0.1} \\
\addlinespace
LLaVA-NeXT Mistral 7B & Image & \meanstd{78.4}{8.5} & \meanstd{82.9}{7.7} & \meanstd{0.1}{0.1} & \meanstd{0.4}{0.3} & \meanstd{0.2}{0.3} & \meanstd{0.5}{0.5} \\
 & Mixed & \meanstd{78.1}{5.5} & \meanstd{83.2}{3.9} & \meanstd{0.3}{0.0} & \meanstd{0.6}{0.3} & \meanstd{0.2}{0.1} & \meanstd{0.5}{0.3} \\
 & Text & \meanstd{51.2}{3.6} & \meanstd{56.6}{3.0} & \meanstd{0.3}{0.2} & \meanstd{0.8}{0.3} & \meanstd{0.3}{0.2} & \meanstd{0.7}{0.3} \\
\bottomrule
\end{tabular*}
\end{table}

\begin{table}[ht]
\centering
\small
\caption{\textbf{Suppression.} (Qwen3-VL-2B-Instruct, mixed SAE). Removal and retention in \%.}
\label{tab:suppression-dev}
\scriptsize
\setlength{\tabcolsep}{2.5pt}
\renewcommand{\arraystretch}{0.92}
\begin{tabular}{llrrrr}
\toprule
& & \multicolumn{2}{c}{Describe this image.} & \multicolumn{2}{c}{List objects} \\
\cmidrule(lr){3-4}\cmidrule(lr){5-6}
Intervention & Dose & Removal & Retention & Removal & Retention \\
\midrule
Clamp & $m=0$ & 5.3 & 97.5 & 5.5 & 96.7 \\
      & $m=2$ & 41.6 & 94.8 & 44.2 & 95.1 \\
      & $m=5$ & 54.9 & 94.0 & 58.1 & 94.1 \\
      & $m=20$ & 67.0 & 90.7 & 66.8 & 88.8 \\
      & $m=100$ & 76.0 & 76.1 & 79.2 & 77.8 \\
\midrule
Steer & $\kappa=2$ & 12.0 & 95.7 & 18.5 & 95.2 \\
      & $\kappa=5$ & 24.3 & 92.6 & 40.9 & 88.1 \\
      & $\kappa=10$ & 60.5 & 76.5 & 79.2 & 62.1 \\
      & $\kappa=20$ & 94.6 & 24.9 & 97.3 & 17.0 \\
\bottomrule
\end{tabular}
\end{table}

\FloatBarrier
\subsection{Suppressing a Concept}
\label{app:suppression}
The preceding experiments test whether steering introduces new mentions
of a target category. Here, we test whether an intervention can suppress
a mention that would otherwise appear in the output. We use a single
mixed-trained SAE at layer~21 of Qwen3-VL-2B-Instruct.

\paragraph{Setup.}
We compare two interventions, both applied during prefill and generation.
\emph{Clamping} rescales the activations of the five selected latents for
the target category, while \emph{direction subtraction} applies a fixed
shift to the residual stream at every token position.

Let $S_c$ denote the five frozen qualifying latents for category $c$.
Clamping replaces $z_j(x,p)$ with $-m z_j(x,p)$ for each $j\in S_c$.
We implement this by adding
\begin{equation}
\Delta\mathbf h(x,p)
= -(1+m)\sum_{j\in S_c} z_j(x,p)\,\mathbf d_j
\label{eq:clamp}
\end{equation}
to the residual stream, leaving the SAE reconstruction residual unchanged.
At $m=0$, this sets the selected activations to zero. For direction
subtraction, we use a single direction $\mathbf d_{j^\star}$ per category
from the COCOLogic-V2 steering experiment and subtract
$\kappa\,q_{95}(j^\star)\,\mathbf d_{j^\star}$ at every token position.

\begin{figure*}[p]
\centering
\begin{subfigure}[t]{0.325\textwidth}
  \includegraphics[width=\linewidth]{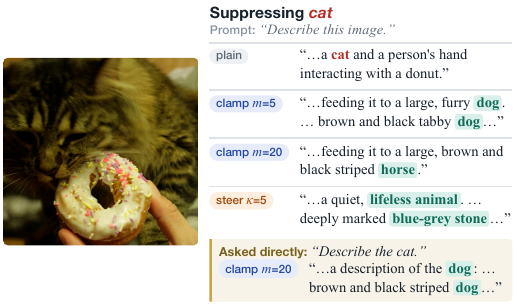}
  \caption{\emph{cat}}\label{fig:suppression-cat}
\end{subfigure}\hfill
\begin{subfigure}[t]{0.325\textwidth}
  \includegraphics[width=\linewidth]{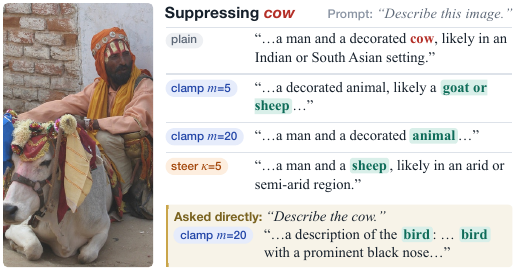}
  \caption{\emph{cow}}\label{fig:suppression-cow}
\end{subfigure}\hfill
\begin{subfigure}[t]{0.325\textwidth}
  \includegraphics[width=\linewidth]{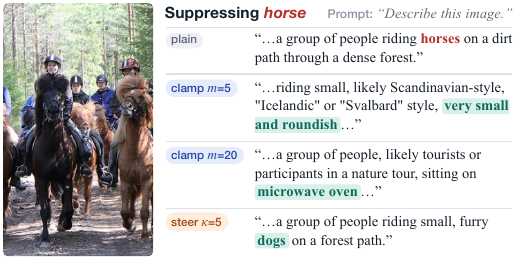}
  \caption{\emph{horse}}\label{fig:suppression-horse}
\end{subfigure}

\vspace{6pt}
\begin{subfigure}[t]{0.325\textwidth}
  \includegraphics[width=\linewidth]{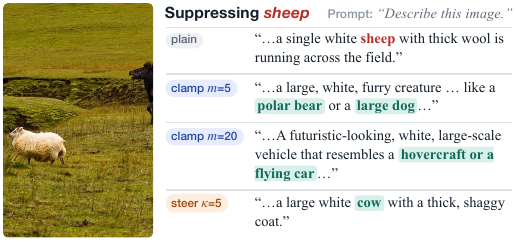}
  \caption{\emph{sheep}}\label{fig:suppression-sheep}
\end{subfigure}\hfill
\begin{subfigure}[t]{0.325\textwidth}
  \includegraphics[width=\linewidth]{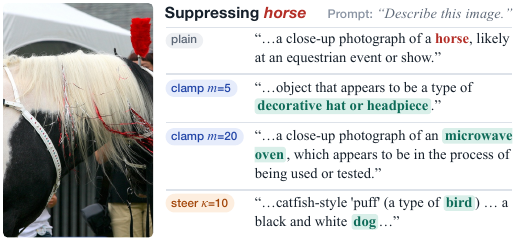}
  \caption{\emph{horse}}\label{fig:suppression-horse-2}
\end{subfigure}\hfill
\begin{subfigure}[t]{0.325\textwidth}
  \includegraphics[width=\linewidth]{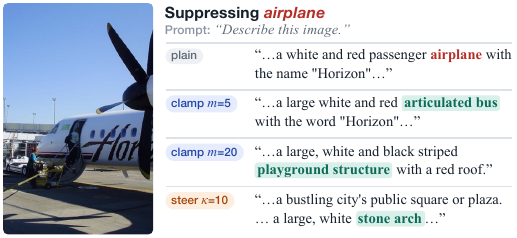}
  \caption{\emph{airplane}}\label{fig:suppression-airplane}
\end{subfigure}

\vspace{6pt}
\begin{subfigure}[t]{0.325\textwidth}
  \includegraphics[width=\linewidth]{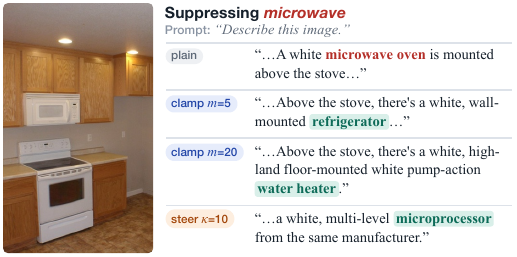}
  \caption{\emph{microwave}}\label{fig:suppression-microwave}
\end{subfigure}\hfill
\begin{subfigure}[t]{0.325\textwidth}
  \includegraphics[width=\linewidth]{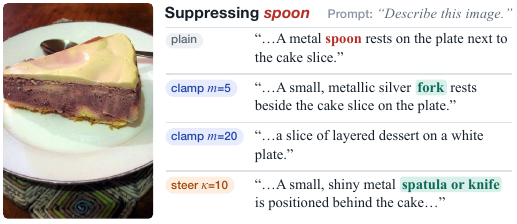}
  \caption{\emph{spoon}}\label{fig:suppression-spoon}
\end{subfigure}\hfill
\begin{subfigure}[t]{0.325\textwidth}
  \includegraphics[width=\linewidth]{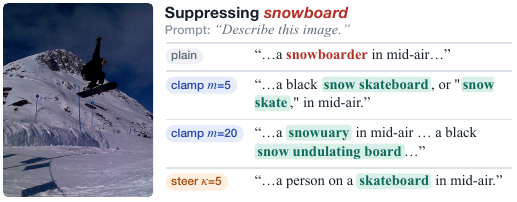}
  \caption{\emph{snowboard}}\label{fig:suppression-snowboard}
\end{subfigure}

\vspace{6pt}
\begin{subfigure}[t]{0.325\textwidth}
  \includegraphics[width=\linewidth]{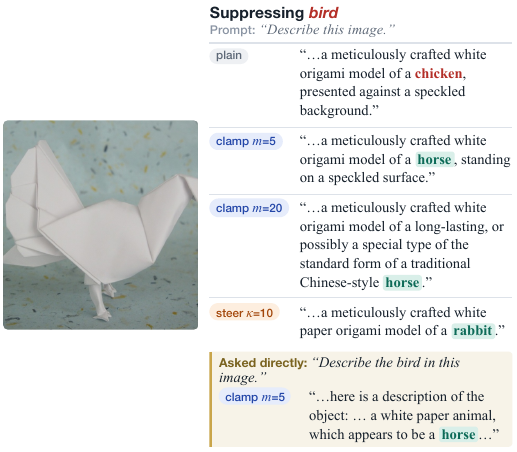}
  \caption{\emph{bird (origami)}}\label{fig:suppression-bird}
\end{subfigure}\hfill
\begin{subfigure}[t]{0.325\textwidth}
  \includegraphics[width=\linewidth]{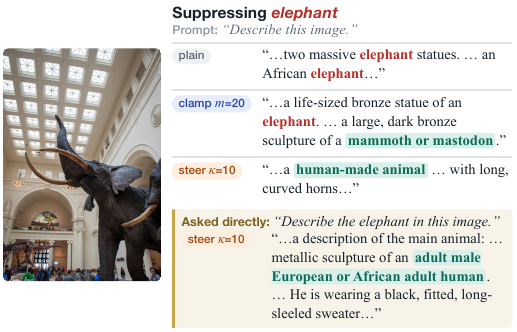}
  \caption{\emph{elephant (statues)}}\label{fig:suppression-elephant}
\end{subfigure}\hfill
\begin{subfigure}[t]{0.325\textwidth}
  \includegraphics[width=\linewidth]{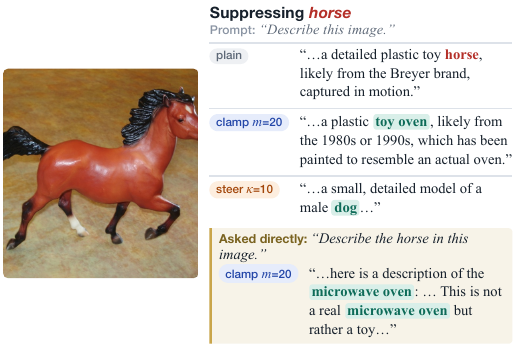}
  \caption{\emph{horse (toy)}}\label{fig:suppression-horse-toy}
\end{subfigure}
\caption{\textbf{Suppressing a concept.} Outputs of Qwen3-VL-2B-Instruct without intervention (plain), with the five candidates of the category clamped to $-m$ times their activation (clamp), and with the selected direction subtracted (steer). Red: target category; green: words that take its place; the boxes ask for the category directly. (a)--(i) COCOLogic-V2 images; (j)--(l) Open Images images of depicted objects.}
\label{fig:suppression-examples}
\end{figure*}

\paragraph{Evaluation.}
We use up to five images per category that were not used for discovery
and restrict the analysis to categories with five qualifying latents.
We use two prompts, ``Describe this image.'' and the object-listing
prompt in \cref{app:steering}, with greedy decoding and a repetition
penalty of 1.1. We evaluate suppression only when the unmodified output
names the target category. Results are reported in~\cref{tab:suppression-dev}. \emph{Removal} is the fraction of these outputs
that no longer name it after intervention. \emph{Retention} is the
fraction of other categories named in the unmodified output that are
still named after intervention. We identify mentions using whole-word
matches and the synonyms in \cref{tab:coco_synonyms}.
\Cref{fig:suppression-examples} shows qualitative examples.

\FloatBarrier
\clearpage
\section{Cross-Modal Decision Trees}
\label{app:composition}
This section gives details for Q5 (\cref{sec:exp_composition}): the benchmark, the readout, feature pools and the caption control, per-rule results, and an analysis of which features the full-dictionary trees select.

\textbf{Benchmark.}
COCOLogic-V2~\citep{steinmann2026cocologicv2} defines ten binary
image-classification tasks using compositional rules over COCOLogic object categories
(\cref{tab:cocologic-rules}). The rules combine object presence and absence,
exact counts, and comparisons between object counts. In addition to positives and
far-from-boundary negatives, the benchmark contains near-boundary negatives.
These are obtained by changing a single condition of a satisfying rule, or by
changing the required count for counting rules. They therefore preserve much of
the rule-relevant object evidence while violating the target rule.

\begin{table}[htbp]
\caption{\textbf{The ten COCOLogic-V2 rules.}
Rules are summarized from \citet{steinmann2026cocologicv2}.}
\label{tab:cocologic-rules}
\centering
\footnotesize
\setlength{\tabcolsep}{3pt}
\begin{tabular}{@{}rl>{\raggedright\arraybackslash}p{0.58\linewidth}@{}}
\toprule
& Name & Logical rule \\
\midrule
1  & Signal and Ride
   & \emph{traffic light} $\land$
     one of $\{\emph{bicycle}, \emph{bus}, \emph{train}\}$ \\
2  & Double Serving
   & Exactly two categories of
     $\{\emph{bottle}, \emph{cup}, \emph{pizza}\}$ \\
3  & Herd Alone
   & At least two objects of the same category from
     $\{\emph{cow}, \emph{elephant}, \emph{sheep}\}$
     $\land$ no \emph{person} \\
4  & Either Dog or Car
   & Either \emph{dog} or \emph{car} \\
5  & Three of a Kind
   & Exactly three \emph{bowl} $\lor$ exactly three \emph{cup} \\
6  & Car Majority
   & More \emph{car} than \emph{truck} $\land$ at least one of each \\
7  & Empty Seat
   & (\emph{couch} $\lor$ \emph{chair}) $\land$ no \emph{person} \\
8  & Single Mode Traffic
   & Exactly one category of
     $\{\emph{bicycle}, \emph{motorcycle}, \emph{car}, \emph{bus}\}$ \\
9  & Personal Transport
   & \emph{person} $\land$ (either \emph{bicycle} or \emph{car}) \\
10 & Surf Trip
   & Exactly as many \emph{person} as \emph{surfboard}
     $\land$ at least one of each \\
\bottomrule
\end{tabular}
\end{table}

\textbf{Readout.}
For Qwen3-VL-2B-Instruct, we process each image without its caption and max-pool SAE activations over token positions. We then train one decision tree per rule using the resulting latent activation vector~\citep{helff2025activationreasoning}. Training examples are sampled from the COCOLogic-V2 training split with balanced classes and at most 1{,}000 examples per class using a fixed seed. Trees use the Gini criterion, maximum depth 4, no minimum leaf-size constraint, and a fixed random seed. We report balanced accuracy on the full test set and on the near-boundary subset.

The main analysis uses the full SAE dictionary of 32{,}768 latents. The trees are fit without restricting the input to the cross-modal features identified in \cref{sec:exp_discovery}; cross-modal labels are applied only after fitting.

\textbf{Feature-pool and caption controls.}
We additionally fit trees using smaller activity-selected feature pools. For each training image, we retain either its 256 or 64 most active latents and take the union across images. We compare these pools with random feature sets of matching size. The activity-selected pools preserve most of the full-dictionary performance and outperform the size-matched random controls (\cref{tab:cocologic-pools}). We also repeat the full-dictionary readout adding the paired caption, taken from a separate text-only forward pass and combined with the image-only activations by a per-latent maximum. Caption inclusion does not improve performance (0.898 vs.\ 0.907 on the full test set and 0.664 vs.\ 0.737 on near-boundary negatives), so the image-only readout loses no accuracy while ruling out that the trees read the rule from caption words.

\begin{table}[htbp]
\caption{\textbf{Compositional rule induction under different feature inputs.}
Balanced accuracy of depth-4 trees averaged over the ten COCOLogic-V2 rules.
The main setting uses the full dictionary with image-only forward passes.
Random baselines draw latents uniformly at random and report the mean $\pm$ standard deviation of this average over five draws.}
\label{tab:cocologic-pools}
\centering
\footnotesize
\setlength{\tabcolsep}{2pt}
\begin{tabular}{lccc}
\toprule
Feature input & Size & Full test & Near-boundary \\
\midrule
Full dictionary, image only
    & 32{,}768 & 0.907 & 0.737 \\
\midrule
256 most active / image
    & 874 & 0.915 & 0.708 \\
\quad random, size-matched
    & 874 & \meanstd{0.828}{0.016} & \meanstd{0.625}{0.028} \\
64 most active / image
    & 210 & 0.902 & 0.669 \\
\quad random, size-matched
    & 210 & \meanstd{0.756}{0.019} & \meanstd{0.594}{0.039} \\
\midrule
Full dictionary, image + caption
    & 32{,}768 & 0.898 & 0.664 \\
\bottomrule
\end{tabular}
\end{table}

\textbf{Per-rule results.}
\cref{tab:cocologic-perrule} reports the full-dictionary result for each rule.

\begin{table}[t]
\centering
\small
\setlength{\tabcolsep}{4pt}
\caption{\textbf{Per-rule balanced accuracy of the full-dictionary trees.}
Trees use all 32{,}768 SAE latents from image-only forward passes. The final two
columns identify the root latent and, when applicable, the category for which
that latent was identified as cross-modal by the earlier discovery procedure.}
\label{tab:cocologic-perrule}
\scriptsize
\setlength{\tabcolsep}{2.5pt}
\renewcommand{\arraystretch}{0.92}
\begin{tabular}{r l cc r l}
\toprule
& Rule & Full test & Near-boundary & Root latent & Root CM label \\
\midrule
1  & Signal and Ride     & 0.912 & 0.700 & 8727  & -- \\
2  & Double Serving      & 0.898 & 0.708 & 776   & -- \\
3  & Herd Alone          & 0.971 & 0.812 & 14433 & -- \\
4  & Either Dog or Car   & 0.932 & 0.875 & 3800  & -- \\
5  & Three of a Kind     & 0.806 & 0.483 & 12563 & \emph{vase} \\
6  & Car Majority        & 0.885 & 0.643 & 10506 & -- \\
7  & Empty Seat          & 0.918 & 0.875 & 11226 & -- \\
8  & Single Mode Traffic & 0.874 & 0.694 & 3800  & -- \\
9  & Personal Transport  & 0.890 & 0.767 & 7915  & \emph{car} \\
10 & Surf Trip           & 0.979 & 0.808 & 32133 & \emph{surfboard} \\
\midrule
   & Mean                & 0.907 & 0.737 & & \\
\bottomrule
\end{tabular}
\end{table}

\textbf{Cross-modal features in the fitted trees.}
Because the trees are fitted using the full SAE dictionary, we can ask
whether they select the cross-modal features identified by our discovery
procedure. Across the ten trees, these features appear at 24 of the 135
split nodes and account for an average of 24.7\% of impurity-based
feature importance. Many root nodes instead use latents associated with
concepts broader than a single COCO category. Such latents can respond
to the same concept in images and captions without meeting the
category-level criterion, which requires the same COCO category to rank
first for that latent in both modalities.

We assess these broader associations with a separate caption-based test.
We measure latent activations on held-out images processed without their
captions, and use the human-written captions only to label whether the
associated concept is mentioned. A latent passes if it distinguishes the
two groups of images better than all 200 randomly selected latents. Of
the 20 distinct latents that qualified under the category-level criterion,
19 could be evaluated with this separate test, and 17 of those 19 passed.
A further 28 latents passed the test and accounted for 32.9\% of feature
importance. Together, the category-level and open-vocabulary latents
account for 57.5\% of the total importance (\cref{tab:cocologic-classes}).

\begin{table}[htbp]
\caption{\textbf{Cross-modal features selected by the full-dictionary trees.}
Node counts are aggregated over the ten trees. Importance is the mean share of
impurity-based feature importance within each tree, averaged over rules.
\emph{Category-level}: passes the cross-modal criterion for one of the 80 COCO categories.
\emph{Open-vocabulary}: responds to the same concept in captions and images, for a concept broader than a COCO category.}
\label{tab:cocologic-classes}
\centering
\footnotesize
\setlength{\tabcolsep}{3pt}
\begin{tabular}{lccc}
\toprule
Split latent & Nodes & Unique & Importance \\
\midrule
Cross-modal, category-level  & 24 & 20 & 0.247 \\
Cross-modal, open-vocabulary & 33 & 28 & 0.329 \\
Other latent                 & 78 & 73 & 0.425 \\
\midrule
Total                        & 135 & 121 & 1.000 \\
\bottomrule
\end{tabular}
\end{table}

\textbf{Post-hoc interpretation.}
To aid interpretation of the fitted trees, we manually label split latents
that were not assigned a category during discovery. We inspect the caption
tokens that activate each latent and compare outputs steered along its
decoder direction with outputs steered along a random direction. When these
sources are inconclusive, we inspect the images that activate the latent
most strongly, together with their activation maps and captions. We check
the resulting labels against those images.

We label 98 of the 121 split latents, accounting for 97.7\% of feature
importance. Of these, 41 are labeled with a COCO category, 35 with a word
identified from caption activations, 16 with a concept outside the COCO
categories, and six with a word identified through steering. The remaining
23 latents are shown in grey. These labels are used only to interpret the
fitted trees; they are not used to train them.

\FloatBarrier
\subsection{Additional Tree Visualizations}
\label{app:composition-trees}
Each figure shows two COCOLogic-V2 rules. For each rule, we show the fitted tree, its balanced accuracy on the training sample, full test set, and near-boundary subset, and the five latents with the highest impurity-based importance.

\begin{figure*}[p]
  \centering
  \includegraphics[width=0.84\textwidth,height=0.05\textheight,keepaspectratio]{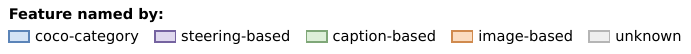}\\[1ex]
  \includegraphics[width=\textwidth,height=0.39\textheight,keepaspectratio]{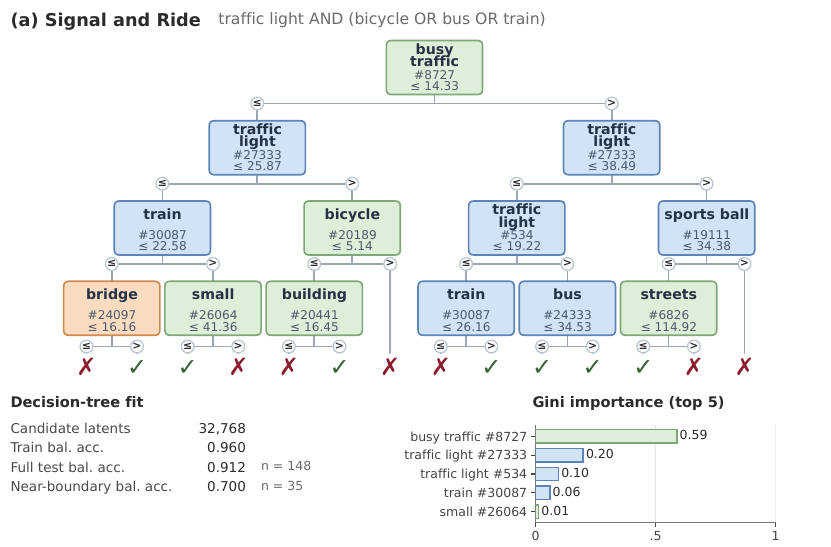}\\[1.5ex]
  \includegraphics[width=\textwidth,height=0.39\textheight,keepaspectratio]{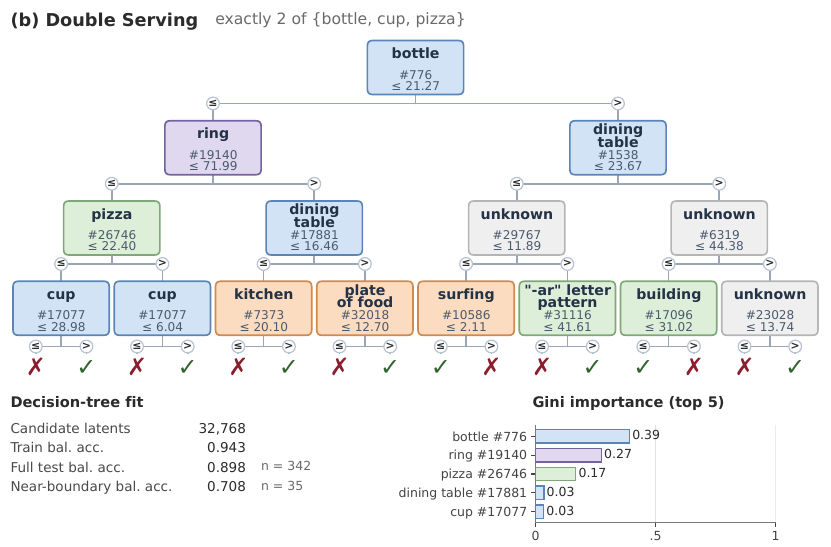}
  \caption{\textbf{Full-dictionary decision trees for (a) \emph{Signal and Ride} and (b) \emph{Double Serving}.}
  Each box tests one SAE latent (name, latent index) against the threshold shown; the left branch is taken when the
  activation is at or below it ($\leq$), the right branch otherwise. Leaves show whether the tree predicts that the
  rule holds ($\checkmark$) or fails ($\times$). Box and bar colours give the evidence used to name each latent;
  all names were checked against each latent's top-activating images.}
  \label{fig:result_decision_tree}
\end{figure*}

\begin{figure*}[p]
  \centering
  \includegraphics[width=0.84\textwidth,height=0.05\textheight,keepaspectratio]{figures/decision_trees/with-all-sae-features-32k/legend.pdf}\\[1ex]
  \includegraphics[width=\textwidth,height=0.39\textheight,keepaspectratio]{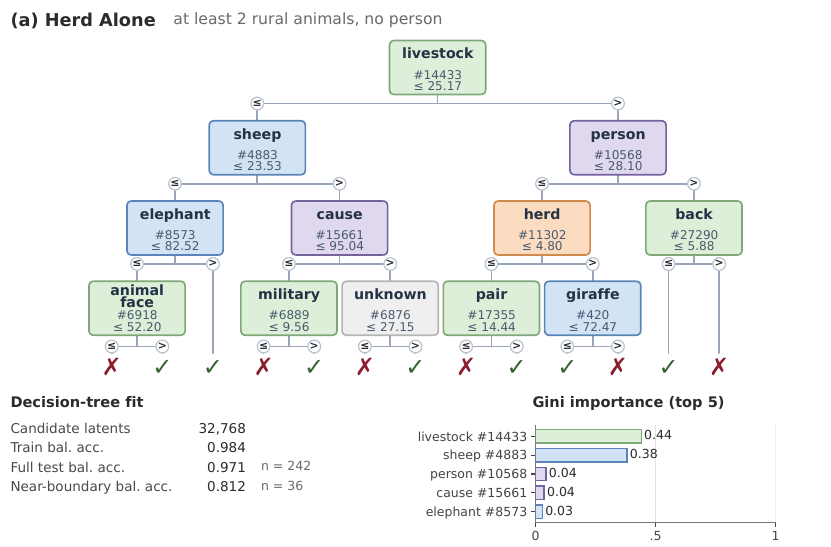}\\[1.5ex]
  \includegraphics[width=\textwidth,height=0.39\textheight,keepaspectratio]{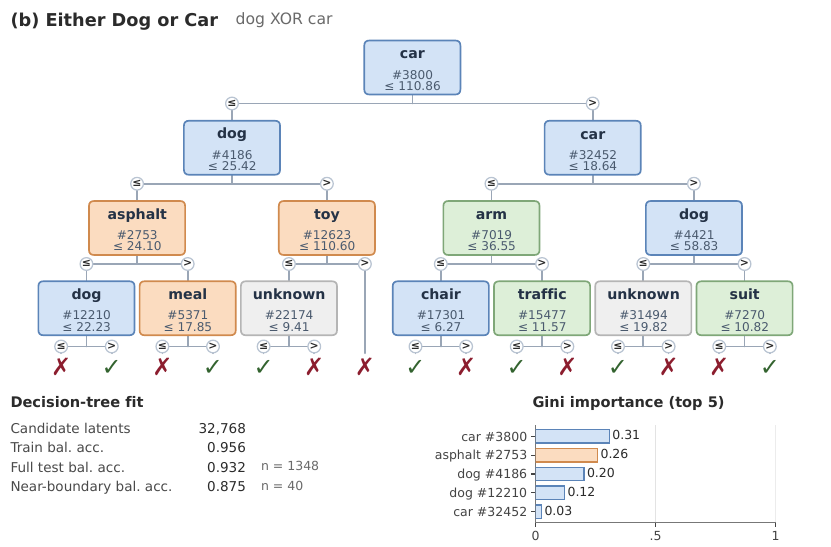}
  \caption{\textbf{Full-dictionary decision trees for (a) \emph{Herd Alone} and (b) \emph{Either Dog or Car}.}
  Each box tests one SAE latent (name, latent index) against the threshold shown; the left branch is taken when the
  activation is at or below it ($\leq$), the right branch otherwise. Leaves show whether the tree predicts that the
  rule holds ($\checkmark$) or fails ($\times$). Box and bar colours give the evidence used to name each latent;
  all names were checked against each latent's top-activating images.}
  \label{fig:result_decision_tree_2}
\end{figure*}

\begin{figure*}[p]
  \centering
  \includegraphics[width=0.84\textwidth,height=0.05\textheight,keepaspectratio]{figures/decision_trees/with-all-sae-features-32k/legend.pdf}\\[1ex]
  \includegraphics[width=\textwidth,height=0.39\textheight,keepaspectratio]{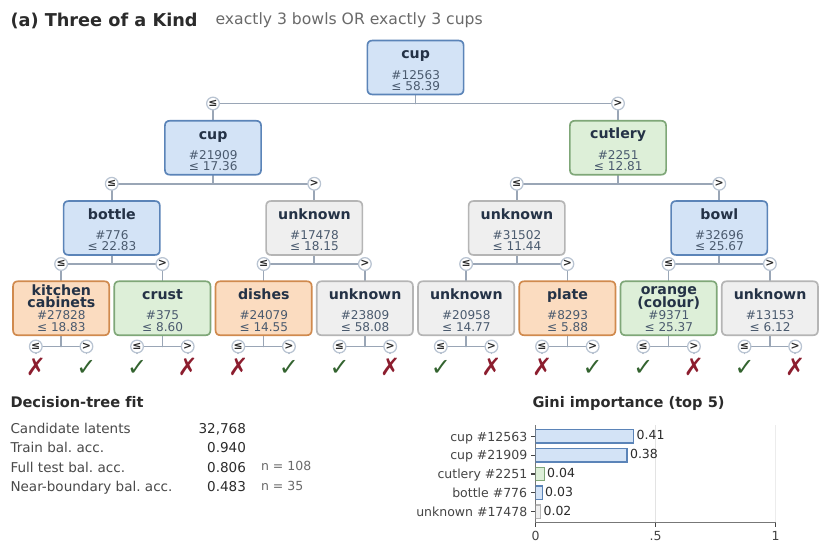}\\[1.5ex]
  \includegraphics[width=\textwidth,height=0.39\textheight,keepaspectratio]{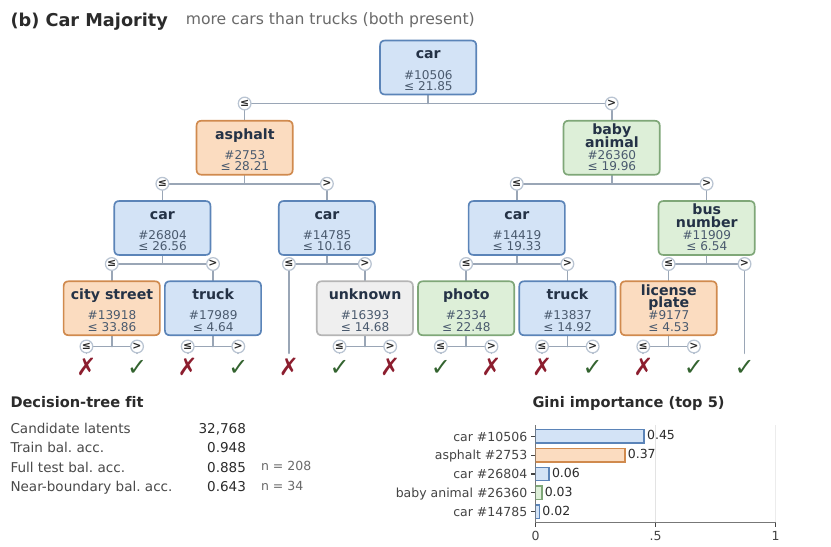}
  \caption{\textbf{Full-dictionary decision trees for (a) \emph{Three of a Kind} and (b) \emph{Car Majority}.}
  Each box tests one SAE latent (name, latent index) against the threshold shown; the left branch is taken when the
  activation is at or below it ($\leq$), the right branch otherwise. Leaves show whether the tree predicts that the
  rule holds ($\checkmark$) or fails ($\times$). Box and bar colours give the evidence used to name each latent;
  all names were checked against each latent's top-activating images.}
  \label{fig:result_decision_tree_3}
\end{figure*}

\begin{figure*}[p]
  \centering
  \includegraphics[width=0.84\textwidth,height=0.05\textheight,keepaspectratio]{figures/decision_trees/with-all-sae-features-32k/legend.pdf}\\[1ex]
  \includegraphics[width=\textwidth,height=0.39\textheight,keepaspectratio]{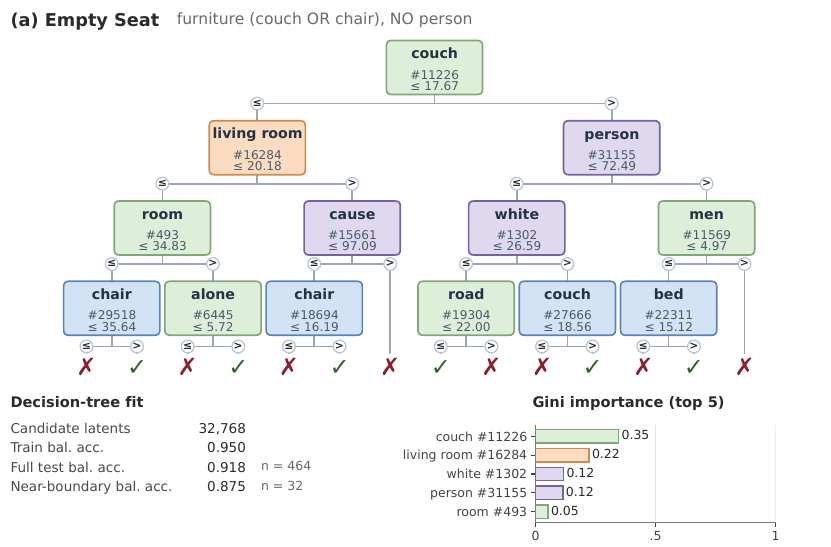}\\[1.5ex]
  \includegraphics[width=\textwidth,height=0.39\textheight,keepaspectratio]{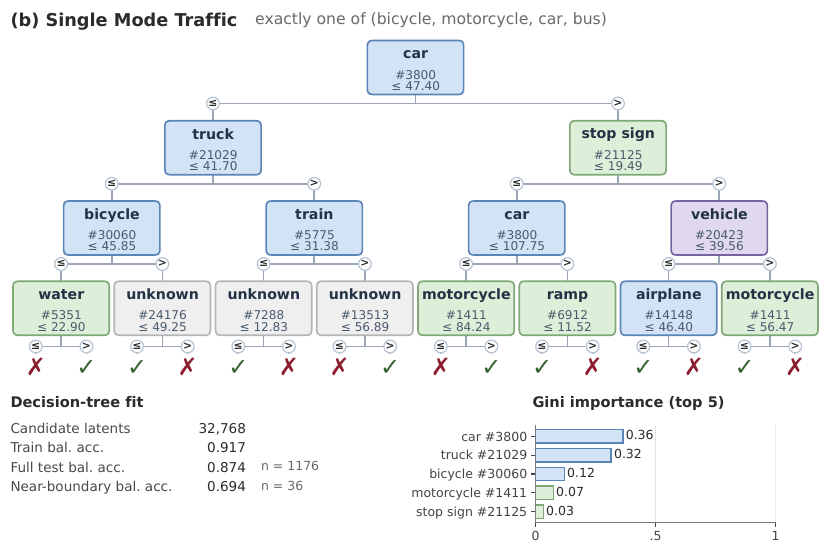}
  \caption{\textbf{Full-dictionary decision trees for (a) \emph{Empty Seat} and (b) \emph{Single Mode Traffic}.}
  Each box tests one SAE latent (name, latent index) against the threshold shown; the left branch is taken when the
  activation is at or below it ($\leq$), the right branch otherwise. Leaves show whether the tree predicts that the
  rule holds ($\checkmark$) or fails ($\times$). Box and bar colours give the evidence used to name each latent;
  all names were checked against each latent's top-activating images.}
  \label{fig:result_decision_tree_4}
\end{figure*}

\begin{figure*}[p]
  \centering
  \includegraphics[width=0.84\textwidth,height=0.05\textheight,keepaspectratio]{figures/decision_trees/with-all-sae-features-32k/legend.pdf}\\[1ex]
  \includegraphics[width=\textwidth,height=0.39\textheight,keepaspectratio]{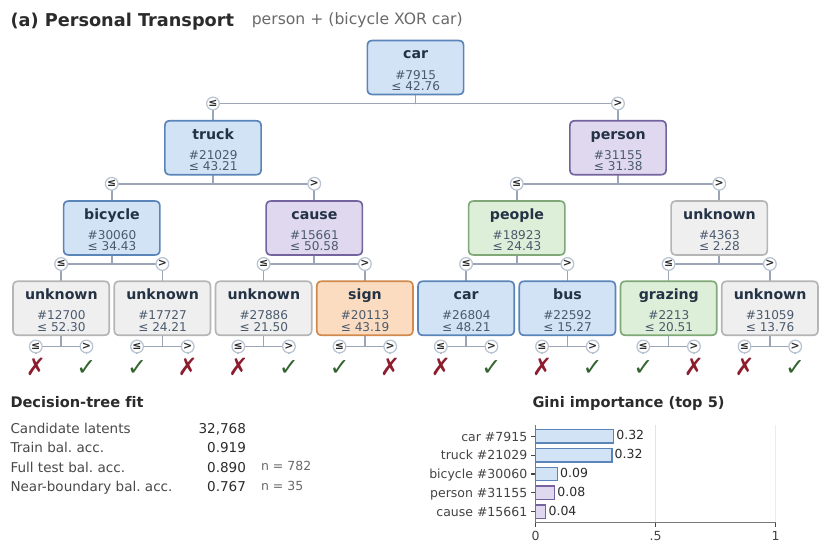}\\[1.5ex]
  \includegraphics[width=\textwidth,height=0.39\textheight,keepaspectratio]{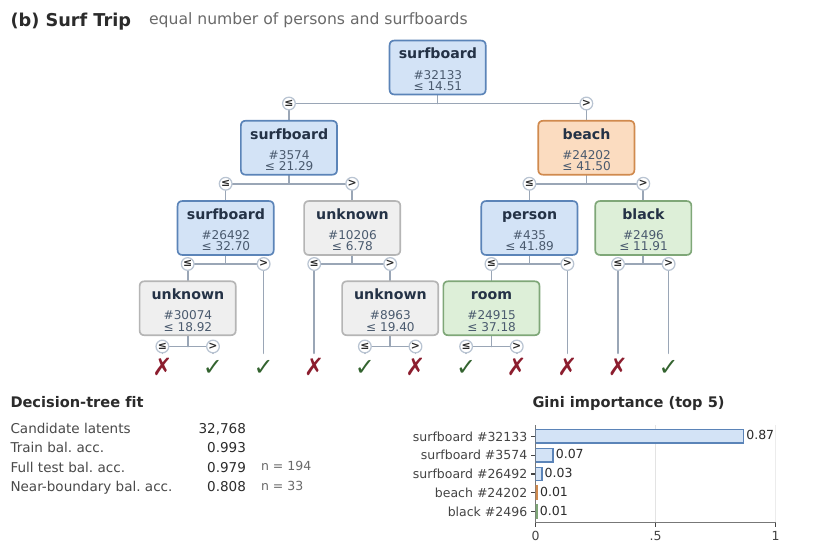}
  \caption{\textbf{Full-dictionary decision trees for (a) \emph{Personal Transport} and (b) \emph{Surf Trip}.}
  Each box tests one SAE latent (name, latent index) against the threshold shown; the left branch is taken when the
  activation is at or below it ($\leq$), the right branch otherwise. Leaves show whether the tree predicts that the
  rule holds ($\checkmark$) or fails ($\times$). Box and bar colours give the evidence used to name each latent;
  all names were checked against each latent's top-activating images.}
  \label{fig:result_decision_tree_5}
\end{figure*}
\clearpage
\raggedbottom %

\section{Visualizing Cross-Modal Features}\label{app:visualization}

\begin{figure}[H]
    \centering
    \includegraphics[width=0.95\textwidth,height=0.8\textheight,keepaspectratio]{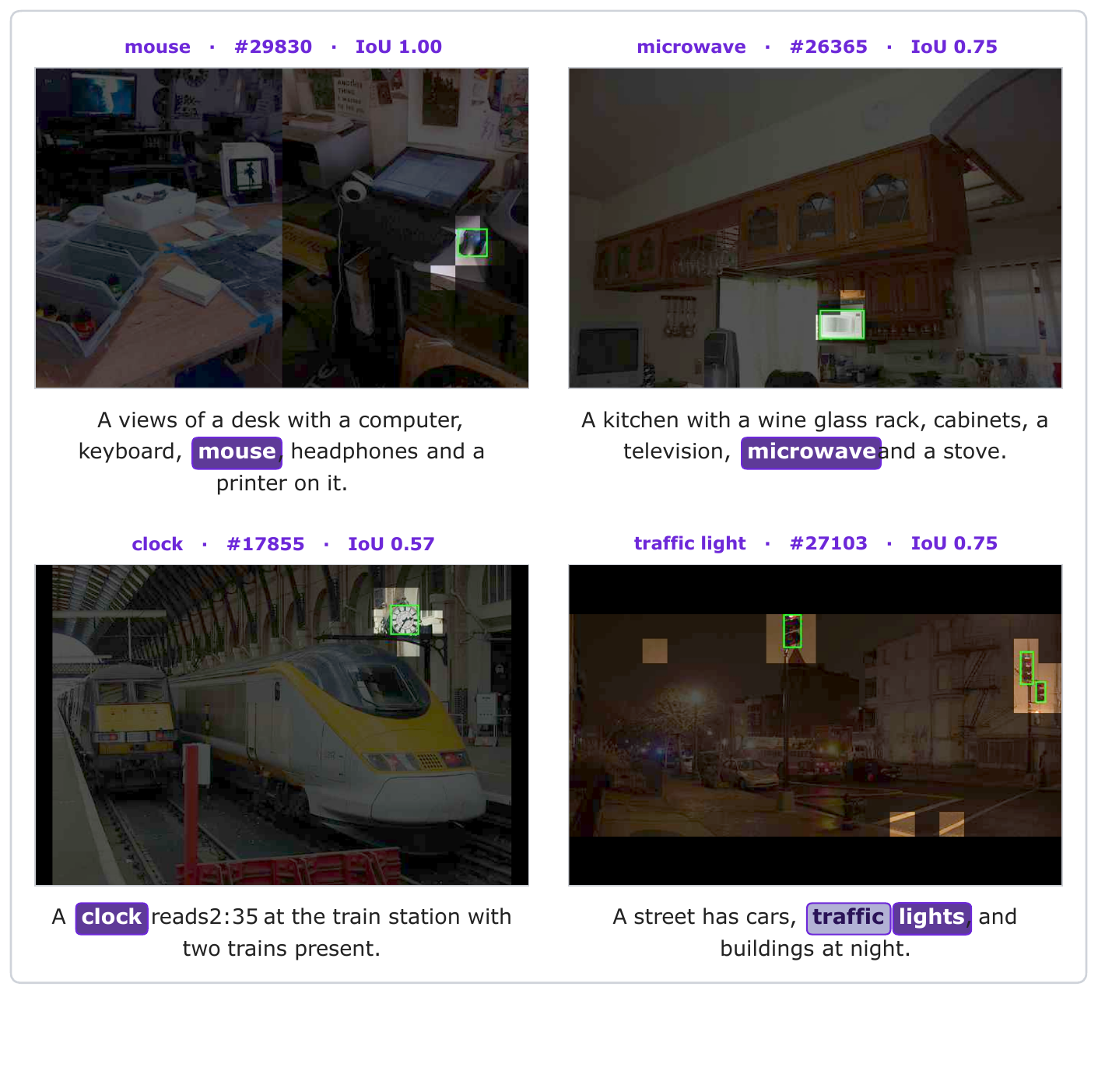}
    \caption{Additional visualizations of cross-modal SAE feature activations.}
    \label{crossmodal-results-1}
\end{figure}

\begin{figure}[H]
    \centering
    \includegraphics[width=0.95\textwidth,height=0.8\textheight,keepaspectratio]{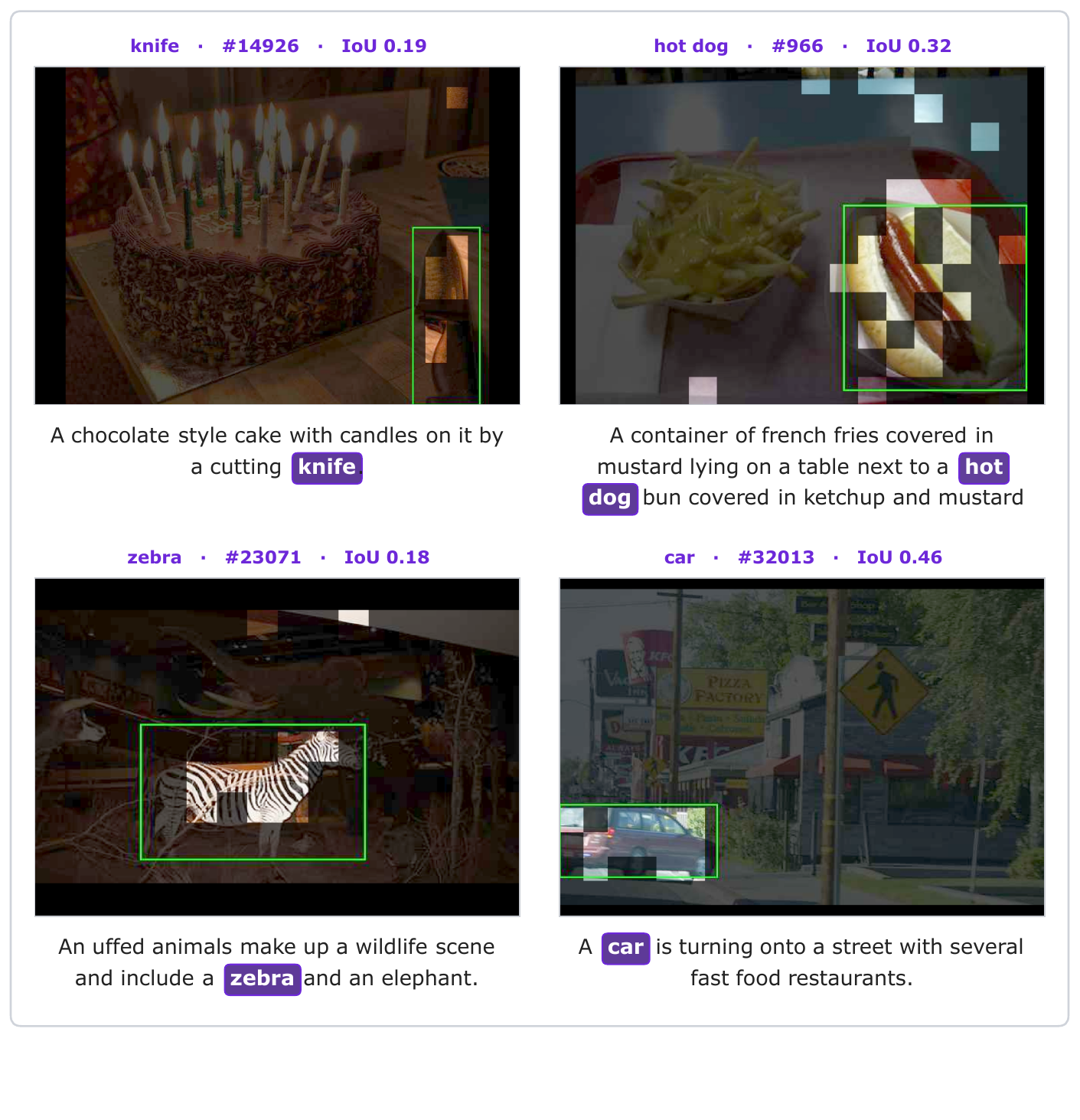}
    \caption{Additional visualizations of cross-modal SAE feature activations (continued).}
    \label{crossmodal-results-2}
\end{figure}

\begin{figure}[H]
    \centering
    \includegraphics[width=0.95\textwidth,height=0.8\textheight,keepaspectratio]{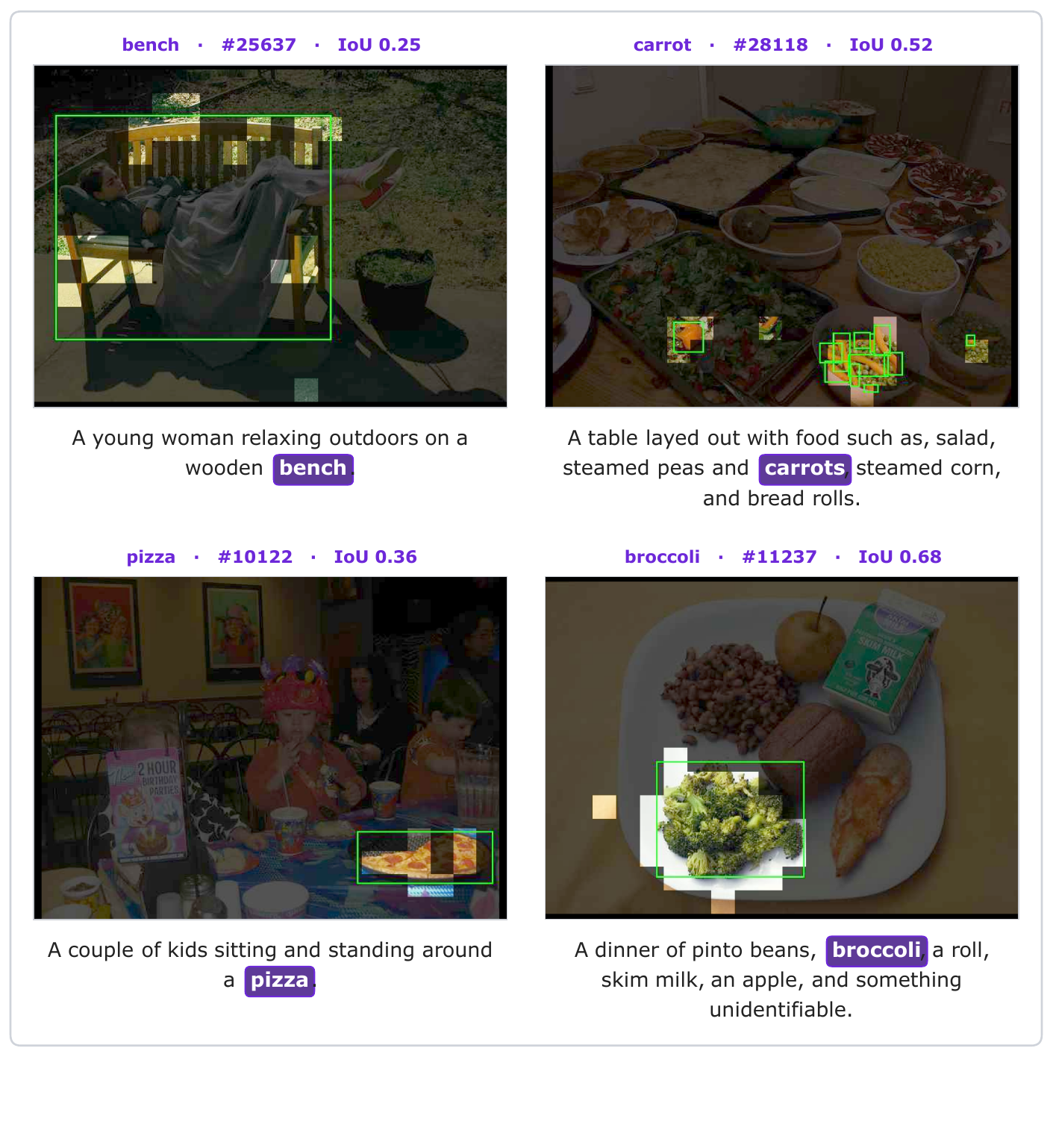}
    \caption{Additional visualizations of cross-modal SAE feature activations (continued).}
    \label{crossmodal-results-3}
\end{figure}

\begin{figure}[H]
    \centering
    \includegraphics[width=0.95\textwidth,height=0.8\textheight,keepaspectratio]{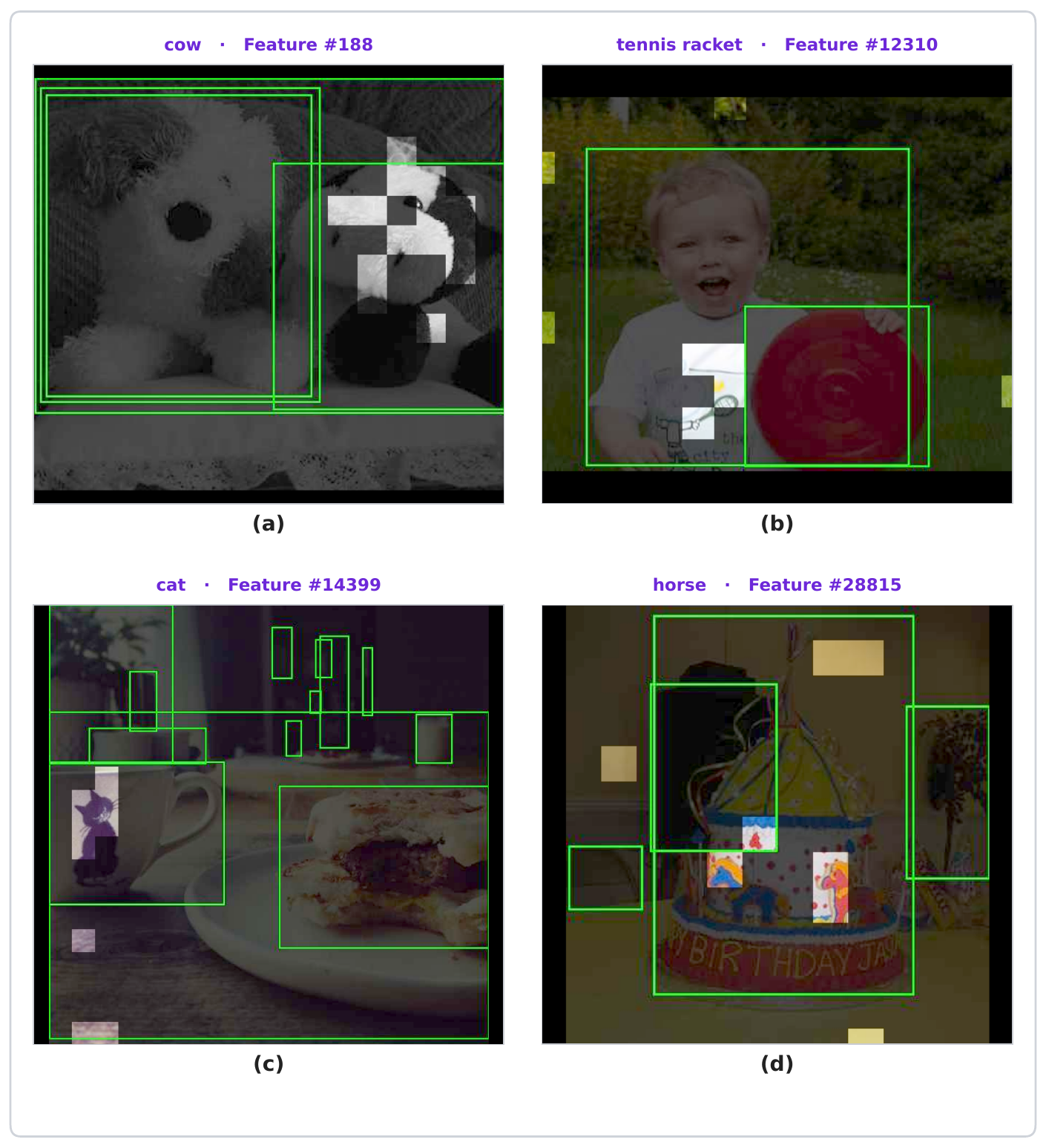}
    \caption{\textbf{Concept-related activations in images without a target
annotation.} The target category is not annotated in these images, so
detections above the threshold count as false positives. The highlighted
regions illustrate that a latent can nevertheless respond to visually
related content.}
    \label{crossmodal-qualitative-example}
\end{figure}

\begin{figure}[H]
    \centering
    \includegraphics[width=0.95\textwidth,height=0.8\textheight,keepaspectratio]{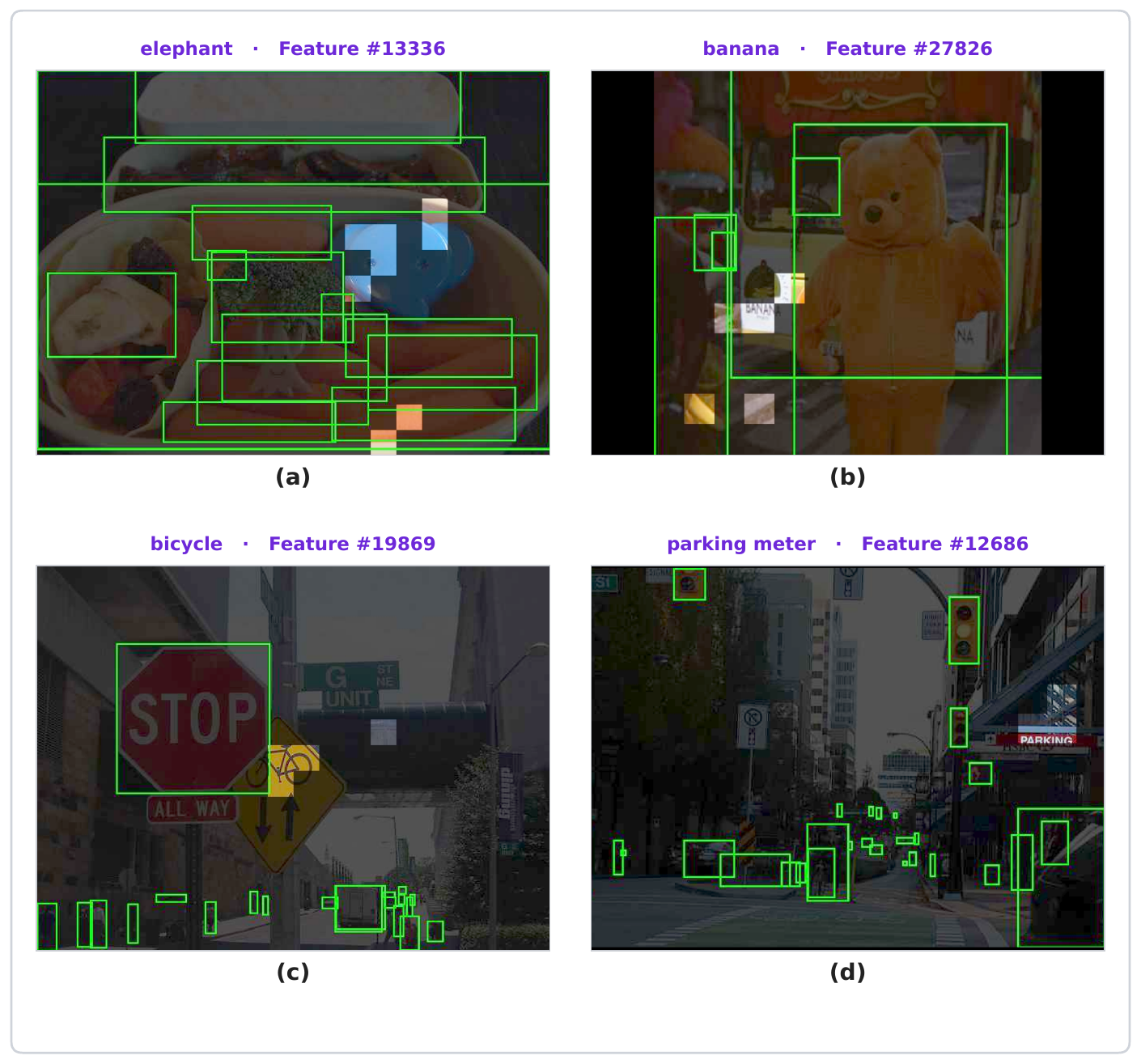}
    \caption{\textbf{Concept-related activations in images without a target
annotation.} The target category is not annotated in these images, so
detections above the threshold count as false positives. The highlighted
regions illustrate that a latent can nevertheless respond to visually
related content.}
    \label{crossmodal-qualitative-example-2}
\end{figure}

In this section, qualitative examples of SAE concepts, activating both vision and text, are presented in \Cref{crossmodal-results-1,crossmodal-results-2,crossmodal-results-3} as well as interesting examples that activate concepts that have not been labeled as such in the dataset, but could still be considered correct (\textit{cf.} \Cref{crossmodal-qualitative-example,crossmodal-qualitative-example-2}).

\subsection{Qualitative Examples}
\label{app:qualitative-exp-crossmodal}

%% file: appendix_discovery_scores.tex
\paragraph{Cross-Modal Discovery Scores and Ranking}

We summarize cross-modal discovery scores on the selection split for each
backbone, training condition, and dataset. For each category with at least
one qualifying latent, we use the highest-ranked qualifying latent and
give all such categories equal weight. The $n$ column gives the number of
categories with a qualifying latent out of the total number of categories
in the dataset.

For a latent $j$ and category $c$, the Method first weights each positive
selectivity margin by the corresponding coverage,
\begin{align}
u^{\mathrm{vis}}_{j,c}
  &= \max\!\left(0,\mathrm{sel}^{\mathrm{vis}}_{j,c}\right)
     \mathrm{cov}^{\mathrm{vis}}_{j,c}, \\
u^{\mathrm{txt}}_{j,c}
  &= \max\!\left(0,\mathrm{sel}^{\mathrm{txt}}_{j,c}\right)
     \mathrm{cov}^{\mathrm{txt}}_{j,c}.
\end{align}

Within each category and modality, $u$ is converted to a percentile rank over
candidates with at least three supporting inputs in that modality, with rank
position $r$ among $N$ eligible candidates mapped to $(r+1)/N$. Writing these
ranks as $v^{\mathrm{vis}}_{j,c}$ and $v^{\mathrm{txt}}_{j,c}$, the
combined percentile score is their harmonic mean,
\begin{equation}
V_{j,c}
=
\frac{2v^{\mathrm{vis}}_{j,c}v^{\mathrm{txt}}_{j,c}}
{v^{\mathrm{vis}}_{j,c}+v^{\mathrm{txt}}_{j,c}}.
\label{eq:combined-discovery-score}
\end{equation}
The harmonic mean favors latents that rank highly in both modalities.
We order qualifying latents by this score, breaking ties by mean visual IoU.

The mean text score $\overline{s}^{\mathrm{txt}}$ and textual selectivity
$\mathrm{sel}^{\mathrm{txt}}$ are in model-native activation units, so their
absolute values are not comparable across architectures. Likewise, $V$ is a
scale-free, within-category ranking statistic.

\begin{table}[H]
\caption{\textbf{Cross-modal discovery scores on COCO.}
Within each seed, every entry is a category macro average of the rank-1
qualifying candidate on the selection split. Entries are mean $\pm$ sample
standard deviation over three seeds; $n$ is the qualifying-category count
over the full inventory.}
\label{tab:method-scores-coco}
\centering
\scriptsize
\setlength{\tabcolsep}{2pt}
\begin{tabular}{llr rrr rrr r}
\toprule
Model & SAE & $n$ & $\mathrm{sel}^{\mathrm{vis}}$ & $\mathrm{cov}^{\mathrm{vis}}$
& $\mu^{\mathrm{vis}}$ & $\overline{s}^{\mathrm{txt}}$
& $\mathrm{sel}^{\mathrm{txt}}$ & $\mathrm{cov}^{\mathrm{txt}}$ & $P$ \\
\midrule
Qwen3-VL 2B & Mixed & \meanstd{76.0}{.0}/80 & \meanstd{.072}{.002} & \meanstd{.878}{.010} & \meanstd{.113}{.003} & \meanstd{165.7}{3.4} & \meanstd{143.1}{2.6} & \meanstd{.988}{.003} & \meanstd{.985}{.000} \\
            & Image & \meanstd{76.0}{.0}/80 & \meanstd{.083}{.005} & \meanstd{.960}{.002} & \meanstd{.137}{.002} & \meanstd{167.2}{7.0} & \meanstd{133.1}{7.4} & \meanstd{.991}{.004} & \meanstd{.986}{.000} \\
            & Text & \meanstd{75.7}{.6}/80 & \meanstd{.082}{.003} & \meanstd{.907}{.005} & \meanstd{.128}{.003} & \meanstd{133.2}{2.1} & \meanstd{112.6}{1.0} & \meanstd{.993}{.002} & \meanstd{.986}{.000} \\
\midrule
Gemma 3 4B IT & Mixed & \meanstd{78.0}{.0}/80 & \meanstd{.085}{.005} & \meanstd{.808}{.008} & \meanstd{.137}{.005} & \meanstd{3046.4}{4.4} & \meanstd{2513.5}{22.7} & \meanstd{.995}{.003} & \meanstd{.999}{.000} \\
              & Image & \meanstd{78.0}{.0}/80 & \meanstd{.088}{.003} & \meanstd{.844}{.007} & \meanstd{.144}{.002} & \meanstd{2267.5}{75.4} & \meanstd{1827.8}{99.4} & \meanstd{.969}{.005} & \meanstd{.999}{.001} \\
              & Text & \meanstd{78.0}{.0}/80 & \meanstd{.089}{.006} & \meanstd{.857}{.019} & \meanstd{.149}{.008} & \meanstd{2795.6}{53.9} & \meanstd{2289.6}{53.2} & \meanstd{.988}{.005} & \meanstd{.999}{.000} \\
\midrule
Gemma 3 4B PT & Mixed & \meanstd{77.3}{.6}/80 & \meanstd{.086}{.007} & \meanstd{.766}{.021} & \meanstd{.140}{.007} & \meanstd{2694.4}{34.0} & \meanstd{2072.5}{60.9} & \meanstd{.958}{.012} & \meanstd{.991}{.007} \\
              & Image & \meanstd{77.7}{.6}/80 & \meanstd{.080}{.006} & \meanstd{.796}{.019} & \meanstd{.137}{.007} & \meanstd{1995.6}{16.5} & \meanstd{1592.6}{85.1} & \meanstd{.720}{.039} & \meanstd{.986}{.000} \\
              & Text & \meanstd{77.0}{.0}/80 & \meanstd{.084}{.007} & \meanstd{.809}{.019} & \meanstd{.150}{.009} & \meanstd{2548.3}{21.2} & \meanstd{1883.1}{43.9} & \meanstd{.959}{.004} & \meanstd{.990}{.008} \\
\midrule
Gemma 4 12B base & Mixed & \meanstd{76.0}{1.0}/80 & \meanstd{.036}{.003} & \meanstd{.632}{.034} & \meanstd{.070}{.003} & \meanstd{13.1}{.3} & \meanstd{10.4}{.3} & \meanstd{.934}{.011} & \meanstd{.997}{.001} \\
                 & Image & \meanstd{77.7}{.6}/80 & \meanstd{.033}{.002} & \meanstd{.720}{.016} & \meanstd{.066}{.001} & \meanstd{10.1}{.4} & \meanstd{7.7}{.5} & \meanstd{.915}{.007} & \meanstd{.985}{.012} \\
                 & Text & \meanstd{77.0}{1.0}/80 & \meanstd{.043}{.004} & \meanstd{.681}{.011} & \meanstd{.078}{.005} & \meanstd{10.8}{.3} & \meanstd{8.6}{.1} & \meanstd{.971}{.000} & \meanstd{.999}{.000} \\
\midrule
Gemma 4 12B IT & Mixed & \meanstd{78.0}{.0}/80 & \meanstd{.040}{.001} & \meanstd{.730}{.017} & \meanstd{.074}{.002} & \meanstd{13.3}{.6} & \meanstd{11.7}{.5} & \meanstd{.973}{.004} & \meanstd{.998}{.000} \\
               & Image & \meanstd{78.0}{.0}/80 & \meanstd{.041}{.004} & \meanstd{.799}{.012} & \meanstd{.079}{.006} & \meanstd{10.2}{.5} & \meanstd{8.4}{.4} & \meanstd{.981}{.006} & \meanstd{.998}{.000} \\
               & Text & \meanstd{77.7}{.6}/80 & \meanstd{.048}{.004} & \meanstd{.722}{.015} & \meanstd{.084}{.005} & \meanstd{9.4}{.1} & \meanstd{8.2}{.0} & \meanstd{.980}{.006} & \meanstd{.998}{.000} \\
\midrule
LLaVA-NeXT Llama 3 8B & Mixed & \meanstd{76.0}{.0}/80 & \meanstd{.047}{.003} & \meanstd{.818}{.021} & \meanstd{.075}{.003} & \meanstd{6.7}{.4} & \meanstd{5.7}{.4} & \meanstd{.983}{.007} & \meanstd{.985}{.000} \\
                      & Image & \meanstd{76.0}{.0}/80 & \meanstd{.069}{.002} & \meanstd{.934}{.009} & \meanstd{.102}{.000} & \meanstd{4.8}{.1} & \meanstd{3.8}{.0} & \meanstd{.992}{.004} & \meanstd{.986}{.000} \\
                      & Text & \meanstd{76.0}{.0}/80 & \meanstd{.084}{.002} & \meanstd{.926}{.007} & \meanstd{.124}{.002} & \meanstd{5.1}{.0} & \meanstd{4.4}{.1} & \meanstd{.993}{.004} & \meanstd{.986}{.000} \\
\midrule
LLaVA-NeXT Mistral 7B & Mixed & \meanstd{73.0}{.0}/80 & \meanstd{.069}{.001} & \meanstd{.797}{.008} & \meanstd{.099}{.002} & \meanstd{6.3}{.2} & \meanstd{5.3}{.2} & \meanstd{.949}{.023} & \meanstd{.998}{.000} \\
                      & Image & \meanstd{73.0}{.0}/80 & \meanstd{.086}{.008} & \meanstd{.930}{.010} & \meanstd{.123}{.008} & \meanstd{4.3}{.1} & \meanstd{3.4}{.1} & \meanstd{.979}{.004} & \meanstd{.999}{.000} \\
                      & Text & \meanstd{73.0}{.0}/80 & \meanstd{.103}{.004} & \meanstd{.865}{.019} & \meanstd{.139}{.004} & \meanstd{4.1}{.1} & \meanstd{3.4}{.1} & \meanstd{.994}{.001} & \meanstd{.998}{.001} \\
\bottomrule
\end{tabular}
\end{table}

\begin{table}[H]
\caption{\textbf{Cross-modal discovery scores on Pascal VOC.}
Same three-seed aggregation and notation as Table~\ref{tab:method-scores-coco}.}
\label{tab:method-scores-voc}
\centering
\scriptsize
\setlength{\tabcolsep}{2pt}
\begin{tabular}{llr rrr rrr r}
\toprule
Model & SAE & $n$ & $\mathrm{sel}^{\mathrm{vis}}$ & $\mathrm{cov}^{\mathrm{vis}}$
& $\mu^{\mathrm{vis}}$ & $\overline{s}^{\mathrm{txt}}$
& $\mathrm{sel}^{\mathrm{txt}}$ & $\mathrm{cov}^{\mathrm{txt}}$ & $P$ \\
\midrule
Qwen3-VL 2B & Mixed & \meanstd{19.0}{.0}/20 & \meanstd{.053}{.007} & \meanstd{.973}{.006} & \meanstd{.090}{.011} & \meanstd{144.1}{9.7} & \meanstd{135.2}{7.7} & \meanstd{.998}{.002} & \meanstd{.999}{.000} \\
            & Image & \meanstd{19.0}{.0}/20 & \meanstd{.078}{.006} & \meanstd{.989}{.003} & \meanstd{.123}{.004} & \meanstd{152.4}{6.2} & \meanstd{132.3}{8.9} & \meanstd{.997}{.000} & \meanstd{1.000}{.000} \\
            & Text & \meanstd{19.0}{.0}/20 & \meanstd{.059}{.006} & \meanstd{.966}{.002} & \meanstd{.085}{.006} & \meanstd{127.7}{5.2} & \meanstd{120.4}{8.4} & \meanstd{.999}{.001} & \meanstd{.999}{.000} \\
\midrule
Gemma 3 4B IT & Mixed & \meanstd{20.0}{.0}/20 & \meanstd{.114}{.012} & \meanstd{.955}{.006} & \meanstd{.154}{.009} & \meanstd{3230.6}{78.8} & \meanstd{2867.7}{74.4} & \meanstd{.969}{.022} & \meanstd{.999}{.000} \\
              & Image & \meanstd{20.0}{.0}/20 & \meanstd{.106}{.012} & \meanstd{.978}{.011} & \meanstd{.146}{.015} & \meanstd{2605.8}{124.1} & \meanstd{2197.4}{75.2} & \meanstd{.986}{.007} & \meanstd{1.000}{.000} \\
              & Text & \meanstd{20.0}{.0}/20 & \meanstd{.100}{.018} & \meanstd{.954}{.006} & \meanstd{.127}{.018} & \meanstd{2899.4}{36.2} & \meanstd{2587.9}{34.4} & \meanstd{.996}{.000} & \meanstd{1.000}{.000} \\
\midrule
Gemma 3 4B PT & Mixed & \meanstd{20.0}{.0}/20 & \meanstd{.122}{.006} & \meanstd{.931}{.009} & \meanstd{.153}{.008} & \meanstd{3222.7}{171.9} & \meanstd{2784.8}{120.7} & \meanstd{.991}{.006} & \meanstd{.999}{.000} \\
              & Image & \meanstd{20.0}{.0}/20 & \meanstd{.095}{.017} & \meanstd{.959}{.011} & \meanstd{.133}{.018} & \meanstd{2290.1}{126.5} & \meanstd{2014.2}{61.4} & \meanstd{.942}{.011} & \meanstd{.999}{.000} \\
              & Text & \meanstd{20.0}{.0}/20 & \meanstd{.088}{.012} & \meanstd{.953}{.024} & \meanstd{.115}{.012} & \meanstd{3095.8}{168.5} & \meanstd{2554.2}{125.6} & \meanstd{.992}{.011} & \meanstd{.999}{.000} \\
\midrule
Gemma 4 12B base & Mixed & \meanstd{20.0}{.0}/20 & \meanstd{.068}{.001} & \meanstd{.870}{.006} & \meanstd{.086}{.001} & \meanstd{16.9}{.4} & \meanstd{15.4}{.3} & \meanstd{1.000}{.000} & \meanstd{.999}{.000} \\
                 & Image & \meanstd{20.0}{.0}/20 & \meanstd{.043}{.007} & \meanstd{.923}{.022} & \meanstd{.060}{.008} & \meanstd{12.9}{.1} & \meanstd{11.2}{.2} & \meanstd{.981}{.008} & \meanstd{.999}{.000} \\
                 & Text & \meanstd{20.0}{.0}/20 & \meanstd{.069}{.005} & \meanstd{.905}{.020} & \meanstd{.090}{.004} & \meanstd{12.7}{.1} & \meanstd{11.1}{.2} & \meanstd{.992}{.012} & \meanstd{.999}{.000} \\
\midrule
Gemma 4 12B IT & Mixed & \meanstd{20.0}{.0}/20 & \meanstd{.039}{.003} & \meanstd{.915}{.021} & \meanstd{.057}{.006} & \meanstd{13.0}{1.2} & \meanstd{12.3}{1.1} & \meanstd{.979}{.010} & \meanstd{.998}{.000} \\
               & Image & \meanstd{20.0}{.0}/20 & \meanstd{.037}{.007} & \meanstd{.947}{.015} & \meanstd{.054}{.010} & \meanstd{9.5}{.2} & \meanstd{8.5}{.1} & \meanstd{.987}{.007} & \meanstd{.998}{.000} \\
               & Text & \meanstd{20.0}{.0}/20 & \meanstd{.055}{.010} & \meanstd{.879}{.021} & \meanstd{.076}{.013} & \meanstd{8.9}{.2} & \meanstd{8.5}{.2} & \meanstd{.986}{.017} & \meanstd{.997}{.001} \\
\midrule
LLaVA-NeXT Llama 3 8B & Mixed & \meanstd{19.0}{.0}/20 & \meanstd{.042}{.009} & \meanstd{.956}{.015} & \meanstd{.056}{.009} & \meanstd{5.8}{.1} & \meanstd{5.4}{.1} & \meanstd{.996}{.003} & \meanstd{.999}{.000} \\
                      & Image & \meanstd{19.0}{.0}/20 & \meanstd{.045}{.003} & \meanstd{.979}{.007} & \meanstd{.060}{.002} & \meanstd{4.7}{.3} & \meanstd{4.1}{.3} & \meanstd{1.000}{.000} & \meanstd{1.000}{.000} \\
                      & Text & \meanstd{19.0}{.0}/20 & \meanstd{.061}{.005} & \meanstd{.979}{.003} & \meanstd{.078}{.006} & \meanstd{4.6}{.1} & \meanstd{4.4}{.1} & \meanstd{.999}{.001} & \meanstd{1.000}{.000} \\
\midrule
LLaVA-NeXT Mistral 7B & Mixed & \meanstd{19.0}{.0}/20 & \meanstd{.062}{.011} & \meanstd{.943}{.018} & \meanstd{.079}{.011} & \meanstd{3.8}{.4} & \meanstd{3.4}{.3} & \meanstd{.960}{.032} & \meanstd{.998}{.000} \\
                      & Image & \meanstd{19.0}{.0}/20 & \meanstd{.053}{.005} & \meanstd{.982}{.008} & \meanstd{.068}{.005} & \meanstd{4.0}{.1} & \meanstd{3.3}{.1} & \meanstd{.990}{.014} & \meanstd{.999}{.000} \\
                      & Text & \meanstd{19.0}{.0}/20 & \meanstd{.107}{.041} & \meanstd{.973}{.003} & \meanstd{.125}{.042} & \meanstd{4.2}{.1} & \meanstd{3.9}{.1} & \meanstd{.996}{.007} & \meanstd{1.000}{.000} \\
\bottomrule
\end{tabular}
\end{table}

\begin{table}[H]
\caption{\textbf{Cross-modal discovery scores on Open Images V7.}
Same three-seed aggregation and notation as Table~\ref{tab:method-scores-coco}.}
\label{tab:method-scores-oi}
\centering
\scriptsize
\setlength{\tabcolsep}{2pt}
\begin{tabular}{llr rrr rrr r}
\toprule
Model & SAE & $n$ & $\mathrm{sel}^{\mathrm{vis}}$ & $\mathrm{cov}^{\mathrm{vis}}$
& $\mu^{\mathrm{vis}}$ & $\overline{s}^{\mathrm{txt}}$
& $\mathrm{sel}^{\mathrm{txt}}$ & $\mathrm{cov}^{\mathrm{txt}}$ & $P$ \\
\midrule
Qwen3-VL 2B & Mixed & \meanstd{71.0}{.0}/75 & \meanstd{.029}{.002} & \meanstd{.954}{.007} & \meanstd{.057}{.004} & \meanstd{163.4}{4.1} & \meanstd{151.6}{4.4} & \meanstd{.993}{.006} & \meanstd{.954}{.001} \\
            & Image & \meanstd{71.0}{.0}/75 & \meanstd{.044}{.004} & \meanstd{.993}{.001} & \meanstd{.078}{.004} & \meanstd{161.1}{1.9} & \meanstd{137.2}{1.5} & \meanstd{.997}{.002} & \meanstd{.955}{.000} \\
            & Text & \meanstd{71.0}{.0}/75 & \meanstd{.040}{.002} & \meanstd{.983}{.004} & \meanstd{.068}{.004} & \meanstd{136.5}{2.0} & \meanstd{124.4}{.9} & \meanstd{.998}{.001} & \meanstd{.954}{.001} \\
\midrule
Gemma 3 4B IT & Mixed & \meanstd{73.7}{.6}/75 & \meanstd{.080}{.005} & \meanstd{.953}{.017} & \meanstd{.132}{.006} & \meanstd{3165.3}{74.8} & \meanstd{2745.7}{36.9} & \meanstd{.989}{.003} & \meanstd{.961}{.008} \\
              & Image & \meanstd{74.0}{.0}/75 & \meanstd{.073}{.006} & \meanstd{.969}{.008} & \meanstd{.129}{.008} & \meanstd{2443.5}{40.6} & \meanstd{2137.3}{30.5} & \meanstd{.977}{.015} & \meanstd{.953}{.008} \\
              & Text & \meanstd{74.0}{.0}/75 & \meanstd{.085}{.004} & \meanstd{.978}{.004} & \meanstd{.144}{.006} & \meanstd{3023.8}{24.5} & \meanstd{2593.3}{61.8} & \meanstd{.987}{.002} & \meanstd{.952}{.007} \\
\midrule
Gemma 3 4B PT & Mixed & \meanstd{74.0}{.0}/75 & \meanstd{.094}{.010} & \meanstd{.940}{.007} & \meanstd{.150}{.014} & \meanstd{3037.8}{52.9} & \meanstd{2562.4}{40.6} & \meanstd{.965}{.008} & \meanstd{.957}{.001} \\
              & Image & \meanstd{72.7}{.6}/75 & \meanstd{.095}{.008} & \meanstd{.963}{.006} & \meanstd{.160}{.009} & \meanstd{2178.4}{47.3} & \meanstd{1845.4}{9.5} & \meanstd{.861}{.025} & \meanstd{.947}{.008} \\
              & Text & \meanstd{73.7}{.6}/75 & \meanstd{.101}{.009} & \meanstd{.955}{.002} & \meanstd{.174}{.014} & \meanstd{2956.8}{129.9} & \meanstd{2460.2}{101.8} & \meanstd{.984}{.008} & \meanstd{.957}{.000} \\
\midrule
Gemma 4 12B base & Mixed & \meanstd{73.7}{.6}/75 & \meanstd{.047}{.001} & \meanstd{.855}{.026} & \meanstd{.079}{.001} & \meanstd{14.7}{.5} & \meanstd{13.1}{.5} & \meanstd{.966}{.027} & \meanstd{.954}{.001} \\
                 & Image & \meanstd{73.3}{1.2}/75 & \meanstd{.044}{.003} & \meanstd{.945}{.008} & \meanstd{.079}{.006} & \meanstd{10.0}{.1} & \meanstd{8.7}{.1} & \meanstd{.942}{.027} & \meanstd{.959}{.008} \\
                 & Text & \meanstd{74.0}{.0}/75 & \meanstd{.057}{.003} & \meanstd{.900}{.017} & \meanstd{.096}{.003} & \meanstd{12.0}{.5} & \meanstd{10.9}{.2} & \meanstd{.985}{.009} & \meanstd{.955}{.001} \\
\midrule
Gemma 4 12B IT & Mixed & \meanstd{74.0}{.0}/75 & \meanstd{.027}{.005} & \meanstd{.914}{.017} & \meanstd{.050}{.003} & \meanstd{12.9}{.3} & \meanstd{11.9}{.3} & \meanstd{.987}{.002} & \meanstd{.951}{.001} \\
               & Image & \meanstd{74.0}{.0}/75 & \meanstd{.026}{.002} & \meanstd{.948}{.011} & \meanstd{.055}{.002} & \meanstd{8.8}{.2} & \meanstd{7.7}{.1} & \meanstd{.989}{.007} & \meanstd{.952}{.001} \\
               & Text & \meanstd{74.0}{.0}/75 & \meanstd{.033}{.002} & \meanstd{.884}{.018} & \meanstd{.061}{.002} & \meanstd{8.9}{.2} & \meanstd{8.4}{.2} & \meanstd{.987}{.001} & \meanstd{.952}{.001} \\
\midrule
LLaVA-NeXT Llama 3 8B & Mixed & \meanstd{71.0}{.0}/75 & \meanstd{.029}{.003} & \meanstd{.916}{.016} & \meanstd{.046}{.004} & \meanstd{7.2}{.4} & \meanstd{6.5}{.3} & \meanstd{.985}{.011} & \meanstd{.953}{.001} \\
                      & Image & \meanstd{71.0}{.0}/75 & \meanstd{.039}{.003} & \meanstd{.980}{.001} & \meanstd{.059}{.004} & \meanstd{5.1}{.1} & \meanstd{4.4}{.1} & \meanstd{.992}{.004} & \meanstd{.955}{.001} \\
                      & Text & \meanstd{70.7}{.6}/75 & \meanstd{.060}{.004} & \meanstd{.978}{.004} & \meanstd{.090}{.003} & \meanstd{5.6}{.0} & \meanstd{5.3}{.0} & \meanstd{.998}{.002} & \meanstd{.956}{.001} \\
\midrule
LLaVA-NeXT Mistral 7B & Mixed & \meanstd{69.0}{.0}/75 & \meanstd{.035}{.007} & \meanstd{.858}{.023} & \meanstd{.054}{.009} & \meanstd{7.1}{.3} & \meanstd{6.5}{.2} & \meanstd{.977}{.008} & \meanstd{.967}{.001} \\
                      & Image & \meanstd{69.0}{.0}/75 & \meanstd{.045}{.004} & \meanstd{.981}{.001} & \meanstd{.071}{.003} & \meanstd{4.6}{.3} & \meanstd{3.8}{.2} & \meanstd{.989}{.003} & \meanstd{.968}{.001} \\
                      & Text & \meanstd{69.0}{.0}/75 & \meanstd{.080}{.008} & \meanstd{.959}{.010} & \meanstd{.114}{.011} & \meanstd{4.8}{.2} & \meanstd{4.3}{.2} & \meanstd{.995}{.005} & \meanstd{.968}{.001} \\
\bottomrule
\end{tabular}
\end{table}

%% file: appendix_lexical_mention_tables.tex
\begin{table*}[htbp]
\centering
\scriptsize
\setlength{\tabcolsep}{3pt}
\caption{Lexical mention localization on held-out COCO captions. AP uses the frozen image-side AP representative and $F_1$ uses the frozen image-side $F_1$ representative; each is selected on the image selection split from the top-five discovery candidates. For the same frozen feature, the lexical threshold is calibrated only on the text selection split and then applied unchanged to held-out captions. Entries are mean $\pm$ sample standard deviation across three seeds. $n_{\mathrm{AP}}$/$n_{\mathrm{F1}}$ is the mean number of scored categories over the full inventory. ``W'' weights category scores by positive lexical token/subword positions within each seed before cross-seed aggregation.}
\label{tab:lexical-mention-representative-coco}
\resizebox{0.8\textwidth}{!}{%
\begin{tabular}{llrrrrrr}
\toprule
 & & $n_{\mathrm{AP}}$ & $n_{\mathrm{F1}}$ & \multicolumn{2}{c}{Lexical mention AP} & \multicolumn{2}{c}{Lexical mention $F_1$} \\
\cmidrule(lr){5-6}\cmidrule(lr){7-8}
Model & SAE training & & & Macro & W & Macro & W \\
\midrule
Qwen3-VL 2B & Cross-modal & \meanstd{75.0}{0.0}/80 & \meanstd{75.0}{0.0}/80 & \meanstd{.815}{.020} & \meanstd{.802}{.018} & \meanstd{.791}{.011} & \meanstd{.786}{.007} \\
 & Image-only & \meanstd{75.0}{0.0}/80 & \meanstd{75.0}{0.0}/80 & \meanstd{.806}{.009} & \meanstd{.803}{.024} & \meanstd{.696}{.024} & \meanstd{.736}{.024} \\
 & Text-only & \meanstd{74.7}{0.6}/80 & \meanstd{74.7}{0.6}/80 & \meanstd{.833}{.008} & \meanstd{.840}{.017} & \meanstd{.797}{.017} & \meanstd{.840}{.020} \\
\addlinespace
Gemma 3 4B IT & Cross-modal & \meanstd{78.0}{0.0}/80 & \meanstd{78.0}{0.0}/80 & \meanstd{.780}{.007} & \meanstd{.784}{.024} & \meanstd{.755}{.016} & \meanstd{.779}{.017} \\
 & Image-only & \meanstd{78.0}{0.0}/80 & \meanstd{78.0}{0.0}/80 & \meanstd{.762}{.016} & \meanstd{.763}{.011} & \meanstd{.752}{.012} & \meanstd{.776}{.016} \\
 & Text-only & \meanstd{78.0}{0.0}/80 & \meanstd{78.0}{0.0}/80 & \meanstd{.802}{.007} & \meanstd{.811}{.005} & \meanstd{.778}{.001} & \meanstd{.804}{.014} \\
\addlinespace
Gemma 3 4B PT & Cross-modal & \meanstd{77.3}{0.6}/80 & \meanstd{77.3}{0.6}/80 & \meanstd{.706}{.032} & \meanstd{.720}{.042} & \meanstd{.663}{.018} & \meanstd{.685}{.032} \\
 & Image-only & \meanstd{77.7}{0.6}/80 & \meanstd{77.7}{0.6}/80 & \meanstd{.549}{.026} & \meanstd{.577}{.031} & \meanstd{.572}{.026} & \meanstd{.586}{.015} \\
 & Text-only & \meanstd{77.0}{0.0}/80 & \meanstd{77.0}{0.0}/80 & \meanstd{.739}{.018} & \meanstd{.766}{.010} & \meanstd{.676}{.012} & \meanstd{.711}{.007} \\
\addlinespace
Gemma 4 12B IT & Cross-modal & \meanstd{78.0}{0.0}/80 & \meanstd{78.0}{0.0}/80 & \meanstd{.819}{.013} & \meanstd{.816}{.012} & \meanstd{.762}{.012} & \meanstd{.764}{.020} \\
 & Image-only & \meanstd{78.0}{0.0}/80 & \meanstd{78.0}{0.0}/80 & \meanstd{.829}{.010} & \meanstd{.835}{.006} & \meanstd{.786}{.018} & \meanstd{.794}{.021} \\
 & Text-only & \meanstd{77.7}{0.6}/80 & \meanstd{77.7}{0.6}/80 & \meanstd{.828}{.012} & \meanstd{.845}{.010} & \meanstd{.771}{.009} & \meanstd{.793}{.023} \\
\addlinespace
Gemma 4 12B base & Cross-modal & \meanstd{76.0}{1.0}/80 & \meanstd{76.0}{1.0}/80 & \meanstd{.654}{.037} & \meanstd{.676}{.027} & \meanstd{.595}{.039} & \meanstd{.600}{.024} \\
 & Image-only & \meanstd{77.7}{0.6}/80 & \meanstd{77.7}{0.6}/80 & \meanstd{.653}{.018} & \meanstd{.690}{.004} & \meanstd{.629}{.028} & \meanstd{.675}{.033} \\
 & Text-only & \meanstd{77.0}{1.0}/80 & \meanstd{77.0}{1.0}/80 & \meanstd{.749}{.007} & \meanstd{.770}{.008} & \meanstd{.694}{.013} & \meanstd{.729}{.032} \\
\addlinespace
LLaVA-NeXT Llama 3 8B & Cross-modal & \meanstd{75.0}{0.0}/80 & \meanstd{75.0}{0.0}/80 & \meanstd{.769}{.004} & \meanstd{.755}{.017} & \meanstd{.745}{.004} & \meanstd{.730}{.029} \\
 & Image-only & \meanstd{75.0}{0.0}/80 & \meanstd{75.0}{0.0}/80 & \meanstd{.829}{.008} & \meanstd{.836}{.009} & \meanstd{.789}{.008} & \meanstd{.806}{.008} \\
 & Text-only & \meanstd{75.0}{0.0}/80 & \meanstd{75.0}{0.0}/80 & \meanstd{.841}{.019} & \meanstd{.847}{.010} & \meanstd{.804}{.015} & \meanstd{.853}{.009} \\
\addlinespace
LLaVA-NeXT Mistral 7B & Cross-modal & \meanstd{73.0}{0.0}/80 & \meanstd{73.0}{0.0}/80 & \meanstd{.618}{.010} & \meanstd{.607}{.019} & \meanstd{.640}{.020} & \meanstd{.621}{.027} \\
 & Image-only & \meanstd{73.0}{0.0}/80 & \meanstd{73.0}{0.0}/80 & \meanstd{.752}{.014} & \meanstd{.752}{.028} & \meanstd{.741}{.011} & \meanstd{.751}{.019} \\
 & Text-only & \meanstd{73.0}{0.0}/80 & \meanstd{73.0}{0.0}/80 & \meanstd{.816}{.012} & \meanstd{.818}{.015} & \meanstd{.800}{.011} & \meanstd{.830}{.017} \\
\bottomrule
\end{tabular}%
}
\end{table*}

\begin{table*}[htbp]
\centering
\scriptsize
\setlength{\tabcolsep}{3pt}
\caption{Lexical mention localization on held-out Pascal VOC$^{\dagger}$ captions. AP uses the frozen image-side AP representative and $F_1$ uses the frozen image-side $F_1$ representative; each is selected on the image selection split from the top-five discovery candidates. For the same frozen feature, the lexical threshold is calibrated only on the text selection split and then applied unchanged to held-out captions. Entries are mean $\pm$ sample standard deviation across three seeds. $n_{\mathrm{AP}}$/$n_{\mathrm{F1}}$ is the mean number of scored categories over the full inventory. ``W'' weights category scores by positive lexical token/subword positions within each seed before cross-seed aggregation. $^{\dagger}$VOC captions are generated, not native human captions.}
\label{tab:lexical-mention-representative-voc}
\resizebox{0.8\textwidth}{!}{%
\begin{tabular}{llrrrrrr}
\toprule
 & & $n_{\mathrm{AP}}$ & $n_{\mathrm{F1}}$ & \multicolumn{2}{c}{Lexical mention AP} & \multicolumn{2}{c}{Lexical mention $F_1$} \\
\cmidrule(lr){5-6}\cmidrule(lr){7-8}
Model & SAE training & & & Macro & W & Macro & W \\
\midrule
Qwen3-VL 2B & Cross-modal & \meanstd{19.0}{0.0}/20 & \meanstd{19.0}{0.0}/20 & \meanstd{.945}{.016} & \meanstd{.922}{.024} & \meanstd{.951}{.017} & \meanstd{.914}{.037} \\
 & Image-only & \meanstd{19.0}{0.0}/20 & \meanstd{19.0}{0.0}/20 & \meanstd{.957}{.005} & \meanstd{.936}{.015} & \meanstd{.912}{.015} & \meanstd{.805}{.084} \\
 & Text-only & \meanstd{19.0}{0.0}/20 & \meanstd{19.0}{0.0}/20 & \meanstd{.974}{.004} & \meanstd{.970}{.003} & \meanstd{.964}{.007} & \meanstd{.936}{.044} \\
\addlinespace
Gemma 3 4B IT & Cross-modal & \meanstd{20.0}{0.0}/20 & \meanstd{20.0}{0.0}/20 & \meanstd{.936}{.026} & \meanstd{.890}{.030} & \meanstd{.888}{.031} & \meanstd{.778}{.059} \\
 & Image-only & \meanstd{20.0}{0.0}/20 & \meanstd{20.0}{0.0}/20 & \meanstd{.927}{.025} & \meanstd{.924}{.023} & \meanstd{.934}{.028} & \meanstd{.920}{.039} \\
 & Text-only & \meanstd{20.0}{0.0}/20 & \meanstd{20.0}{0.0}/20 & \meanstd{.967}{.005} & \meanstd{.947}{.011} & \meanstd{.951}{.020} & \meanstd{.880}{.042} \\
\addlinespace
Gemma 3 4B PT & Cross-modal & \meanstd{20.0}{0.0}/20 & \meanstd{20.0}{0.0}/20 & \meanstd{.891}{.012} & \meanstd{.867}{.038} & \meanstd{.848}{.024} & \meanstd{.824}{.070} \\
 & Image-only & \meanstd{20.0}{0.0}/20 & \meanstd{20.0}{0.0}/20 & \meanstd{.843}{.029} & \meanstd{.858}{.024} & \meanstd{.804}{.041} & \meanstd{.827}{.032} \\
 & Text-only & \meanstd{20.0}{0.0}/20 & \meanstd{20.0}{0.0}/20 & \meanstd{.962}{.004} & \meanstd{.932}{.006} & \meanstd{.876}{.029} & \meanstd{.749}{.001} \\
\addlinespace
Gemma 4 12B IT & Cross-modal & \meanstd{20.0}{0.0}/20 & \meanstd{20.0}{0.0}/20 & \meanstd{.964}{.007} & \meanstd{.963}{.003} & \meanstd{.850}{.050} & \meanstd{.805}{.024} \\
 & Image-only & \meanstd{20.0}{0.0}/20 & \meanstd{20.0}{0.0}/20 & \meanstd{.954}{.019} & \meanstd{.919}{.029} & \meanstd{.918}{.021} & \meanstd{.888}{.030} \\
 & Text-only & \meanstd{20.0}{0.0}/20 & \meanstd{20.0}{0.0}/20 & \meanstd{.972}{.004} & \meanstd{.963}{.009} & \meanstd{.930}{.017} & \meanstd{.900}{.041} \\
\addlinespace
Gemma 4 12B base & Cross-modal & \meanstd{20.0}{0.0}/20 & \meanstd{20.0}{0.0}/20 & \meanstd{.846}{.061} & \meanstd{.788}{.061} & \meanstd{.742}{.057} & \meanstd{.708}{.092} \\
 & Image-only & \meanstd{20.0}{0.0}/20 & \meanstd{20.0}{0.0}/20 & \meanstd{.911}{.021} & \meanstd{.867}{.036} & \meanstd{.862}{.003} & \meanstd{.799}{.036} \\
 & Text-only & \meanstd{20.0}{0.0}/20 & \meanstd{20.0}{0.0}/20 & \meanstd{.945}{.019} & \meanstd{.902}{.037} & \meanstd{.905}{.030} & \meanstd{.831}{.049} \\
\addlinespace
LLaVA-NeXT Llama 3 8B & Cross-modal & \meanstd{19.0}{0.0}/20 & \meanstd{19.0}{0.0}/20 & \meanstd{.921}{.017} & \meanstd{.909}{.026} & \meanstd{.881}{.018} & \meanstd{.880}{.028} \\
 & Image-only & \meanstd{19.0}{0.0}/20 & \meanstd{19.0}{0.0}/20 & \meanstd{.960}{.009} & \meanstd{.933}{.040} & \meanstd{.921}{.032} & \meanstd{.899}{.032} \\
 & Text-only & \meanstd{19.0}{0.0}/20 & \meanstd{19.0}{0.0}/20 & \meanstd{.971}{.007} & \meanstd{.970}{.006} & \meanstd{.978}{.005} & \meanstd{.978}{.005} \\
\addlinespace
LLaVA-NeXT Mistral 7B & Cross-modal & \meanstd{19.0}{0.0}/20 & \meanstd{19.0}{0.0}/20 & \meanstd{.827}{.020} & \meanstd{.826}{.039} & \meanstd{.712}{.035} & \meanstd{.684}{.103} \\
 & Image-only & \meanstd{19.0}{0.0}/20 & \meanstd{19.0}{0.0}/20 & \meanstd{.903}{.036} & \meanstd{.855}{.041} & \meanstd{.873}{.014} & \meanstd{.823}{.057} \\
 & Text-only & \meanstd{19.0}{0.0}/20 & \meanstd{19.0}{0.0}/20 & \meanstd{.962}{.005} & \meanstd{.943}{.030} & \meanstd{.958}{.009} & \meanstd{.961}{.004} \\
\bottomrule
\end{tabular}%
}
\end{table*}

\begin{table*}[htbp]
\centering
\scriptsize
\setlength{\tabcolsep}{3pt}
\caption{Lexical mention localization on held-out Open Images V7 captions. AP uses the frozen image-side AP representative and $F_1$ uses the frozen image-side $F_1$ representative; each is selected on the image selection split from the top-five discovery candidates. For the same frozen feature, the lexical threshold is calibrated only on the text selection split and then applied unchanged to held-out captions. Entries are mean $\pm$ sample standard deviation across three seeds. $n_{\mathrm{AP}}$/$n_{\mathrm{F1}}$ is the mean number of scored categories over the full inventory. ``W'' weights category scores by positive lexical token/subword positions within each seed before cross-seed aggregation.}
\label{tab:lexical-mention-representative-oi}
\resizebox{0.8\textwidth}{!}{%
\begin{tabular}{llrrrrrr}
\toprule
 & & $n_{\mathrm{AP}}$ & $n_{\mathrm{F1}}$ & \multicolumn{2}{c}{Lexical mention AP} & \multicolumn{2}{c}{Lexical mention $F_1$} \\
\cmidrule(lr){5-6}\cmidrule(lr){7-8}
Model & SAE training & & & Macro & W & Macro & W \\
\midrule
Qwen3-VL 2B & Cross-modal & \meanstd{71.0}{0.0}/75 & \meanstd{71.0}{0.0}/75 & \meanstd{.726}{.016} & \meanstd{.742}{.029} & \meanstd{.621}{.014} & \meanstd{.711}{.088} \\
 & Image-only & \meanstd{71.0}{0.0}/75 & \meanstd{71.0}{0.0}/75 & \meanstd{.690}{.006} & \meanstd{.782}{.058} & \meanstd{.462}{.022} & \meanstd{.614}{.107} \\
 & Text-only & \meanstd{71.0}{0.0}/75 & \meanstd{71.0}{0.0}/75 & \meanstd{.773}{.022} & \meanstd{.762}{.016} & \meanstd{.581}{.015} & \meanstd{.729}{.049} \\
\addlinespace
Gemma 3 4B IT & Cross-modal & \meanstd{73.7}{0.6}/75 & \meanstd{73.7}{0.6}/75 & \meanstd{.662}{.038} & \meanstd{.668}{.060} & \meanstd{.557}{.033} & \meanstd{.583}{.093} \\
 & Image-only & \meanstd{74.0}{0.0}/75 & \meanstd{74.0}{0.0}/75 & \meanstd{.654}{.029} & \meanstd{.674}{.033} & \meanstd{.558}{.011} & \meanstd{.674}{.052} \\
 & Text-only & \meanstd{74.0}{0.0}/75 & \meanstd{74.0}{0.0}/75 & \meanstd{.722}{.016} & \meanstd{.759}{.046} & \meanstd{.590}{.019} & \meanstd{.656}{.121} \\
\addlinespace
Gemma 3 4B PT & Cross-modal & \meanstd{74.0}{0.0}/75 & \meanstd{74.0}{0.0}/75 & \meanstd{.617}{.014} & \meanstd{.600}{.037} & \meanstd{.504}{.025} & \meanstd{.525}{.077} \\
 & Image-only & \meanstd{72.7}{0.6}/75 & \meanstd{72.7}{0.6}/75 & \meanstd{.422}{.042} & \meanstd{.508}{.025} & \meanstd{.429}{.037} & \meanstd{.552}{.053} \\
 & Text-only & \meanstd{73.7}{0.6}/75 & \meanstd{73.7}{0.6}/75 & \meanstd{.622}{.016} & \meanstd{.623}{.066} & \meanstd{.492}{.040} & \meanstd{.549}{.083} \\
\addlinespace
Gemma 4 12B IT & Cross-modal & \meanstd{74.0}{0.0}/75 & \meanstd{74.0}{0.0}/75 & \meanstd{.679}{.004} & \meanstd{.759}{.071} & \meanstd{.621}{.012} & \meanstd{.707}{.067} \\
 & Image-only & \meanstd{74.0}{0.0}/75 & \meanstd{74.0}{0.0}/75 & \meanstd{.671}{.013} & \meanstd{.746}{.077} & \meanstd{.581}{.019} & \meanstd{.654}{.018} \\
 & Text-only & \meanstd{74.0}{0.0}/75 & \meanstd{74.0}{0.0}/75 & \meanstd{.708}{.020} & \meanstd{.861}{.012} & \meanstd{.609}{.025} & \meanstd{.756}{.063} \\
\addlinespace
Gemma 4 12B base & Cross-modal & \meanstd{73.7}{0.6}/75 & \meanstd{73.7}{0.6}/75 & \meanstd{.577}{.025} & \meanstd{.604}{.061} & \meanstd{.452}{.031} & \meanstd{.495}{.060} \\
 & Image-only & \meanstd{73.3}{1.2}/75 & \meanstd{73.3}{1.2}/75 & \meanstd{.563}{.025} & \meanstd{.599}{.054} & \meanstd{.474}{.037} & \meanstd{.590}{.064} \\
 & Text-only & \meanstd{74.0}{0.0}/75 & \meanstd{74.0}{0.0}/75 & \meanstd{.664}{.029} & \meanstd{.666}{.028} & \meanstd{.562}{.026} & \meanstd{.542}{.080} \\
\addlinespace
LLaVA-NeXT Llama 3 8B & Cross-modal & \meanstd{71.0}{0.0}/75 & \meanstd{71.0}{0.0}/75 & \meanstd{.671}{.016} & \meanstd{.645}{.015} & \meanstd{.578}{.005} & \meanstd{.676}{.034} \\
 & Image-only & \meanstd{71.0}{0.0}/75 & \meanstd{71.0}{0.0}/75 & \meanstd{.717}{.010} & \meanstd{.835}{.048} & \meanstd{.601}{.042} & \meanstd{.714}{.073} \\
 & Text-only & \meanstd{70.7}{0.6}/75 & \meanstd{70.7}{0.6}/75 & \meanstd{.753}{.033} & \meanstd{.826}{.085} & \meanstd{.652}{.020} & \meanstd{.868}{.060} \\
\addlinespace
LLaVA-NeXT Mistral 7B & Cross-modal & \meanstd{69.0}{0.0}/75 & \meanstd{69.0}{0.0}/75 & \meanstd{.554}{.008} & \meanstd{.558}{.071} & \meanstd{.550}{.018} & \meanstd{.653}{.091} \\
 & Image-only & \meanstd{69.0}{0.0}/75 & \meanstd{69.0}{0.0}/75 & \meanstd{.656}{.005} & \meanstd{.662}{.060} & \meanstd{.522}{.006} & \meanstd{.641}{.055} \\
 & Text-only & \meanstd{69.0}{0.0}/75 & \meanstd{69.0}{0.0}/75 & \meanstd{.719}{.028} & \meanstd{.710}{.072} & \meanstd{.651}{.017} & \meanstd{.876}{.023} \\
\bottomrule
\end{tabular}%
}
\end{table*}

%% file: appendix_layer_sweep.tex
We repeat the separate-pass evaluation with one mixed SAE per decoder layer of Qwen3-VL-2B (layers 6, 13, 17, 21, 24 and 27; same training configuration as the layer-21 SAE). \cref{tab:layer-sweep-counts} reports cross-modal coverage, \cref{tab:layer-sweep-detection} held-out detection and \cref{tab:layer-sweep-steering} steering with random- and wrong-category controls.

\begin{table*}[t]
\centering
\caption{\textbf{Cross-modal features across depth, Qwen3-VL-2B.} One mixed SAE per layer (zero-indexed; depth = position in the 28-layer decoder; layer 21 is the SAE used throughout the paper), evaluated with separate image-only and text-only forward passes. Joint: cross-modal features found on the selection split; \# CM / \# Img. / \# Text as in \cref{tab:models_datasets}.}
\label{tab:layer-sweep-counts}
\footnotesize
\setlength{\tabcolsep}{4pt}
\begin{tabular}{lccccccccccccc}
\toprule
& & \multicolumn{4}{c}{\textbf{COCOLogic-V2} (80)} & \multicolumn{4}{c}{\textbf{Pascal VOC 2012} (20)} & \multicolumn{4}{c}{\textbf{Open Images V7} (75)} \\
\cmidrule(lr){3-6}\cmidrule(lr){7-10}\cmidrule(lr){11-14}
\textbf{Layer} & \textbf{Depth} & Joint & \# CM & \# Img. & \# Text & Joint & \# CM & \# Img. & \# Text & Joint & \# CM & \# Img. & \# Text \\
\midrule
6 & 25\% & 428 & 76 & 43 & 49 & 192 & 19 & 14 & 18 & 397 & 71 & 65 & 25 \\
13 & 50\% & 493 & 76 & 35 & 41 & 230 & 19 & 15 & 18 & 443 & 71 & 64 & 29 \\
17 & 64\% & 511 & 76 & 37 & 55 & 211 & 19 & 13 & 19 & 451 & 71 & 67 & 33 \\
\textbf{21} & 79\% & 869 & 76 & 39 & 60 & 310 & 19 & 14 & 19 & 763 & 71 & 65 & 40 \\
24 & 89\% & 964 & 76 & 39 & 57 & 317 & 19 & 14 & 19 & 941 & 71 & 66 & 43 \\
27 & 100\% & 834 & 76 & 42 & 54 & 302 & 19 & 12 & 19 & 901 & 71 & 66 & 41 \\
\bottomrule
\end{tabular}
\end{table*}

\begin{table*}[t]
\centering
\caption{\textbf{Held-out detection across depth, Qwen3-VL-2B.} Symmetric $F_1$, AP and IoU of the $F_1$-selected representative on the held-out split, macro over the frozen cross-modal concept set of the layer-21 SAE (76 / 19 / 71 concepts); a concept without a representative scores 0.}
\label{tab:layer-sweep-detection}
\footnotesize
\setlength{\tabcolsep}{4pt}
\begin{tabular}{lcccccccccc}
\toprule
& & \multicolumn{3}{c}{\textbf{COCOLogic-V2} (80)} & \multicolumn{3}{c}{\textbf{Pascal VOC 2012} (20)} & \multicolumn{3}{c}{\textbf{Open Images V7} (75)} \\
\cmidrule(lr){3-5}\cmidrule(lr){6-8}\cmidrule(lr){9-11}
\textbf{Layer} & \textbf{Depth} & $F_1$ & AP & IoU & $F_1$ & AP & IoU & $F_1$ & AP & IoU \\
\midrule
6 & 25\% & .782 & .843 & .182 & .873 & .919 & .162 & .885 & .936 & .121 \\
13 & 50\% & .756 & .835 & .163 & .855 & .922 & .132 & .883 & .929 & .095 \\
17 & 64\% & .771 & .846 & .144 & .853 & .912 & .105 & .884 & .934 & .083 \\
\textbf{21} & 79\% & .778 & .835 & .146 & .863 & .900 & .105 & .890 & .932 & .082 \\
24 & 89\% & .779 & .825 & .122 & .863 & .911 & .095 & .881 & .923 & .071 \\
27 & 100\% & .791 & .831 & .133 & .854 & .887 & .106 & .878 & .919 & .077 \\
\bottomrule
\end{tabular}
\end{table*}

\begin{table*}[t]
\centering
\caption{\textbf{Steering across depth, Qwen3-VL-2B.} Introduced-mention rate (\%) on held-out images at the layer's $\kappa^*$ (COCOLogic-V2: 60-outcome development rule; Pascal VOC / Open Images: sweep maximum), for the selected features and for norm-matched random and wrong-category directions, scored as in \cref{tab:steering-coco-best-five}: per concept the frozen candidate rank with the highest regex rate (ties to the lower rank), then macro over concepts. Controls use the same per-concept selection on their own regex rates. Each cell: regex / regex+judge (an image counts when either scorer accepts it).}
\label{tab:layer-sweep-steering}
\footnotesize
\setlength{\tabcolsep}{4pt}
\begin{tabular}{lccccccccccccc}
\toprule
& & \multicolumn{4}{c}{\textbf{COCOLogic-V2} (80)} & \multicolumn{4}{c}{\textbf{Pascal VOC 2012} (20)} & \multicolumn{4}{c}{\textbf{Open Images V7} (75)} \\
\cmidrule(lr){3-6}\cmidrule(lr){7-10}\cmidrule(lr){11-14}
\textbf{Layer} & \textbf{Depth} & $\kappa^*$ & Target & Random & Wrong cat. & $\kappa^*$ & Target & Random & Wrong cat. & $\kappa^*$ & Target & Random & Wrong cat. \\
\midrule
6 & 25\% & 5 & 37.2 / 42.6 & 0.4 / 0.6 & 0.6 / 1.1 & 2 & 60.5 / 65.8 & 1.0 / 1.5 & 4.0 / 7.0 & 5 & 45.2 / 54.6 & 5.9 / 11.3 & 6.8 / 11.8 \\
13 & 50\% & 10 & 78.4 / 82.0 & 0.2 / 0.4 & 1.6 / 2.8 & 5 & 92.8 / 94.8 & 0.5 / 0.5 & 4.2 / 5.2 & 5 & 70.1 / 82.6 & 8.7 / 15.1 & 8.0 / 13.6 \\
17 & 64\% & 10 & 89.2 / 91.6 & 1.1 / 1.7 & 0.9 / 2.4 & 5 & 97.0 / 98.8 & 3.0 / 3.8 & 1.7 / 6.5 & 10 & 78.4 / 87.5 & 9.2 / 16.8 & 6.8 / 12.0 \\
\textbf{21} & 79\% & 10 & 75.8 / 78.8 & 0.9 / 1.0 & 0.9 / 2.4 & 5 & 84.7 / 90.0 & 3.5 / 4.0 & 3.0 / 3.8 & 10 & 71.7 / 85.0 & 8.8 / 15.8 & 7.3 / 13.0 \\
24 & 89\% & 5 & 71.3 / 74.5 & 1.1 / 1.6 & 0.9 / 1.6 & 5 & 88.7 / 94.5 & 3.0 / 3.5 & 2.8 / 3.2 & 10 & 71.8 / 85.0 & 9.9 / 16.4 & 8.9 / 15.8 \\
27 & 100\% & 10 & 54.8 / 64.3 & 1.0 / 1.6 & 0.3 / 1.8 & 5 & 61.5 / 71.5 & 1.2 / 1.2 & 2.0 / 6.5 & 10 & 52.5 / 67.2 & 8.9 / 16.1 & 6.5 / 13.0 \\
\bottomrule
\end{tabular}
\end{table*}

%% file: JSAE_additional_results.tex
\begin{table*}[t]
\centering
\caption{
\textbf{Shared SAEs versus explicitly aligned JSAEs.}
We compare our mixed-trained shared SAE with the aligned token-level JSAE
(C1) across three backbones and datasets.
\#CM is the number of concepts with at least one qualifying cross-modal
feature on the selection split. \#Img and \#Text count concepts for which
at least one frozen top-five candidate achieves held-out symmetric
$F_1>0.80$ using image and lexical-token labels, respectively.
Image and lexical $F_1$ are full-inventory, zero-filled macro averages.
Entries are mean $\pm$ sample standard deviation over three seeds.
}
\label{tab:jsae-c1-multimodel}
\scriptsize
\setlength{\tabcolsep}{3pt}
\resizebox{\textwidth}{!}{%
\begin{tabular}{lllccccc}
\toprule
\textbf{Backbone}
& \textbf{Dataset}
& \textbf{SAE}
& \textbf{\#CM}
& \textbf{\#Img $>.80$}
& \textbf{\#Text $>.80$}
& \textbf{Image $F_1$}
& \textbf{Lexical $F_1$} \\
\midrule

Gemma 3 4B IT
& COCOLogic-V2 (80)
& Ours (shared SAE)
& \meanstd{78.0}{.0}
& \meanstd{31.7}{1.5}
& \meanstd{48.0}{1.0}
& \meanstd{.718}{.004}
& \meanstd{.842}{.004} \\
&
& JSAE (C1)
& \meanstd{78.0}{.0}
& \meanstd{27.0}{.0}
& \meanstd{37.0}{4.6}
& \meanstd{.683}{.005}
& \meanstd{.794}{.024} \\
\addlinespace[1pt]

& Pascal VOC (20)
& Ours (shared SAE)
& \meanstd{20.0}{.0}
& \meanstd{13.3}{.6}
& \meanstd{19.0}{1.0}
& \meanstd{.853}{.012}
& \meanstd{.984}{.001} \\
&
& JSAE (C1)
& \meanstd{20.0}{.0}
& \meanstd{12.7}{.6}
& \meanstd{12.7}{2.5}
& \meanstd{.831}{.004}
& \meanstd{.963}{.018} \\
\addlinespace[1pt]

& Open Images (75)
& Ours (shared SAE)
& \meanstd{73.7}{.6}
& \meanstd{62.0}{1.0}
& \meanstd{33.0}{2.0}
& \meanstd{.840}{.006}
& \meanstd{.721}{.011} \\
&
& JSAE (C1)
& \meanstd{74.0}{.0}
& \meanstd{58.7}{.6}
& \meanstd{21.3}{6.4}
& \meanstd{.824}{.006}
& \meanstd{.666}{.027} \\

\midrule

Gemma 4 12B IT
& COCOLogic-V2 (80)
& Ours (shared SAE)
& \meanstd{78.0}{.0}
& \meanstd{30.7}{.6}
& \meanstd{39.0}{1.0}
& \meanstd{.708}{.003}
& \meanstd{.854}{.015} \\
&
& JSAE (C1)
& \meanstd{77.3}{.6}
& \meanstd{27.3}{1.5}
& \meanstd{31.0}{2.6}
& \meanstd{.692}{.011}
& \meanstd{.812}{.012} \\
\addlinespace[1pt]

& Pascal VOC (20)
& Ours (shared SAE)
& \meanstd{20.0}{.0}
& \meanstd{12.7}{.6}
& \meanstd{14.3}{1.5}
& \meanstd{.831}{.006}
& \meanstd{.977}{.008} \\
&
& JSAE (C1)
& \meanstd{20.0}{.0}
& \meanstd{12.7}{1.2}
& \meanstd{14.7}{1.2}
& \meanstd{.831}{.015}
& \meanstd{.973}{.006} \\
\addlinespace[1pt]

& Open Images (75)
& Ours (shared SAE)
& \meanstd{74.0}{.0}
& \meanstd{61.0}{1.0}
& \meanstd{24.7}{2.1}
& \meanstd{.841}{.004}
& \meanstd{.756}{.017} \\
&
& JSAE (C1)
& \meanstd{74.0}{.0}
& \meanstd{59.7}{.6}
& \meanstd{24.7}{.6}
& \meanstd{.840}{.011}
& \meanstd{.749}{.011} \\

\midrule

LLaVA-NeXT Mistral 7B
& COCOLogic-V2 (80)
& Ours (shared SAE)
& \meanstd{73.0}{.0}
& \meanstd{26.0}{2.0}
& \meanstd{29.7}{2.9}
& \meanstd{.676}{.004}
& \meanstd{.795}{.011} \\
&
& JSAE (C1)
& \meanstd{66.3}{3.2}
& \meanstd{22.0}{1.0}
& \meanstd{7.7}{2.1}
& \meanstd{.575}{.023}
& \meanstd{.582}{.010} \\
\addlinespace[1pt]

& Pascal VOC (20)
& Ours (shared SAE)
& \meanstd{19.0}{.0}
& \meanstd{11.0}{1.0}
& \meanstd{13.0}{1.7}
& \meanstd{.761}{.015}
& \meanstd{.919}{.006} \\
&
& JSAE (C1)
& \meanstd{18.3}{.6}
& \meanstd{9.0}{1.0}
& \meanstd{5.0}{.0}
& \meanstd{.687}{.044}
& \meanstd{.804}{.040} \\
\addlinespace[1pt]

& Open Images (75)
& Ours (shared SAE)
& \meanstd{69.0}{.0}
& \meanstd{55.0}{1.0}
& \meanstd{25.3}{2.3}
& \meanstd{.784}{.003}
& \meanstd{.725}{.014} \\
&
& JSAE (C1)
& \meanstd{59.0}{6.2}
& \meanstd{46.7}{2.1}
& \meanstd{6.0}{1.7}
& \meanstd{.649}{.070}
& \meanstd{.460}{.024} \\

\bottomrule
\end{tabular}%
}
\end{table*}

%% file: appendix_steering_crossdataset_tables.tex
\begin{table}[ht]
\caption{Three-seed all-token steering on the frozen COCOLogic-V2 evaluation set.}
\label{tab:steering-coco-best-five}
\centering
\scriptsize
\setlength{\tabcolsep}{2.5pt}
\renewcommand{\arraystretch}{0.92}
\begin{tabular}{llccc}
\toprule
Model & \shortstack{SAE\\training} & \shortstack{$\kappa^\star$\\(per seed)} & Regex & \shortstack{Regex+\\Judge} \\
\midrule
Qwen3-VL 2B & Image & 5/10/5 & \meanstd{73.8}{2.6} & \meanstd{77.8}{1.4} \\
 & Mixed & 10/10/5 & \meanstd{70.6}{5.9} & \meanstd{75.2}{5.3} \\
 \vspace{0.2em}
 & Text & 10/5/10 & \meanstd{64.2}{2.6} & \meanstd{68.0}{2.4} \\
Gemma 3 4B IT & Image & 10/5/10 & \meanstd{57.8}{3.9} & \meanstd{66.2}{5.6} \\
 & Mixed & 10/10/10 & \meanstd{65.7}{1.2} & \meanstd{73.6}{0.9} \\
 \vspace{0.2em}
 & Text & 10/10/5 & \meanstd{59.3}{5.4} & \meanstd{68.2}{5.4} \\
Gemma 3 4B PT & Image & 10/10/10 & \meanstd{37.6}{1.2} & \meanstd{44.7}{3.4} \\
 & Mixed & 5/10/5 & \meanstd{34.7}{4.9} & \meanstd{41.1}{7.1} \\
 \vspace{0.2em}
 & Text & 10/5/10 & \meanstd{36.3}{9.7} & \meanstd{43.1}{11.0} \\
Gemma 4 12B IT & Image & 2/5/10 & \meanstd{15.8}{3.3} & \meanstd{23.6}{5.5} \\
 & Mixed & 2/2/2 & \meanstd{22.7}{2.2} & \meanstd{28.0}{3.8} \\
 \vspace{0.2em}
 & Text & 2/10/1 & \meanstd{13.2}{6.2} & \meanstd{16.2}{5.4} \\
Gemma 4 12B base & Image & 2/2/2 & \meanstd{6.3}{1.4} & \meanstd{7.4}{1.8} \\
 & Mixed & 10/2/10 & \meanstd{8.5}{5.1} & \meanstd{11.2}{6.3} \\
 \vspace{0.2em}
 & Text & 1/0.5/0.5 & \meanstd{5.2}{6.8} & \meanstd{5.6}{7.3} \\
LLaVA-NeXT Llama 3 8B & Image & 5/10/5 & \meanstd{72.5}{3.3} & \meanstd{78.4}{4.0} \\
 & Mixed & 10/10/10 & \meanstd{67.4}{2.9} & \meanstd{74.5}{1.6} \\
 \vspace{0.2em}
 & Text & 10/10/5 & \meanstd{57.1}{4.1} & \meanstd{61.6}{4.6} \\
LLaVA-NeXT Mistral 7B & Image & 10/10/5 & \meanstd{78.4}{8.5} & \meanstd{82.9}{7.7} \\
 & Mixed & 10/5/5 & \meanstd{78.1}{5.5} & \meanstd{83.2}{3.9} \\
 & Text & 5/5/5 & \meanstd{51.2}{3.6} & \meanstd{56.6}{3.0} \\
\bottomrule
\end{tabular}
\end{table}

\begin{table}[ht]
\caption{Three-seed all-token steering on the frozen Pascal VOC evaluation set.}
\label{tab:steering-voc-best-five}
\centering
\scriptsize
\setlength{\tabcolsep}{2.5pt}
\renewcommand{\arraystretch}{0.92}
\begin{tabular}{llccc}
\toprule
Model & \shortstack{SAE\\training} & \shortstack{$\kappa^\star$\\(per seed)} & Regex & \shortstack{Regex+\\Judge} \\
\midrule
Qwen3-VL 2B & Image & 5/5/5 & \meanstd{74.2}{6.2} & \meanstd{83.1}{6.1} \\
 & Mixed & 5/5/5 & \meanstd{69.8}{10.5} & \meanstd{79.6}{10.2} \\
 \vspace{0.2em}
 & Text & 5/5/10 & \meanstd{72.1}{0.7} & \meanstd{79.4}{1.1} \\
Gemma 3 4B IT & Image & 5/5/2 & \meanstd{73.3}{4.5} & \meanstd{83.0}{3.4} \\
 & Mixed & 5/5/2 & \meanstd{72.8}{4.5} & \meanstd{82.2}{4.2} \\
 \vspace{0.2em}
 & Text & 5/5/5 & \meanstd{72.0}{4.0} & \meanstd{81.9}{3.3} \\
Gemma 3 4B PT & Image & 10/10/10 & \meanstd{53.3}{8.9} & \meanstd{59.1}{9.3} \\
 & Mixed & 2/5/2 & \meanstd{26.8}{20.2} & \meanstd{33.8}{25.8} \\
\vspace{0.2em}
 & Text & 10/10/10 & \meanstd{49.1}{7.4} & \meanstd{55.7}{6.6} \\
Gemma 4 12B IT & Image & 1/10/1 & \meanstd{25.5}{3.2} & \meanstd{33.5}{7.2} \\
 & Mixed & 0.5/1/1 & \meanstd{46.5}{5.5} & \meanstd{53.0}{7.8} \\
 \vspace{0.2em}
 & Text & 1/0.5/5 & \meanstd{16.6}{3.0} & \meanstd{21.4}{0.5} \\
Gemma 4 12B base & Image & 1/1/5 & \meanstd{16.9}{11.5} & \meanstd{19.0}{11.6} \\
 & Mixed & 0.5/2/2 & \meanstd{7.8}{3.1} & \meanstd{9.8}{5.4} \\
 \vspace{0.2em}
 & Text & 2/1/2 & \meanstd{16.0}{4.8} & \meanstd{19.2}{4.5} \\
LLaVA-NeXT Llama 3 8B & Image & 5/5/5 & \meanstd{72.0}{1.2} & \meanstd{81.1}{2.4} \\
 & Mixed & 5/5/10 & \meanstd{71.9}{6.8} & \meanstd{80.1}{7.1} \\
 \vspace{0.2em}
 & Text & 10/10/5 & \meanstd{60.6}{10.8} & \meanstd{68.1}{10.7} \\
LLaVA-NeXT Mistral 7B & Image & 10/10/10 & \meanstd{83.4}{1.6} & \meanstd{87.1}{0.7} \\
 & Mixed & 10/10/10 & \meanstd{75.2}{2.8} & \meanstd{81.8}{1.8} \\
 & Text & 2/10/2 & \meanstd{41.4}{13.0} & \meanstd{46.3}{12.8} \\
\bottomrule
\end{tabular}
\end{table}

\begin{table}[ht]
\caption{Three-seed all-token steering on the frozen 75-category Open Images V7 evaluation set.}
\label{tab:steering-openimages-best-five}
\centering
\scriptsize
\setlength{\tabcolsep}{2.5pt}
\renewcommand{\arraystretch}{0.92}
\begin{tabular}{llccc}
\toprule
Model & \shortstack{SAE\\training} & \shortstack{$\kappa^\star$\\(per seed)} & Regex & \shortstack{Regex+\\Judge} \\
\midrule
Qwen3-VL 2B & Image & 10/10/5 & \meanstd{66.9}{4.9} & \meanstd{80.2}{5.9} \\
 & Mixed & 10/10/10 & \meanstd{69.4}{1.5} & \meanstd{82.2}{1.2} \\
 \vspace{0.2em}
 & Text & 10/10/10 & \meanstd{68.8}{2.2} & \meanstd{81.0}{1.4} \\
Gemma 3 4B IT & Image & 5/10/10 & \meanstd{56.8}{7.4} & \meanstd{72.6}{8.0} \\
 & Mixed & 10/10/10 & \meanstd{66.3}{1.1} & \meanstd{82.6}{0.6} \\
 \vspace{0.2em}
 & Text & 10/5/10 & \meanstd{61.3}{3.5} & \meanstd{79.0}{3.4} \\
Gemma 3 4B PT & Image & 10/10/10 & \meanstd{43.8}{2.3} & \meanstd{50.1}{1.9} \\
 & Mixed & 5/10/10 & \meanstd{44.0}{15.4} & \meanstd{49.5}{16.9} \\
 \vspace{0.2em}
 & Text & 10/10/10 & \meanstd{52.8}{6.0} & \meanstd{61.2}{5.1} \\
Gemma 4 12B IT & Image & 1/1/1 & \meanstd{28.0}{3.2} & \meanstd{38.7}{3.5} \\
 & Mixed & 2/1/5 & \meanstd{29.1}{5.1} & \meanstd{39.1}{4.8} \\
 \vspace{0.2em}
 & Text & 0.5/1/2 & \meanstd{16.7}{5.5} & \meanstd{25.5}{7.4} \\
Gemma 4 12B base & Image & 2/2/5 & \meanstd{18.8}{12.0} & \meanstd{22.5}{12.7} \\
 & Mixed & 10/5/5 & \meanstd{6.8}{1.1} & \meanstd{12.0}{2.8} \\
 \vspace{0.2em}
 & Text & 2/0.5/2 & \meanstd{18.7}{13.9} & \meanstd{23.4}{15.6} \\
LLaVA-NeXT Llama 3 8B & Image & 5/5/10 & \meanstd{66.8}{1.4} & \meanstd{81.2}{2.1} \\
 & Mixed & 10/10/10 & \meanstd{70.6}{1.7} & \meanstd{82.4}{1.9} \\
 \vspace{0.2em}
 & Text & 10/10/5 & \meanstd{62.5}{4.4} & \meanstd{77.5}{2.8} \\
LLaVA-NeXT Mistral 7B & Image & 5/5/5 & \meanstd{68.8}{1.0} & \meanstd{82.0}{0.2} \\
 & Mixed & 5/5/5 & \meanstd{68.6}{1.3} & \meanstd{81.0}{1.1} \\
 & Text & 10/10/10 & \meanstd{62.8}{2.7} & \meanstd{73.6}{3.1} \\
\bottomrule
\end{tabular}
\end{table}